\documentclass[11pt]{article}

\usepackage[margin=1in]{geometry}
\usepackage{setspace}
\usepackage{graphicx}
\usepackage{caption}
\usepackage{booktabs}
\usepackage{multirow}
\usepackage{tabularx}
\usepackage{longtable}
\usepackage{amsmath}
\usepackage{amssymb}
\usepackage{hyperref}
\usepackage{float}
\usepackage{enumitem}
\usepackage{natbib}
\usepackage{algorithm}
\usepackage{algorithmic}

\title{Large Language Measurement: Stability and Validity in LLM-Assisted Text Coding}
\date{\today}

\author{Margaret J. Foster\thanks{National Security Institute, University of Virginia. Replication materials are available at \url{https://github.com/margaretfoster/large_language_measurement}.}}

\begin{document}
\setlength{\parindent}{0pt}
\setlength{\parskip}{0.5em}

\maketitle

\begin{abstract}
Researchers increasingly use large language models (LLMs) to code text. However, validating the resulting data remains expensive and reintroduces the bottleneck of human attention. One solution to this scaling problem is to look for validation signals that do not require human annotation, such as consistency across coding runs and models. We test how informative these signals are in corpora that span medicine, law, and social sciences. We find that differences across documents and corpora account for considerably more variation in coding accuracy than differences across the five models we test. The corpora differ in features such as document length, technical vocabulary, and the judgment required to apply the coding scheme. How consistently a model extracts a label helps researchers identify labels that merit review. However, consistency is much less informative about the accuracy of a new dataset.  We demonstrate the implications of LLM coding variability on a corpus of records of public investment in critical materials. By varying models and rules for evaluating consistency and stability, we produce 114 versions of a potential critical materials investment dataset. The resulting datasets differ in the estimated distribution of activities across the critical materials value chain and in the uncertainty around those estimates.
\end{abstract}

\section*{Introduction}

AI tools make large-scale document search and aggregation increasingly accessible~\citep{dell2025deep}. However, organizing documents into a viable dataset often requires expertise and judgment that do not scale as easily. As AI tools make more large and technically complex collections of documents accessible, validation may require expertise across a wider range of subjects. For example, analysts interested in state investment priorities can rapidly assemble administrative records of public investments in scientific research and industrial capacity. Systematically tagging these records requires familiarity with scientific and industrial processes, the ability to map processes to a consistent set of categories, and sufficient subject-matter expertise to validate the output. 

An obvious solution is to use LLMs for extraction and tagging. In theory, using LLMs for tagging and extraction is attractive because researchers can specify a codebook and have one or more LLM agents handle the desired classification. Indeed, research has found that LLM coders can perform as well as crowd workers on some annotation tasks~\citep{gilardi2023chatgpt,ziems2024can}, and LLMs can extract structured information from scientific text~\citep{dagdelen2024structured}.

Yet determining the quality of the extracted labels is difficult when researchers have no reference annotations. LLM-based annotation introduces additional sources of variation: repeated runs can produce different annotations,
and substantive results can depend on researchers' choices
about models and extraction procedures~\citep{reiss2023testing,
baumann2025llmhacking,reiter2026instrument}. The diverse
expertise required to extract information at scale also
implies a validation challenge that requires expert time and access.  Expert annotation can provide a reference against which to evaluate the LLM coders. However, finding experts to annotate large collections of records may be impractical. To address this problem, researchers have turned to signals that do not require reference labels. For example, one approach is to code each document several times and see whether the model returns the same labels~\citep{wang2023selfconsistency,manakul2023selfcheckgpt,farquhar2024semantic}. A researcher can also code the documents with several different models and see whether the LLM coders agree~\citep{hamidieh2026complementing}. These strategies raise the question of whether, for LLM coding tasks, consistency and reliability imply correctness.

In this manuscript, we examine how much researchers can learn about the quality of LLM extraction from the consistency of labels across repeated coding passes and across models. We compare several ways of extracting data and evaluating extraction quality. Our first finding is that differences in accuracy across documents and corpora are larger than differences across the five models we test. Corpus identity and differences among documents within a corpus account for 68\% of the variance in document-level F1. Model identity accounts for 2\%. For example, the highest F1 compared to the reference labels without reasoning is 0.88 for the clinical trials and 0.55 for the moral-sentiment task.

Our second finding is that repeated coding and agreement across models are more informative about individual labels than about the accuracy of a new dataset. For each of the 20 combinations of model and corpus, labels that a model extracts in every successful run appear in the reference annotations more often than labels that the model extracts in fewer than half of the successful runs. In 18 of the 20 model--corpus combinations, agreement with the other four models ranks the extracted labels by their likelihood of being correct better than the frequency with which the original model extracts each label. These diagnostics are less informative about the proportion of labels that are correct in a new dataset. A prediction model trained on three corpora can distinguish relatively accurate labels from less accurate labels in the fourth corpus. However, the estimated share of correct labels is often far from the share in the reference annotations. For the contracts, the prediction model estimates that 69\% of the labels extracted in at least one coding pass are correct. Only 40\% appear in the reference annotations. Reviewing the 10\% of documents that the prediction model ranks as riskiest finds 11--16\% of the errors. A random sample of the same size would find 10\% of the errors on average.

Errors that a model makes in every run can help researchers understand how the model interprets the codebook. Stability filtering keeps these errors, and so does agreement across models when the LLM coders share the error. For the clinical trials, one model labels 116 abstracts ``prospective'' in all 20 runs although the gold standard from the C-TrO annotators does not. Only 5 of the 116 abstracts use the word, and 107 describe a randomized trial. The model appears to infer the label from the fact that a randomized trial follows participants after assigning their treatments. All 42 abstracts labeled ``prospective'' in the human-coded reference use the word. For the Reddit comments, two LLM coders agree more closely (with higher Jaccard Similarity scores) on average than two human coders do. The five LLM coders call 14--40\% of comments non-moral, compared with 53\% in the majority vote of the three human coders.

Our third finding is that the choice of model and the rules for constructing a dataset from LLM outputs can affect substantive estimates. All five LLM coders estimate that appeals to equality are 13--20 percentage points more common in comments about US politics than in comments about everyday morality. The difference in the majority vote of the three human coders is $-1$ percentage point. We also apply the extraction approaches to 249 records of public investment in critical materials. For these records, we have annotations from non-specialist human coders but no expert-adjudicated reference. The human coders and the LLMs frequently disagree about which processing stages the records describe. Depending on the model and the rules for keeping labels, the estimated difference between the United States and the European Union in the share of coded activities in midstream processing ranges from $-16$ to $+5$ percentage points.

These results also speak to the opportunities and pitfalls of using LLM coding to extend existing human-coded measures. The LLM coders in our benchmarks sometimes apply a codebook consistently but differently from the human coders. Researchers who use LLMs to extend an existing dataset can examine the differences in the way the codebook is applied by having the LLM recode a sample of the documents that humans already coded. Such comparisons may be particularly important for measures of sentiment, framing, or moral language, whose coding requires interpretive judgment. 

\section*{Why Some Texts Are Hard to Code}

Coding text for research requires both understanding
the content of a document and determining how that content maps onto
a researcher-defined coding scheme. The content
analysis literature has long distinguished between coding manifest
content, which is relatively explicit in the text, and latent
content, which requires interpretation~\citep{krippendorff2018content}.
More generally, operationalizing a concept requires establishing
rules that connect observable information to the categories or
constructs of interest to the researcher
~\citep{jacobs2021measurement}.

We focus on two features that can make coding tasks challenging:
how much specialized knowledge a coder needs to understand the
text, and how much judgment is required to map the text onto the
coding scheme.  Clinical trial
abstracts, for example, may be difficult for a non-specialist
to read but use standardized terminology to describe drugs and
medical conditions. A short comment on social media may be easy
to read but difficult to classify according to a scheme for moral
sentiment because the moral content can be implicit or expressed in a wide range of forms. Policy documents can require both technical knowledge
and interpretive judgment, particularly when researchers are
interested in categories that do not correspond directly to the
language used by policymakers.

The length and structure of a document can further complicate
the coding task. Commercial contracts, for example, contain
specialized legal language, but identifying a particular type of contractual provision may also require locating information across a long document and determining whether it satisfies
the criteria of a particular legal category. The construction
of expert-annotated datasets for contract review has consequently
required substantial coder training and detailed annotation
guidelines~\citep{hendrycks2021cuad}. Locating relevant information
within long documents also presents a distinct challenge for
LLMs~\citep{liu2024lost}.

The coding scheme can introduce additional degrees of freedom: a document may support several plausible labels at different levels of specificity, and coders must decide which are warranted by the text. The number of possible labels alone is not a measure of this difficulty. A large vocabulary of explicitly named entities may be easier to apply than a small set of categories whose boundaries require judgment.

These distinctions have implications for how coding errors arise
and how researchers might detect those errors. Coders may disagree
because they overlook different pieces of information, because
they lack the specialized knowledge required to understand the
information, or because they interpret the coding scheme
differently. When coders interpret the scheme differently, disagreement need not reflect
a failure to understand the text. Research on human annotation
has documented persistent disagreement even among informed
coders, particularly where multiple interpretations of a text
are plausible~\citep{pavlick2019inherent,uma2021learning}.
Recent work on LLM-assisted annotation similarly documents
variation in performance across coding tasks and differences
between human and model interpretations
~\citep{ziems2024can,schroeder2025human}.

LLMs potentially reduce several of these barriers simultaneously.
They can process large volumes of text, recognize terminology
from multiple technical domains, and apply researcher-specified
coding schemes without task-specific model training. These
capabilities open up new opportunities for researchers
to assemble datasets that span multiple technical domains.

Evaluating the accuracy of the resulting data remains difficult. An ideal
approach would be to segment records and distribute them to
the appropriate specialists in different technical fields.
Such a design is expensive and requires researchers to have access to a broad range of expertise. Moreover, technical
expertise does not necessarily resolve disagreement about how
to apply a researcher-defined coding scheme. Tagging complex records
is cognitively demanding, and multiple coders may return
different results even when working from a common coding schema.

Of particular interest to researchers working without extensive
reference data is whether different sources of coding difficulty
are observable in the behavior of an LLM. Difficulty locating
or identifying relevant information may result in different
labels being assigned across repeated extraction runs. However,
a model that systematically interprets a coding scheme
differently from human coders may produce highly consistent
but inaccurate annotations. The reliability of repeated
extractions is therefore distinct from the validity of the
resulting measurements. Whether extraction stability provides
useful information about accuracy, and whether this relationship
holds across different coding tasks, are empirical questions
that we examine below.

\section*{Five Approaches to LLM-Assisted Extraction}
\phantomsection\label{sec:framework}

A growing body of work examines uncertainty and consistency
in LLM outputs, including the sensitivity of outputs to
changes in prompts~\citep{barrie2024promptstability} and
the use of disagreement among sampled outputs as a signal
of error~\citep{manakul2023selfcheckgpt,farquhar2024semantic}.
Comparisons across models provide an additional source of
information about potential
errors~\citep{hamidieh2026complementing}. We examine the
utility of these sources of information across different
types of extraction tasks.
Evaluating classifiers without reference labels is a
longstanding problem in machine learning~\citep{parisi2014ranking,
jaffe2015estimating}. Agreement among classifiers can provide
information about their accuracy, though this depends in part
on the extent to which they make similar
errors~\citep{jaffe2016unsupervised}. Similarly, work on
unsupervised learning has examined the extent to which the
stability of the outputs from a model provides information about
their quality~\citep{bendavid2006sober,vonluxburg2010clustering}.
Likewise, automated text analysis has long faced the problem of validating measures in new substantive
domains~\citep{grimmer2013text}. Even relatively accurate
automated coding can introduce substantial bias into the
estimates that researchers compute from the resulting
data~\citep{egami2023using,teblunthuis2024misclassification}.
Existing work on human annotation recommends treating
coder disagreement as important metadata indicating where
meaning is uncertain or contested~\citep{aroyo2015truth,
uma2021learning}. Recent work has also examined whether
disagreement among LLM annotators can help researchers
identify ambiguities in their coding
schemes~\citep{nakamura2026observational}. In technically
complex domains, however, disagreement can also reflect
differences in the ability of coders to recognize and interpret
the activities described in the source documents.

passing from existing work, we consider five approaches that make use of different amounts and types of information about the extraction process. The first four approaches pass from the literature on LLM annotation and uncertainty. In the fifth, we use the variation across coding passes to construct frequency-weighted estimates and examine their uncertainty.  Here we focus on the information available to researchers
before they have collected reference annotations for the
target corpus. We examine whether that information is
useful for identifying errors and assessing the sensitivity
of substantive estimates to the extraction process.

\begin{enumerate}

\item \textit{Single-pass extraction.} Code each document
once using a fixed coding scheme and use the output directly. We implement this using a ``greedy'' pass with temperature set to zero~\citep{gilardi2023chatgpt,ziems2024can}.

\item \textit{Repeated extraction.} Code each document several times and record how often each label appears. Repeated sampling has been used to improve model outputs
and quantify uncertainty in generated
responses~\citep{wang2023selfconsistency,manakul2023selfcheckgpt,
farquhar2024semantic}. We implement this by running 20 passes over each corpus with the temperature set to 0.4.

\item \textit{Stability filtering.} Keep labels that recur above a specified label-frequency threshold. This rule rests on the
intuition that variation across sampled outputs provides
information about the likelihood of
error~\citep{manakul2023selfcheckgpt}. In our implementation, we test retention thresholds from $0.5$ to $1$ across the 20 coding passes.

\item \textit{Cross-model agreement.} Run extraction
on several models and keep labels for which a specified
number of models agree. This design reflects findings that agreement among different classifiers can provide information about their accuracy~\citep{parisi2014ranking,jaffe2016unsupervised,
hamidieh2026complementing}.
We keep labels on which at least four of the five models agree.

\item \textit{Frequency-weighted extraction and uncertainty propagation.}
Weight each label by the share of the 20 coding passes in which the model extracts that label, and carry
variation across coding passes into downstream estimates. We describe this process in detail in Appendix~\ref{app:probextraction}.

\end{enumerate}

The approaches use different techniques to characterize variation in model outputs and assess whether that variation provides information about extraction errors. The uncertainty propagation design also keeps information about the variation across coding passes.
We test whether these additional steps improve extraction
accuracy or the estimates produced from the data.
We evaluate the approaches at three levels: agreement with the human-coded reference labels; the ability of diagnostics to identify errors without reference labels; and the accuracy of label prevalences and differences in prevalence between two groups. Appendix~\ref{app:experiments} describes the corpus-specific tasks, missing coding passes, and scoring.

\section*{Benchmark Design}
\phantomsection\label{sec:benchmarks}

We evaluate the extraction approaches on four public corpora with reference
annotations. We use these datasets to examine contrasting extraction tasks that vary in the degree of specialized knowledge required to understand the source texts, the judgment required to map their content onto a fixed coding scheme, and the length and structure of the documents. Our test corpora are: (1) the CT-Corpus~(\citealp{sanchezgraillet2022ctcorpus}) of clinical-trial
abstracts. These documents contain specialized terminology but describe activities and outcomes using relatively standardized conventions.
(2) the CUAD dataset~\citep{hendrycks2021cuad} of commercial contracts. Tagging the CUAD corpus requires familiarity with legal terminology and conventions sufficient to identify specific contractual
provisions in long texts (median length 4{,}690 words).
(3) the POLIANNA corpus~\citep{sewerin2023polianna} of European Union climate and energy laws. This corpus combines technical and policy content with a coding scheme that requires more interpretive
judgment. Finally, (4) the MFRC corpus of comments from Reddit~\citep{trager2022moral} that identifies moral sentiments in social media texts. The MFRC texts
demand little specialized
technical knowledge but a large degree of interpretive discretion.
Table~\ref{tab:benchmark-overview} summarizes the datasets. Appendix~\ref{app:benchmark-selection} describes our benchmark selection process.

\begin{table}[hbt!]
\centering
\resizebox{\textwidth}{!}{

\begin{tabular}{llrrrlrl}
\toprule
 & Documents & $N$ & Labels & Median words & Reference & Coder agreement & Group contrast \\
\midrule
CT-Corpus & Clinical-trial abstracts & 203 & 161 & 341 & Curated gold (2 annotators) & 0.88 & Glaucoma vs.\ diabetes \\
POLIANNA & EU climate-law articles & 404 & 42 & 216 & Curated gold (2 coders) & 0.55 & Directives vs.\ regulations \\
CUAD & Commercial contracts & 250 & 33 & 4{,}690 & Released labels (no individual coders) & -- & IP/licensing vs.\ supply/service \\
MFRC & Reddit comments & 600 & 8 & 26 & Majority of 3 coders & 0.41 & US politics vs.\ everyday morality \\
\bottomrule
\end{tabular}
}
\caption{Benchmark Corpora. $N$ is the number of tagged documents and ``Median words'' gives the median document length. ``Reference'' indicates the measurement against which the LLM extraction was evaluated. ``Labels'' shows the size of the label vocabulary and ``Coder agreement'' provides the mean Jaccard similarity between the label sets of the human coders, when available.}
\label{tab:benchmark-overview}
\end{table}

\underline{Design.} For each corpus, we constrain the response schema to the labels in its codebook and develop a corpus-specific prompt using eight development documents, which are excluded from evaluation. We run 20 coding passes at temperature 0.4 and one greedy pass at temperature zero. Our main stability-filtered sets of labels use $\tau=0.8$; we compare alternative retention and consensus rules and propagate variation across coding passes into downstream estimates. CT-Corpus and POLIANNA were exploratory; the CUAD and MFRC designs were fixed before test extraction (Appendix~\ref{app:benchmark-selection}).

\underline{Models.} We chose models to represent three ways a research team can run an LLM. The three approaches differ in where the documents are sent and who controls the model version. The sample includes a commercial API (gpt-4o-mini), an open-weight model hosted by the university (Kimi K2.5), and open-weight models that we served ourselves (Qwen3-235B, Llama 3.3 70B, and Llama 4 Maverick). We served each of the last three models with vLLM on a single node of four GPUs. Four considerations guided this choice. First, many research documents cannot be sent to a commercial API. Confidential records, proprietary filings, and data held under a data-use agreement often have to remain within the institution, and researcher-managed inference allows those documents to stay there. Second, commercial model snapshots can be withpassn during a project. OpenAI deprecated the gpt-4o-mini snapshot we use in October 2026, and API access to that snapshot is scheduled to end on 2027-01-14.\footnote{OpenAI API deprecations: \url{https://developers.openai.com/api/docs/deprecations} (accessed December 27, 2026).} Researchers can preserve fixed revisions of open-weight models and rerun extraction with the same weights later, although identical weights do not guarantee identical outputs. Third, our design depends on repeated sampling at a fixed temperature. Some reasoning-model APIs set the temperature themselves or do not expose the setting. In a reasoning model, the variation between coding passes also includes variation in the model's reasoning, and some APIs do not return that reasoning to the researcher. For these reasons we use non-reasoning modes where the setting is configurable, and we report a separate comparison with reasoning turned on (see \hyperref[sec:reasoning]{Does Reasoning Help?}). Fourth, the repeated-pass design multiplies the cost of extraction. We request 21 passes per document per model, so the cost per token matters more than it does for a single pass. The diagnostics we evaluate may behave differently for frontier reasoning models. Our objective is to evaluate extraction diagnostics across models that research teams can plausibly use for repeated coding. The comparison does not attempt a ranking of all available LLMs. Appendix~\ref{app:model-details} describes the implementations and Appendix~\ref{app:experiments} gives the corpus-specific tasks and scoring.

\section*{Results}
\phantomsection\label{sec:benchmark-results}

\subsection*{Extraction Quality Across Tasks and Models}

\begin{figure}[htbp]
\centering
\includegraphics[width=\textwidth]{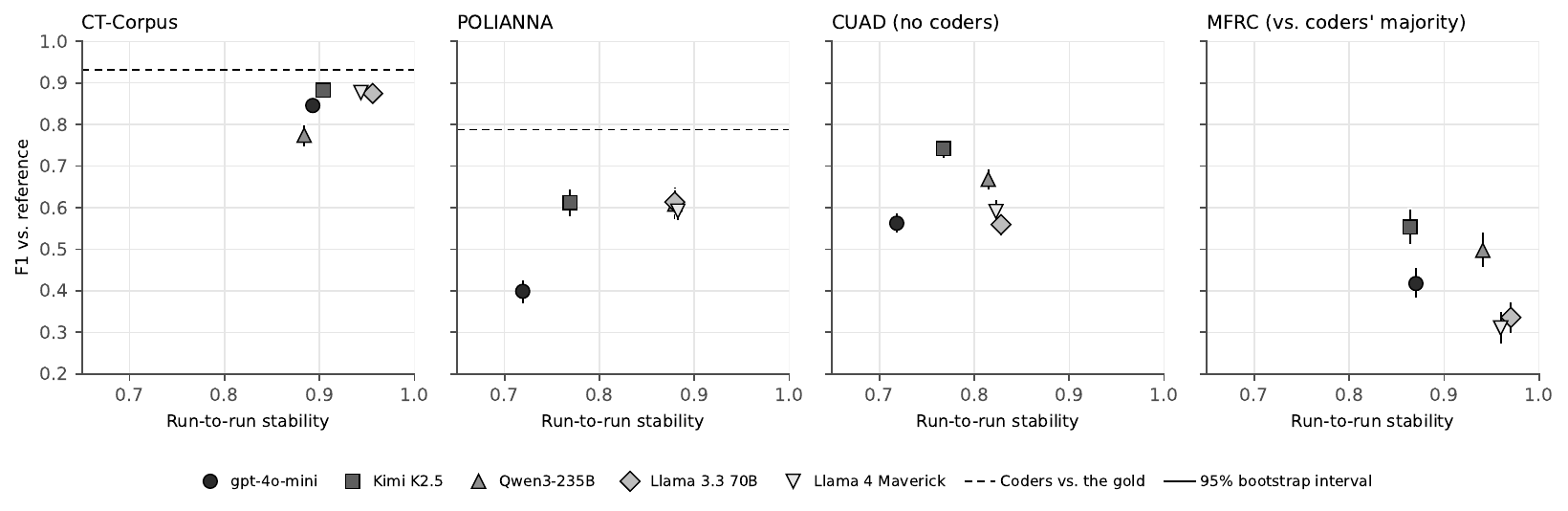}
\caption{LLM extraction accuracy and run-to-run stability in each benchmark dataset. Each point represents a single model: the F1 of the stability-filtered set for that model ($\tau = 0.8$), with 95\% bootstrap intervals, scored relative to human-coded reference labels for the corpus, and plotted against the mean pairwise Jaccard similarity of the 20 coding passes from that model. The dashed line reports human-coder performance compared to the curated gold standards for the CT-Corpus and POLIANNA datasets, which have multiple human coders and a final curated label. CUAD releases only the adjudicated labels, so the CUAD panel has no human-coder line. The reference labels for MFRC are the majority vote of the three human coders.}
\label{fig:accuracy-stability}
\end{figure}

Figure~\ref{fig:accuracy-stability} shows the relationship between extraction accuracy and run-to-run stability for the five models across the four corpora. Although there are differences between models, the larger differences in accuracy are across extraction tasks. The best model F1 is 0.88 on CT-Corpus, 0.74 on CUAD, 0.61 on POLIANNA, and 0.55 compared to the majority vote of the three human coders on MFRC. Kimi K2.5 is at or near the top on each corpus, but the relative performance of the remaining models varies across tasks. The full model-level results are in Table~\ref{tab:benchmark-summary}.

\begin{figure}[htbp]
\centering
\includegraphics[width=\textwidth]{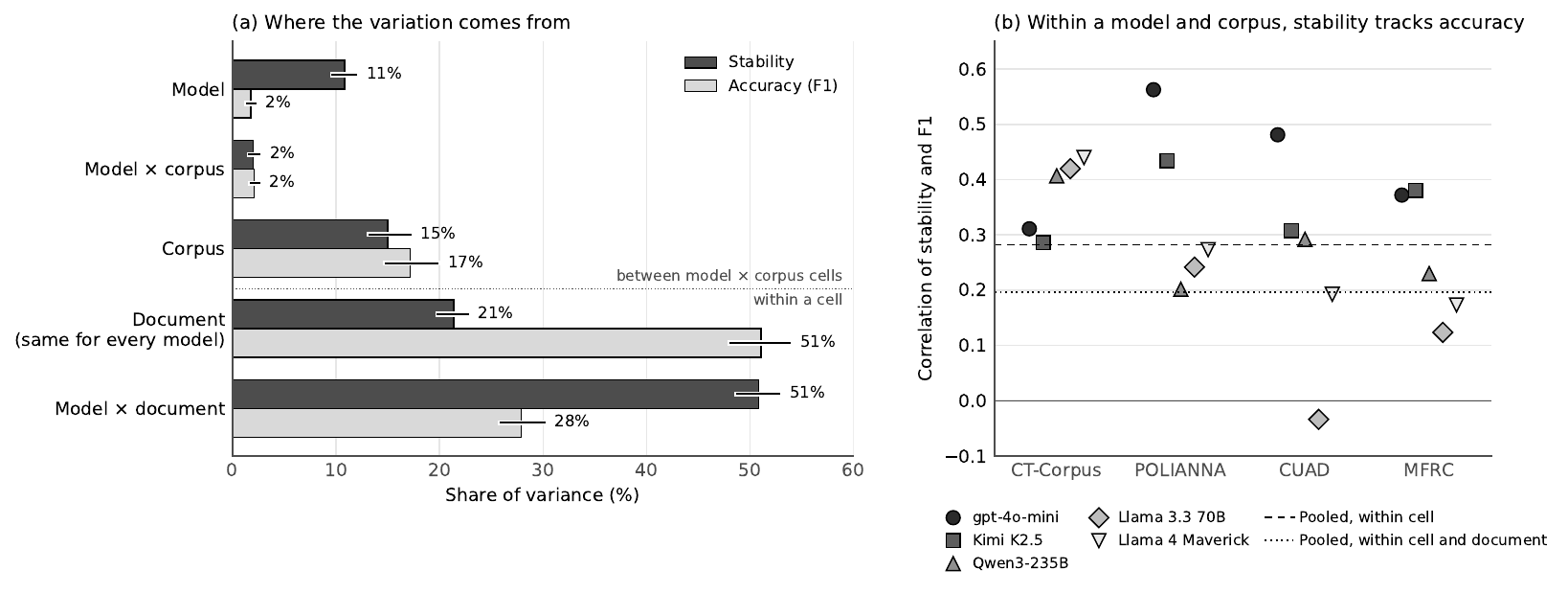}
\caption{Variance decomposition of document-level stability and accuracy, $Y_{imc} = \alpha + \mu_m + \gamma_c + \delta_{mc} + \epsilon_{imc}$, over 7{,}285 document--model results. (a) Share of the variance due to each term, with 95\% bootstrap intervals over documents in the corpus. The within-cell term $\epsilon_{imc}$ is split into a document effect, shared by every model, and the model-by-document remainder. Stability is the mean pairwise Jaccard similarity across the 20 coding passes for a document. Accuracy is the F1 of the analysis set (filtered at $\tau = 0.8$) versus the human-coded reference labels for the dataset. (b) Correlation between document-level stability and document-level F1 within each model and corpus. The lines show the pooled correlation after removing model-by-corpus means, and after also removing document averages.}
\label{fig:benchmark-variance}
\end{figure}

A variance decomposition of the 7,285 document--model results supports this observation (Figure~\ref{fig:benchmark-variance}a). Corpus identity accounts for 17\% of the variance in document-level F1. Differences among documents within a corpus account for a further 51\%. Model identity accounts for 2\%, the model-by-corpus interaction accounts for 2\%, and the remaining 28\% corresponds to differences particular to a model and a document. For stability, differences across corpora account for 15\% of the variance and differences across models account for 11\%. Some models are generally more self-consistent than others, but the largest component of the variance in stability (51\%) corresponds to differences particular to a model and a document. The stability of an extraction therefore depends heavily on which model codes which document. Appendix~\ref{app:benchmark-synthesis} provides decomposition and bootstrap intervals (Table~\ref{tab:benchmark-variance}).

The four corpora illustrate different challenges for LLM extraction. CT-Corpus and CUAD are both technically complex in that they feature specialized language. However, tagging the CT-Corpus largely requires recognizing entities and features in relatively standardized documents. Tagging the CUAD data requires identifying contractual provisions across longer, heterogeneous documents and determining whether those provisions satisfy the definitions in an externally specified taxonomy. The median contract is 4,690 words, compared with 341 words for a clinical-trial abstract. POLIANNA poses a related challenge: coders must map technical and policy language onto a research-defined schema, even though the documents are short (median 216 words). For this corpus, most of the errors the LLM coders make are omissions. The open-weight models recover only 52--58\% of the tags in the POLIANNA gold standard, and gpt-4o-mini recovers just 28\%.

MFRC presents a different challenge. Although the documents are short and do not require specialized technical knowledge, the coding task requires judgments about abstract concepts. Here, models produce stable classifications that frequently disagree with those of human coders (Llama 3.3 and Llama 4 Maverick return identical labels in all 20 coding passes for 80--84\% of comments). The two Llama models are almost equally stable on clinical trials and on moral sentiment, yet their accuracy is high on the first and low on the second. Kimi K2.5, by contrast, is less stable but about as accurate as, or more accurate than, either Llama model on all four tasks.

These contrasts suggest that when models have difficulty locating and classifying information, they may extract different labels across coding passes. When models apply a coding scheme differently from human coders, however, the models may produce consistent labels that differ from the human annotations. The corpora differ on several dimensions and use different procedures to construct the reference labels. Our comparisons therefore do not establish the independent effects of document length, schema breadth, or interpretive judgment. Indeed, CT-Corpus has the largest label vocabulary. Human agreement is also lower on POLIANNA and MFRC than on CT-Corpus, and CUAD does not release individual annotations. The accuracy scores therefore describe performance relative to the particular set of human-coded reference labels for each corpus. Within CT-Corpus, the tendency of Qwen3-235B to infer trial-design features that the gold standard from the C-TrO annotators does not assign provides additional evidence of the challenges associated with applying a coding rule (see \hyperref[sec:consistent-errors]{What Consistent Errors Reveal}).

\subsection*{What Repeated Coding and Model Agreement Can Tell Us}

Across the models and corpora in our benchmarks, higher run-to-run stability does not reliably indicate more accurate coding. This parallels a longstanding finding in the clustering-stability literature: reproducibility can reflect properties of the algorithm itself, regardless of solution quality~\citep{bendavid2006sober,vonluxburg2010clustering}. Instead, variation within a model and task is more informative. Labels extracted in every pass are more often correct than labels extracted in fewer than half the coding passes for all model--corpus pairs (Table~\ref{tab:benchmark-pit}).  Moreover, in 18 of the 20 model--corpus pairs, the frequency with which the other four models extract a label is more informative about whether that label appears in the reference annotations than the frequency from the original model alone. At the document level, the correlation between stability and F1, after removing model-by-corpus means, is 0.28 ($[0.25,0.31]$) and positive in 19 of 20 model--corpus pairs (Figure~\ref{fig:benchmark-variance}b). The correlation remains positive after accounting for document means across models.

Stability diagnostics can help researchers identify labels for additional scrutiny on new tasks. Repeated extraction and cross-model comparisons can therefore complement, but not replace, validation on a representative sample (Appendix~\ref{app:portability}).

We also examine whether filtering unstable labels improves extraction. Raising the label-frequency threshold removes some false positives. However, a threshold cannot recover tags that a model omits. For many model--corpus combinations, the stability threshold has little effect on accuracy. For POLIANNA, where the LLM coders often leave out relevant tags, a higher threshold can lower accuracy. This extends concerns about the effects of confidence-based filtering on LLM-generated datasets~\citep{wang2026assessing}. We report the full threshold comparisons in Appendix~\ref{app:benchmark-synthesis}.

\subsubsection*{What Consistent Errors Reveal}
\phantomsection\label{sec:consistent-errors}

Some labels that a model extracts in every pass do not appear in the human-coded reference labels. A stability threshold keeps these labels. Examining the text associated with the labels can reveal how the model applies the coding rule. Two of our benchmarks show that such errors can follow a coherent interpretation of the task. In both benchmarks, that interpretation differs from the interpretation the human coders applied.

For the clinical trials, most of the consistent errors from Qwen3-235B are trial-design features that the abstract implies but does not state. The C-TrO annotation guidelines, distributed with the corpus, define each annotation as an entity type attached to a span of text (p.~5). The guidelines illustrate trial-design features with words such as ``parallel'', ``randomized'', and ``multi-center'' (p.~12). A design feature that an abstract implies but does not name therefore has no span of text to annotate. Each of the 42 abstracts labeled ``prospective'' in the C-TrO gold standard uses the word. Qwen3-235B labels 116 further abstracts ``prospective'' in all 20 coding passes. Only 5 of these 116 abstracts use the word, and 107 describe a randomized trial. A conventional randomized clinical trial assigns participants to interventions before measuring their outcomes. The model appears to infer a prospective design from descriptions of randomization. A parallel-group design assigns participants to different intervention groups that are followed over the same period. The model also appears to infer this design rather than limiting the label to abstracts that explicitly name the design. Qwen3-235B adds ``parallel-group'' to 78 abstracts in all 20 coding passes, and none of those 78 abstracts uses the word ``parallel''. The single greedy pass at $T = 0$ exhibits the same pattern of inferred design features. These inferred features explain why only 76\% of the classes that Qwen3-235B extracts in every pass are in the C-TrO gold standard, compared to 91--94\% for the other four models (Table~\ref{tab:benchmark-pit}). Some inferred features may describe the underlying trials correctly. However, assigning features that the reference annotators did not assign produces errors for this benchmark. These errors erase the 0.29 difference in prospective designs between glaucoma and diabetes trials that the C-TrO gold standard shows (Appendix~\ref{app:benchmark}).

For the Reddit comments, the five LLM coders agree with each other more closely than the human coders agree with each other. For the LLMs, we compare the label set from a single coding pass by one model with the set from a single coding pass by a different model. For the humans, we compare the label sets from two individual coders. Two coding passes from different models have a mean Jaccard similarity of 0.54 per comment. Across the ten pairs of models, the mean ranges from 0.41 to 0.70. The mean Jaccard similarity between two human coders is 0.41 (Table~\ref{tab:benchmark-overview}). The 95\% bootstrap interval for the difference between the LLM coders and the human coders runs from 0.09 to 0.16. The least similar pair of models, gpt-4o-mini and Llama 4 Maverick, agrees about as closely as two human coders. The mean Jaccard similarity between a single pass from a model and a single human coder ranges from 0.28 to 0.46 across models. The disagreement also has a common direction. The LLM coders call 14--40\% of comments non-moral, versus 53\% in the majority vote of the three human coders. All five models also find more appeals to equality in US-politics comments than the human coders do. The LLM coders therefore share a reading of the codebook that finds moral content in more comments. The majority vote of the human coders identifies moral content in fewer comments. When a coding guide leaves this much room for judgment, the benchmark gives us no independent standard for deciding which reading is correct.

These two cases suggest a practical step for researchers. Because a stability threshold keeps consistent errors, researchers can sample documents for a particular label that a model extracts consistently and check whether the assignments follow the codebook. For the clinical trials, examining the abstracts that Qwen3-235B labels ``prospective'' would reveal instances in which the model appears to infer the design from randomization. A clarification in the prompt could then address that inference. We did not test such a revision.

The benchmarks thus distinguish between detecting extraction variation and establishing measurement validity. The task matters both for extraction quality and for what can be learned from observable model behavior.

\subsection*{Does Reasoning Help?}
\phantomsection\label{sec:reasoning}

Our default configuration does not use the reasoning feature of some LLMs, in which the model writes out intermediate text before it answers. One might expect that step to bring the LLM coders closer to the human coders. We test this intuition with the two of our five models (Kimi K2.5 and Qwen3-235B-Instruct-2507) that offer a reasoning version.\footnote{For the Kimi model, we turned on its reasoning mode; for the Qwen model, we used Qwen3-235B-Thinking-2507, which is trained from the same base model as Qwen3-235B-Instruct-2507.} We reran our corpus analysis with reasoning on, using the same prompts, schemas, and 20 coding passes per document. We used the sampling settings each developer recommends for reasoning (Appendix~\ref{app:reasoning-runs}). We ran Kimi K2.5 on all four corpora and Qwen3-235B on the clinical trials, the policy texts, and the Reddit comments. We did not run the Qwen reasoning model on the contracts, because reasoning over the long contracts was too expensive for our compute budget (Appendix~\ref{app:reasoning-runs}).

\begin{figure}[htbp]
\centering
\includegraphics[width=\textwidth]{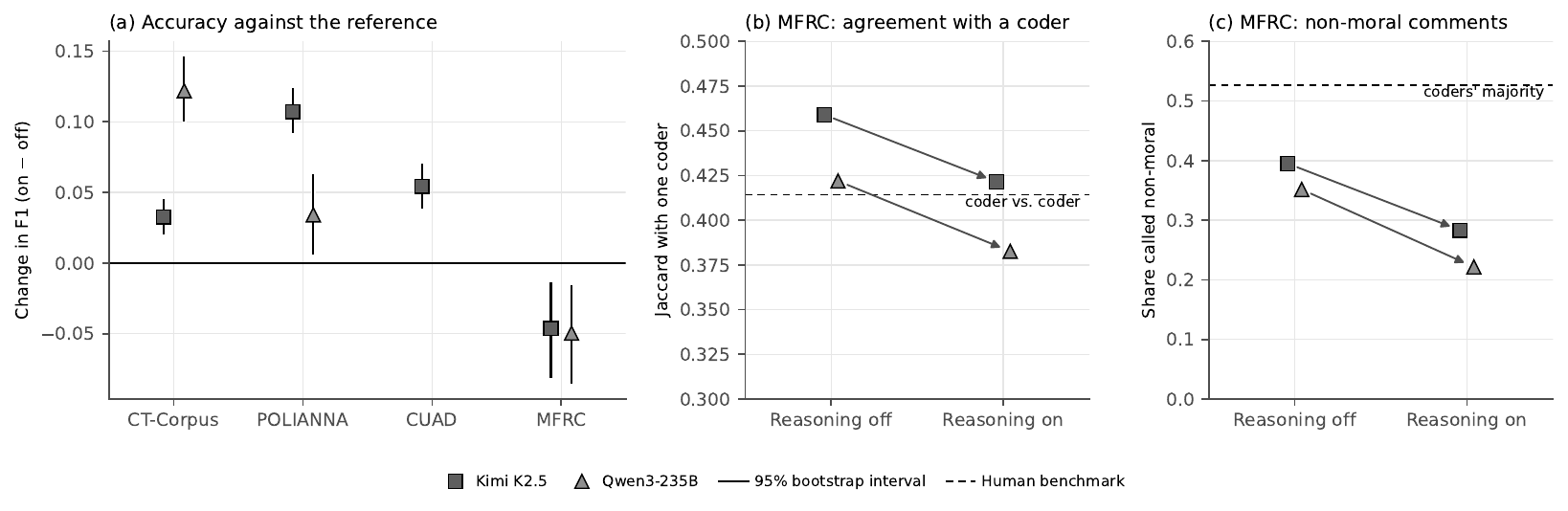}
\caption{Comparison of the configurations with and without reasoning, for the two models with reasoning versions. (a) Change in F1 of the stability-filtered set ($\tau = 0.8$) versus the human-coded reference labels for each corpus, with 95\% bootstrap intervals over documents (over laws for POLIANNA). (b) Reddit comments: mean Jaccard similarity of a single pass with a single human coder; the dashed line is the agreement of two human coders. (c) Reddit comments: share of comments that the stability-filtered set calls non-moral; the dashed line marks the share assigned the non-moral label in the majority vote of the three coders.}
\label{fig:reasoning}
\end{figure}

In the configurations with reasoning, F1 compared to the reference annotations is higher on the clinical trials, policy texts, and contracts. For the task of tagging moral sentiment, F1 is lower for both models (Figure~\ref{fig:reasoning}a; Table~\ref{tab:reasoning}). The Qwen reasoning model is less likely to assign trial-design features not in the clinical-trial reference annotations: Qwen3-235B labels 5 abstracts ``prospective'' in every pass where the C-TrO gold standard does not, instead of 116, and all 5 of those abstracts use the word. Kimi K2.5 gains most on the policy texts, where F1 rises by 0.11. On the policy texts, F1 for the Qwen reasoning model rises slightly. The mean Jaccard similarity across coding passes falls by 0.17. For the Reddit comments, turning on reasoning reduces the mean Jaccard similarity between the labels from a single model pass and those from a single human coder (Figure~\ref{fig:reasoning}b--c; Table~\ref{tab:reasoning-mfrc}). With reasoning on, Kimi K2.5 and Qwen3-235B assign the non-moral label to 28\% and 22\% of comments, respectively. The corresponding shares without reasoning are 40\% and 35\%, compared with 53\% in the majority vote of the three human coders. In the reasoning configurations, the estimated difference in appeals to equality between US-politics and everyday-morality comments narrows, from 0.13 to 0.10 for Kimi K2.5 and from 0.15 to 0.08 for Qwen3-235B, but the bootstrapped interval for each model still excludes the human estimate of $-0.01$. Many of the consistent errors on the Reddit comments also survive: of the labels that each model extracts wrongly in every pass without reasoning, 48\% (Kimi K2.5) and 39\% (Qwen3-235B) are still extracted in every pass with reasoning on. Thus, the reasoning configurations reproduce much of the disagreement with the human coders, although they yield somewhat more similar estimates of the difference in appeals to equality.

The configurations with reasoning also produce variation across coding passes. For the Reddit comments, the LLM coders write longer reasoning for the comments on which their labels vary more: the rank correlation between the length of the reasoning and the stability of the labels is $-0.83$ for Kimi K2.5 and $-0.77$ for Qwen3-235B. Reasoning also adds cost. The median reasoning for a Reddit comment runs to about 6{,}000--7{,}000 characters, and the median for a clinical-trial abstract, a policy text, or a contract runs to 14{,}000--29{,}000 characters. The configurations with reasoning use the developers' recommended sampling settings and a larger output limit. The Qwen comparison also uses two different checkpoints. We therefore cannot attribute the differences in accuracy or stability to reasoning alone. Adding Kimi K2.5 with reasoning to the variance decomposition of document-level accuracy leaves the shares nearly unchanged: differences between corpora and between documents account for 67\% of the variance, and model identity for 2\%.

\subsection*{Consequences for Substantive Estimates}
\phantomsection\label{sec:substantive-estimates}

\subsubsection*{Estimates from the Benchmark Corpora}

The differences in extraction quality carry through to the estimates researchers compute from the resulting data. For the clinical trials, the 95\% bootstrapped intervals around the label shares estimated from the LLM-coded datasets contain the prevalence in the gold standard from the C-TrO annotators for 64--84\% of labels. For the policy texts and contracts, this share falls to 13--38\%. Estimates of differences between groups are generally closer to the reference estimates, although this varies by label. Propagating variation across coding passes can raise the share of bootstrapped intervals that contain the estimate from the human-coded reference labels. Propagation does not address errors shared across coding passes (Table~\ref{tab:benchmark-downstream}; \citealp{egami2023using,teblunthuis2024misclassification,baumann2025llmhacking}).

The moral-sentiment task shows a difference between the model-coded and human-coded estimates that all five models share. All five models estimate that appeals to equality are more common in US-politics comments than in everyday-morality comments (differences of 0.13--0.20). The majority vote of the three human coders shows essentially no difference ($-0.01$). All five models also estimate fewer non-moral comments in US politics than in everyday morality. The human-coded estimates instead show a positive difference in non-moral comments between the two groups, although the majority-vote interval includes zero. These discrepancies persist with other aggregations of the human labels and in both the consensus and the propagated datasets. Agreement across models does not reveal the divergence from the human annotations.

\subsubsection*{Application: Critical Materials Investments}
\phantomsection\label{sec:application-validation}

The benchmarks allow us to compare estimates from LLM-coded datasets with estimates from human-coded reference datasets. Researchers often want to use LLMs to build datasets for which no such reference exists. We examine this problem with records of public investment in critical materials. Industrial policy has historically been difficult to measure~\citep{juhasz2024new}, and recent work uses text to classify industrial policy interventions~\citep{juhasz2025measuring,fang2025decoding}. Project-level records can provide information about specific activities in the value chain that is obscured by aggregated trade data. Identifying refining and processing activities is particularly important for policy because these stages of the critical materials value chain remain concentrated~\citep{international2025global,kannan2025digging}.

We compiled 249 project descriptions from the European Union, the United States, Japan, and South Korea. We prioritized programs with comprehensive project-level documentation. For the Department of Defense, we also include publicly announced awards and records from the Department's investment tracker, which do not cover all awards. We developed a materials taxonomy with 40 material families and 155 specific materials, and a value-chain schema that distinguishes individual processing stages and groups them into broader categories. Identifying a material often requires recognizing technical terminology in the text. Assigning a processing stage may require the coder to identify a chemical process and determine where the process lies in the value chain. For each project, we run each of the four open-weight models 20 times at temperature 0.4 and once at temperature zero. Appendix~\ref{app:critical-data} describes the sources, taxonomies, extraction procedure, and coverage limitations.

Three non-specialist human coders independently annotated a sample of 57 projects (one coder skipped one project). At the material-family level, mean pairwise Jaccard similarity ranges from 0.66 to 0.75. For fine-grained processing stages, the similarity ranges from 0.18 to 0.27. A majority of coders agree on 43 projects at the broader value-chain-category level but only 25 at the exact-stage level. The most frequent disagreements concern the distinction between upstream and midstream activities: category-specific Krippendorff's $\alpha$ is 0.46 for upstream and 0.15 for midstream. The LLMs also differ in their assignments of processing stages. We have no expert-adjudicated reference for these records. Appendices~\ref{app:critical-human} and~\ref{app:model-comparison} report the detailed comparisons.

\begin{figure}[htbp]
\centering
\includegraphics[width=\textwidth]{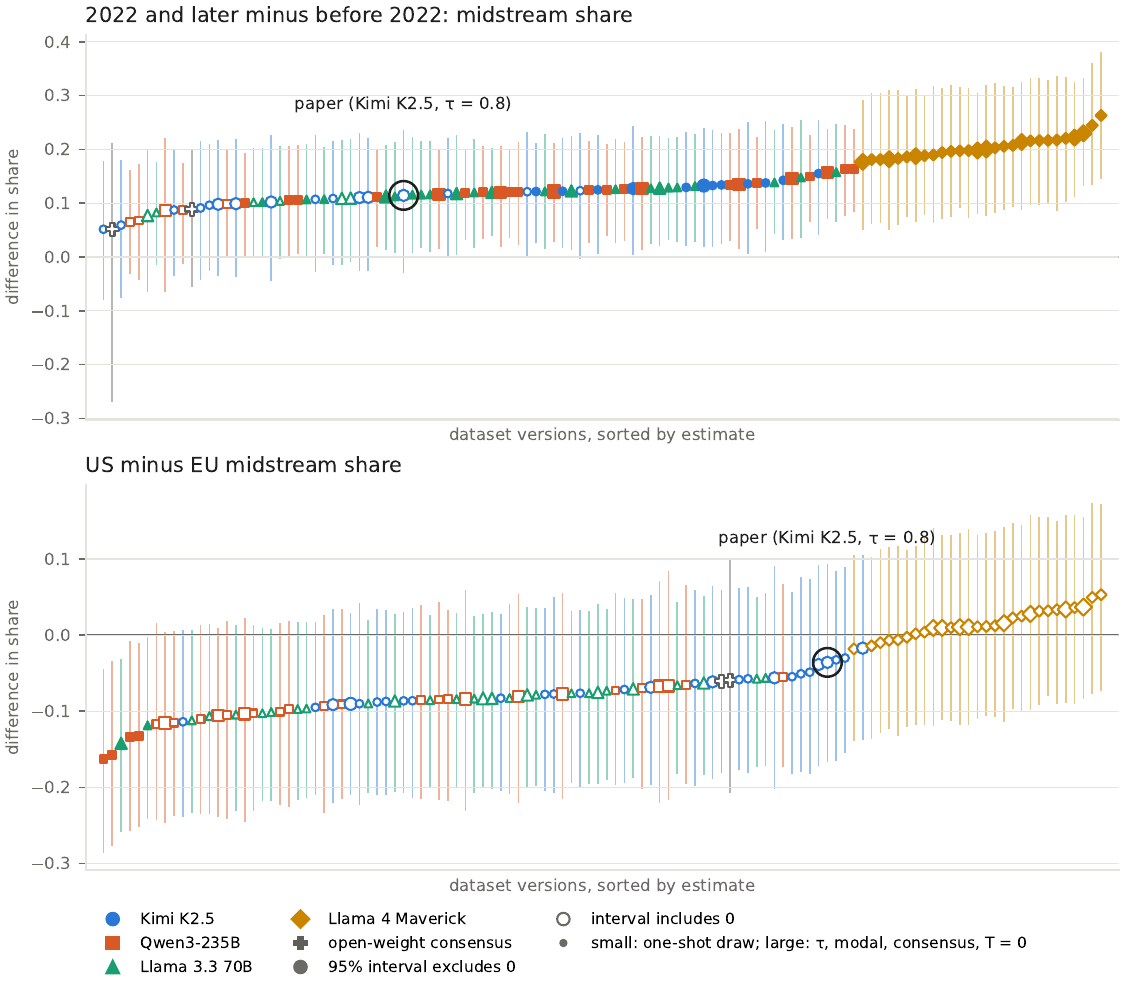}
\caption{Outcome differences in the estimated share of projects coded as applying to the midstream of the value chain for 114 versions of the critical materials dataset based on LLM text extraction. The top panel compares projects from 2022 onward with earlier projects. The bottom panel compares US projects with EU projects. The points are sorted by estimate and shown with 95\% project-bootstrap intervals ($B = 1{,}000$). Solid points are the specifications for which the bootstrapped interval around the estimate excludes zero.}
\label{fig:spec-curve}
\end{figure}

\label{sec:multiverse}
We produce 114 versions of the dataset using four open-weight models and the same 249 source records. The 114 versions differ in the model, the extraction pass, the retention threshold, and the consensus rule. We compare two quantities across the versions in a specification-curve analysis~\citep{baumann2025llmhacking,reiter2026instrument,steegen2016multiverse,simonsohn2020specification}. The first is the change in the share of project--material--stage triplets assigned to midstream activities between projects announced before 2022 and projects announced from 2022 onward. The second is the difference in the same share between US and EU projects. Neither quantity measures the share of investment dollars. Figure~\ref{fig:spec-curve} shows both comparisons, and Appendix~\ref{app:critical-sensitivity} describes the full design.

All 114 versions show a rise in midstream share among projects from 2022 onward relative to earlier projects. In the dataset we construct using Kimi K2.5 and a stability threshold of $\tau=0.8$, the increase in midstream share is 0.11 (95\% bootstrapped interval $[-0.03,0.24]$). In 79\% of single-pass datasets, the bootstrapped interval around the estimated increase excludes zero. The bootstrapped interval around the increase estimated from the greedy extraction for each open-weight model also excludes zero. Stricter thresholds and consensus rules remove projects and change the composition of the sample on which the comparison between earlier and later projects rests.

The estimated US minus EU difference ranges from about $-0.16$ to $+0.05$. The versions from Kimi K2.5, Qwen3-235B, Llama 3.3, and the consensus rules all assign a smaller share of US triplets to midstream stages than of EU triplets. Llama 4 Maverick produces a near-zero difference, positive in 22 of its 28 versions. Without expert-adjudicated labels, we cannot establish which estimate is closest to the distribution of activities described in the records.

\label{sec:stability-diagnostics}
Filtering for stability also changes the composition of the dataset. At $\tau=0.8$, the Kimi K2.5 dataset contains 577 triplets from 210 of the original 249 projects. The 39 dropped projects produced no triplets that met the retention threshold. The upstream share of the retained triplets rises from 37.1\% at $\tau=0.5$ to 46.3\% at $\tau=0.9$ (Table~\ref{tab:tau-sensitivity}). When distinctions among particular processing stages are difficult for the model to make consistently, filtering can disproportionately remove the records or labels associated with those stages. A researcher who filters the data for stability may thus change the set of activities represented in the data.

\section*{Discussion and Conclusion}

LLMs let researchers build datasets from records that previously required substantial investment to gather and harmonize. In our benchmarks, differences among corpora and among documents within corpora account for 68\% of the variance in document-level F1. Model identity accounts for 2\%. Standardized technical language can be coded accurately (best F1 0.88 on the clinical-trial abstracts). Locating relevant information in long documents or mapping text onto an analytical taxonomy poses additional challenges. Interpretive tasks present a further problem: the LLM coders can produce stable classifications that differ systematically from human judgments.

The moral-sentiment benchmark raises a question for research that compares judgment-heavy measures across datasets or over time. The LLM coders in our benchmark apply an interpretive codebook consistently. The LLM coders also apply that codebook differently from the human coders (see \hyperref[sec:consistent-errors]{What Consistent Errors Reveal}). A dataset coded by LLMs and a dataset coded by humans with the same codebook can therefore differ systematically even when each dataset is internally reliable. Comparisons of moral, framing, or sentiment measures between corpora coded before and after researchers adopted LLM coding may then reflect the change in coder as well as any change in the texts. Researchers who extend a human-coded series with LLM coding can measure this difference directly, by having the LLM recode a sample of the documents that humans coded and reporting the gap between the two codings alongside the extended series.

Our results suggest that researchers should begin by examining what the coding scheme asks a coder to do. Coding explicitly named entities in standardized documents differs from locating provisions in a long contract or applying a codebook that requires interpretive judgment. Repeated passes and comparisons across models can help researchers identify labels to review. However, even labels that several models extract consistently may not reflect the way human coders apply a codebook.

The critical materials application shows why researchers should also examine the composition of datasets for which reference labels are unavailable. Filtering for stability removes more labels in some stages of the value chain than in others. The US--EU comparison is also sensitive to which model codes the records. The comparisons show how the choice of model and retention rule can affect estimates of industrial policy priorities. Establishing which classifications are accurate requires additional validation. The records also cover only publicly documented projects within the selected programs.

Our conclusions are subject to several caveats. First, our design compares corpora that differ on several dimensions at once, so out comparison does not isolate the effects of technical knowledge, document length, schema design, or interpretive discretion. Second, the four benchmark corpora have been public for several years. The LLMs may have seen the texts or the annotations in training, so the benchmarks may overstate accuracy on unseen text~\citep{sainz2023nlp}. Third, the reference labels for each corpus reflect the judgments of the human coders who built those labels. For the moral-sentiment task, the benchmark provides no independent standard for deciding whether the human coders or the LLM coders read the codebook correctly. Within these limits, the results show why researchers using AI to extend their empirical reach need to examine individual labels, which records and categories survive extraction, and how those choices shape their findings.

We propose four takeaways for research coding tasks. First, evaluate the task itself: identify whether the desired information is consistently formatted or whether the target information requires technical or interpretive judgment. Select models on task-specific labeled examples where possible. Second, use repeated coding passes and multiple models to identify disputed labels and documents that merit additional human review. Third, our results indicate that analysts should treat retention and consensus rules as analytic choices with potential implications for findings. Researchers can compute the estimates of interest on several reasonable versions of the dataset and report how the estimates change. 

Finally, our results underscore the continued importance of representative human validation, including stable labels and potential omissions. Reviewing the source documents alongside the assigned labels can show whether the model applies the codebook as the human coders did. For example, examining several abstracts labeled ``prospective'' by Qwen3-235B would reveal inferred trial-design features. For judgment-heavy measures, researchers who extend a human-coded series with LLM coding should also have the LLM recode a sample of the human-coded documents and report the gap between the two codings. 

Existing methods for correcting errors in automated measurements require a sample of validated
annotations~\citep{egami2023using,angelopoulos2023ppi}. Our results suggest that researchers can identify some potential measurement problems without such a sample. However, filtering for labels that a model extracts consistently does not remove errors that the model makes consistently. Stability information helps researchers identify individual labels for review but is less informative about the overall accuracy of the dataset or the accuracy of the estimates researchers compute from the data. For example, reviewing the 10\% of documents with the highest predicted risk finds only 11--16\% of errors. In the critical materials case, the human coders and the LLMs frequently disagree about processing stages that are of particular interest to policymakers. Choices about which model to use and which labels to keep change the distribution of activities in the resulting dataset. Researchers using LLMs to build data at scale must design validation strategies that go beyond stability and examine both consistent errors and systematic differences between how LLMs and humans apply a coding scheme.

\bibliographystyle{apalike}
\bibliography{references}

@book{krippendorff2018content,
  title={Content Analysis: An Introduction to Its Methodology},
  author={Krippendorff, Klaus},
  year={2018},
  edition={4},
  publisher={SAGE Publications}
}

@inproceedings{fu2023estimating,
  title={Estimating Large Language Model Capabilities without Labeled Test Data},
  author={Fu, Harvey and Ye, Qinyuan and Xu, Albert and Ren, Xiang and Jia, Robin},
  booktitle={Findings of the Association for Computational Linguistics: EMNLP 2023},
  pages={9530--9546},
  year={2023},
  doi={10.18653/v1/2023.findings-emnlp.639}
}

@inproceedings{baek2022agreement,
  title={Agreement-on-the-Line: Predicting the Performance of Neural Networks under Distribution Shift},
  author={Baek, Christina and Jiang, Yiding and Raghunathan, Aditi and Kolter, J. Zico},
  booktitle={Advances in Neural Information Processing Systems},
  volume={35},
  pages={19274--19289},
  year={2022}
}

@inproceedings{garg2022leveraging,
  title={Leveraging Unlabeled Data to Predict Out-of-Distribution Performance},
  author={Garg, Saurabh and Balakrishnan, Sivaraman and Lipton, Zachary C. and Neyshabur, Behnam and Sedghi, Hanie},
  booktitle={International Conference on Learning Representations},
  year={2022},
  url={https://openreview.net/forum?id=wcrff7Gh0RR}
}

@inproceedings{shen2024thermometer,
  title={Thermometer: Towards Universal Calibration for Large Language Models},
  author={Shen, Maohao and Das, Subhro and Greenewald, Kristjan and Sattigeri, Prasanna and Wornell, Gregory W. and Ghosh, Soumya},
  booktitle={Proceedings of the 41st International Conference on Machine Learning},
  series={Proceedings of Machine Learning Research},
  volume={235},
  pages={44687--44711},
  year={2024},
  publisher={PMLR},
  url={https://proceedings.mlr.press/v235/shen24c.html}
}

@inproceedings{xiong2024can,
  title={Can {LLMs} Express Their Uncertainty? An Empirical Evaluation of Confidence Elicitation in {LLMs}},
  author={Xiong, Miao and Hu, Zhiyuan and Lu, Xinyang and Li, Yifei and Fu, Jie and He, Junxian and Hooi, Bryan},
  booktitle={International Conference on Learning Representations},
  year={2024}
}

@inproceedings{ovadia2019can,
  title={Can You Trust Your Model's Uncertainty? Evaluating Predictive Uncertainty under Dataset Shift},
  author={Ovadia, Yaniv and Fertig, Emily and Ren, Jie and Nado, Zachary and Sculley, D. and Nowozin, Sebastian and Dillon, Joshua and Lakshminarayanan, Balaji and Snoek, Jasper},
  booktitle={Advances in Neural Information Processing Systems},
  volume={32},
  year={2019}
}

@inproceedings{jacobs2021measurement,
  title={Measurement and Fairness},
  author={Jacobs, Abigail Z. and Wallach, Hanna},
  booktitle={Proceedings of the 2021 ACM Conference on
             Fairness, Accountability, and Transparency},
  pages={375--385},
  year={2021},
  doi={10.1145/3442188.3445901}
}

@article{pavlick2019inherent,
  title={Inherent Disagreements in Human Textual Inferences},
  author={Pavlick, Ellie and Kwiatkowski, Tom},
  journal={Transactions of the Association for Computational
           Linguistics},
  volume={7},
  pages={677--694},
  year={2019},
  doi={10.1162/tacl_a_00293}
}

@article{uma2021learning,
  title={Learning from Disagreement: A Survey},
  author={Uma, Alexandra N. and Fornaciari, Tommaso and
          Hovy, Dirk and Paun, Silviu and Plank, Barbara
          and Poesio, Massimo},
  journal={Journal of Artificial Intelligence Research},
  volume={72},
  pages={1385--1470},
  year={2021},
  doi={10.1613/jair.1.12752}
}

@article{liu2024lost,
  title={Lost in the Middle: How Language Models Use
         Long Contexts},
  author={Liu, Nelson F. and Lin, Kevin and Hewitt, John
          and Paranjape, Ashwin and Bevilacqua, Michele
          and Petroni, Fabio and Liang, Percy},
  journal={Transactions of the Association for Computational
           Linguistics},
  volume={12},
  pages={157--173},
  year={2024},
  doi={10.1162/tacl_a_00638}
}

@inproceedings{gligoric2025unconfident,
  title={Can Unconfident {LLM} Annotations Be Used
         for Confident Conclusions?},
  author={Gligori{\'c}, Kristina and Zrnic, Tijana
          and Lee, Cinoo and Cand{\`e}s, Emmanuel
          and Jurafsky, Dan},
  booktitle={Proceedings of the 2025 Conference of the
             Nations of the Americas Chapter of the
             Association for Computational Linguistics:
             Human Language Technologies
             (Volume 1: Long Papers)},
  pages={3514--3533},
  year={2025},
  publisher={Association for Computational Linguistics},
  doi={10.18653/v1/2025.naacl-long.179},
  url={https://aclanthology.org/2025.naacl-long.179/}
}

@article{hamidieh2026complementing,
  title={Complementing Self-Consistency with Cross-Model
         Disagreement for Uncertainty Quantification},
  author={Hamidieh, Kimia and Thost, Veronika and
          Gerych, Walter and Yurochkin, Mikhail and
          Ghassemi, Marzyeh},
  journal={arXiv preprint arXiv:2604.17112},
  year={2026},
  eprint={2604.17112},
  archivePrefix={arXiv},
  primaryClass={cs.AI},
  url={https://arxiv.org/abs/2604.17112}
}

@inproceedings{kapoor2024large,
  title={Large Language Models Must Be Taught to Know
         What They Don't Know},
  author={Kapoor, Sanyam and Gruver, Nate and
          Roberts, Manley and Collins, Katherine and
          Pal, Arka and Bhatt, Umang and Weller, Adrian and
          Dooley, Samuel and Goldblum, Micah and
          Wilson, Andrew Gordon},
  booktitle={Advances in Neural Information Processing Systems},
  volume={37},
  year={2024},
  url={https://arxiv.org/abs/2406.08391}
}

@article{wang2026assessing,
  title={Assessing and Mitigating Miscalibration in
         {LLM}-Based Social Science Measurement},
  author={Wang, Jinyuan and Deng, Ningyuan and Yang, Yi},
  journal={arXiv preprint arXiv:2605.11954},
  year={2026},
  eprint={2605.11954},
  archivePrefix={arXiv},
  primaryClass={cs.AI},
  url={https://arxiv.org/abs/2605.11954}
}

@inproceedings{schroeder2025human,
  title={Just Put a Human in the Loop? Investigating
         {LLM}-Assisted Annotation for Subjective Tasks},
  author={Schroeder, Hope and Roy, Deb and Kabbara, Jad},
  booktitle={Findings of the Association for Computational
             Linguistics: {ACL} 2025},
  pages={25771--25795},
  year={2025},
  publisher={Association for Computational Linguistics},
  doi={10.18653/v1/2025.findings-acl.1323},
  url={https://aclanthology.org/2025.findings-acl.1323/}
}

@article{nakamura2026observational,
  title={Observational Equivalence of {LLM} and Human
         Annotation},
  author={Nakamura, Kentaro and Tan, Jing Ling
          and Yean, George},
  journal={arXiv preprint arXiv:2609.22133},
  year={2026},
  eprint={2609.22133},
  archivePrefix={arXiv},
  primaryClass={cs.CL},
  url={https://arxiv.org/abs/2609.22133}
}

@inproceedings{bendavid2006sober,
  title={A Sober Look at Clustering Stability},
  author={Ben-David, Shai and von Luxburg, Ulrike
          and P{\'a}l, D{\'a}vid},
  booktitle={Learning Theory: 19th Annual Conference
             on Learning Theory},
  series={Lecture Notes in Computer Science},
  volume={4005},
  pages={5--19},
  year={2006},
  publisher={Springer},
  doi={10.1007/11776420_4}
}

@article{vonluxburg2010clustering,
  title={Clustering Stability: An Overview},
  author={von Luxburg, Ulrike},
  journal={Foundations and Trends in Machine Learning},
  volume={2},
  number={3},
  pages={235--274},
  year={2010},
  doi={10.1561/2200000008}
}

@article{parisi2014ranking,
  title={Ranking and Combining Multiple Predictors
         without Labeled Data},
  author={Parisi, Fabio and Strino, Francesco and
          Nadler, Boaz and Kluger, Yuval},
  journal={Proceedings of the National Academy of Sciences},
  volume={111},
  number={4},
  pages={1253--1258},
  year={2014},
  doi={10.1073/pnas.1219097111}
}

@inproceedings{jaffe2015estimating,
  title={Estimating the Accuracies of Multiple Classifiers
         without Labeled Data},
  author={Jaffe, Ariel and Nadler, Boaz and Kluger, Yuval},
  booktitle={Proceedings of the Eighteenth International
             Conference on Artificial Intelligence and Statistics},
  series={Proceedings of Machine Learning Research},
  volume={38},
  pages={407--415},
  year={2015},
  publisher={PMLR},
  url={https://proceedings.mlr.press/v38/jaffe15.html}
}

@inproceedings{jaffe2016unsupervised,
  title={Unsupervised Ensemble Learning with Dependent
         Classifiers},
  author={Jaffe, Ariel and Fetaya, Ethan and Nadler, Boaz
          and Jiang, Tingting and Kluger, Yuval},
  booktitle={Proceedings of the 19th International Conference
             on Artificial Intelligence and Statistics},
  series={Proceedings of Machine Learning Research},
  volume={51},
  pages={351--360},
  year={2016},
  publisher={PMLR},
  url={https://proceedings.mlr.press/v51/jaffe16.html}
}

@inproceedings{platanios2014estimating,
  title={Estimating Accuracy from Unlabeled Data},
  author={Platanios, Emmanouil Antonios and Blum, Avrim
          and Mitchell, Tom M.},
  booktitle={Proceedings of the 30th Conference on
             Uncertainty in Artificial Intelligence},
  year={2014},
  url={https://proceedings.mlr.press/r12/university14g.html}
}

@article{grimmer2013text,
  title={Text as Data: The Promise and Pitfalls of Automatic
         Content Analysis Methods for Political Texts},
  author={Grimmer, Justin and Stewart, Brandon M.},
  journal={Political Analysis},
  volume={21},
  number={3},
  pages={267--297},
  year={2013},
  publisher={Cambridge University Press},
  doi={10.1093/pan/mps028}
}

@article{hendrycks2021cuad,
  title={Cuad: An expert-annotated nlp dataset for legal contract review},
  author={Hendrycks, Dan and Burns, Collin and Chen, Anya and Ball, Spencer},
  journal={arXiv preprint arXiv:2103.06268},
  year={2021}
}

@article{trager2022moral,
  title={The moral foundations reddit corpus},
  author={Trager, Jackson and Ziabari, Alireza S and Rahmati, Elnaz and Davani, Aida Mostafazadeh and Golazizian, Preni and Karimi-Malekabadi, Farzan and Omrani, Ali and Li, Zhihe and Kennedy, Brendan and Chochlakis, Georgios and others},
  journal={arXiv preprint arXiv:2208.05545},
  year={2022}
}

@article{sewerin2023polianna,
  title={Towards understanding policy design through text-as-data approaches: The policy design annotations {(POLIANNA)} dataset},
  author={Sewerin, Sebastian and Kaack, Lynn H and K{\"u}ttel, Joel and Sigurdsson, Fride and Martikainen, Onerva and Esshaki, Alisha and Hafner, Fabian},
  journal={Scientific Data},
  volume={10},
  number={1},
  pages={896},
  year={2023},
  publisher={Nature Publishing Group UK, London}
}

@techreport{international2025global,
  title={Global Critical Minerals Outlook 2025},
  author={{International Energy Agency}},
  institution={International Energy Agency},
  address={Paris},
  year={2025}
}

@article{gilardi2023chatgpt,
  title={{ChatGPT} outperforms crowd workers for text-annotation tasks},
  author={Gilardi, Fabrizio and Alizadeh, Meysam and Kubli, Ma{\"e}l},
  journal={Proceedings of the National Academy of Sciences},
  volume={120},
  number={30},
  pages={e2305016120},
  year={2023},
  publisher={National Academy of Sciences}
}

@article{dagdelen2024structured,
  title={Structured information extraction from scientific text with large language models},
  author={Dagdelen, John and Dunn, Alexander and Lee, Sanghoon and Walker, Nicholas and Rosen, Andrew S and Ceder, Gerbrand and Persson, Kristin A and Jain, Anubhav},
  journal={Nature communications},
  volume={15},
  number={1},
  pages={1418},
  year={2024},
  publisher={Nature Publishing Group UK London}
}

@inproceedings{chepurova2024prompt,
  title={Prompt me one more time: A two-step knowledge extraction pipeline with ontology-based verification},
  author={Chepurova, Alla and Kuratov, Yurii and Bulatov, Aydar and Burtsev, Mikhail},
  booktitle={Proceedings of TextGraphs-17: Graph-based Methods for Natural Language Processing},
  pages={61--77},
  year={2024}
}

@inproceedings{deng2024information,
  title={Information extraction in low-resource scenarios: Survey and perspective},
  author={Deng, Shumin and Ma, Yubo and Zhang, Ningyu and Cao, Yixin and Hooi, Bryan},
  booktitle={2024 IEEE International Conference on Knowledge Graph (ICKG)},
  pages={33--49},
  year={2024},
  organization={IEEE}
}

@techreport{kannan2025digging,
  title={Digging Deep: Critical Mineral Supply Chains, Electric Vehicles, and the Role of Technological Innovation},
  author={Kannan, Sangita Gayatri and Toman, Michael A and Htun, Tinzar},
  year={2025},
  month=jan,
  type={Issue Brief},
  number={25-01},
  institution={Resources for the Future},
  url={https://www.rff.org/publications/issue-briefs/digging-deep-critical-mineral-supply-chains-electric-vehicles-and-the-role-of-technological-innovation/}
}

@article{camuffo2026variance,
  title={Variance-Aware LLM Annotation for Strategy Research: Sources, Diagnostics, and a Protocol for Reliable Measurement},
  author={Camuffo, Arnaldo and Gambardella, Alfonso and Kazemi, Saeid and Malachowski, Jakub and Pandey, Abhinav},
  journal={arXiv preprint arXiv:2601.02370},
  year={2026}
}

@unpublished{kim2018lobbyview,
  title={{LobbyView}: Firm-level lobbying \& congressional bills database},
  author={Kim, In Song},
  note={Working paper, MIT. \url{http://web.mit.edu/insong/www/pdf/lobbyview.pdf}},
  year={2018}
}

@article{grossmann2025introducing,
  title={Introducing CongressData and Correlates of State Policy},
  author={Grossmann, Matt and Lucas, Caleb and Yoel, Benjamin},
  journal={Scientific Data},
  volume={12},
  number={1},
  pages={1185},
  year={2025},
  publisher={Nature Publishing Group UK London}
}

@article{omari2025comprehensive,
  title={A comprehensive dataset of United States federal procurement from 1979 to 2023},
  author={Omari, Aymane and Alansari, Nasser and Libgober, Brian and Kaufman, Aaron R},
  journal={Scientific data},
  volume={12},
  number={1},
  pages={1368},
  year={2025},
  publisher={Nature Publishing Group UK London}
}

@misc{bonica2016database,
  title={Database on Ideology, Money in Politics, and Elections: Public version 2.0},
  author={Bonica, Adam},
  howpublished={Stanford University Libraries. \url{https://data.stanford.edu/dime}},
  year={2016}
}

@article{aroyo2015truth,
  title={Truth is a lie: Crowd truth and the seven myths of human annotation},
  author={Aroyo, Lora and Welty, Chris},
  journal={AI magazine},
  volume={36},
  number={1},
  pages={15--24},
  year={2015}
}

@article{ramirez2026lithium,
  author       = {Ramirez, Vanessa Bates},
  title        = {New Path to Battery-Grade Lithium Uses Electrochemistry: Mangrove Lithium’s Refinement May Ease a Key EV Bottleneck},
  journal      = {IEEE Spectrum},
  year         = {2026},
  month        = feb,
  day          = {26},
  url          = {https://spectrum.ieee.org/battery-grade-lithium-electrochemistry},
  note         = {3 min read}
}

@article{carpenter2020data,
  title={Data and methods for analyzing special interest influence in rulemaking},
  author={Carpenter, Daniel and Judge-Lord, Devin and Libgober, Brian and Rashin, Steven},
  journal={Interest Groups \& Advocacy},
  volume={9},
  number={3},
  pages={425--435},
  year={2020},
  publisher={Springer}
}

@article{delano2025bulk,
  title={Bulk Ingestion of Congressional Actions and Materials Dataset},
  author={Delano, Ryan and Rudkin, Aaron and Kim, In Song},
  journal={Scientific Data},
  volume={12},
  number={1},
  pages={1567},
  year={2025},
  publisher={Nature Publishing Group UK London}
}

@article{porter2025campaignview,
  title={CampaignView, a database of policy platforms and biographical narratives for congressional candidates},
  author={Porter, Rachel and Case, Colin R and Treul, Sarah A},
  journal={Scientific data},
  volume={12},
  number={1},
  pages={1237},
  year={2025},
  publisher={Nature Publishing Group UK London}
}

@inproceedings{purpura2006automated,
  title={Automated classification of congressional legislation},
  author={Purpura, Stephen and Hillard, Dustin},
  booktitle={Proceedings of the 2006 international conference on Digital government research},
  pages={219--225},
  year={2006}
}

@article{ziems2024can,
  title={Can large language models transform computational social science?},
  author={Ziems, Caleb and Held, William and Shaikh, Omar and Chen, Jiaao and Zhang, Zhehao and Yang, Diyi},
  journal={Computational Linguistics},
  volume={50},
  number={1},
  pages={237--291},
  year={2024}
}

@inproceedings{egami2023using,
  title={Using Imperfect Surrogates for Downstream Inference: Design-based Supervised Learning for Social Science Applications of Large Language Models},
  author={Egami, Naoki and Hinck, Musashi and Stewart, Brandon M and Wei, Hanying},
  booktitle={Advances in Neural Information Processing Systems},
  volume={36},
  year={2023}
}

@misc{reiter2026instrument,
  title={Reliable but Design-Sensitive: Instrument Uncertainty in {LLM} Annotation},
  author={Reiter, Thomas and Kern, Christoph and Miasnikov, Fedor and Nikolenko, Sofiia and Chew, Rob and Eckman, Stephanie and Kreuter, Frauke},
  howpublished={arXiv preprint arXiv:2609.35824},
  year={2026}
}

@article{farquhar2024semantic,
  title={Detecting hallucinations in large language models using semantic entropy},
  author={Farquhar, Sebastian and Kossen, Jannik and Kuhn, Lorenz and Gal, Yarin},
  journal={Nature},
  volume={630},
  number={8017},
  pages={625--630},
  year={2024},
  doi={10.1038/s41586-024-07421-0}
}

@inproceedings{wang2023selfconsistency,
  title={Self-consistency improves chain of thought reasoning in language models},
  author={Wang, Xuezhi and Wei, Jason and Schuurmans, Dale and Le, Quoc and Chi, Ed and Narang, Sharan and Chowdhery, Aakanksha and Zhou, Denny},
  booktitle={International Conference on Learning Representations (ICLR)},
  year={2023}
}

@article{alizadeh2024modelselection,
  title={Open-source {LLMs} for text annotation: a practical guide for model setting and fine-tuning},
  author={Alizadeh, Meysam and Kubli, Ma{\"e}l and Samei, Zeynab and Dehghani, Shirin and Zahedivafa, Mohammadmasiha and Bermeo, Juan Diego and Korobeynikova, Maria and Gilardi, Fabrizio},
  journal={Journal of Computational Social Science},
  volume={8},
  pages={17},
  year={2025},
  doi={10.1007/s42001-024-00345-9}
}

@misc{hilbig2026modelselection,
  title={Open-Weight {LLMs} Are Often Competitive with Commercial {APIs} for Political Science Text Classification},
  author={Hilbig, Hanno},
  howpublished={arXiv preprint arXiv:2605.19275},
  year={2026}
}

@misc{mclaren2026modelselection,
  title={Magic Words or Methodical Work? {Challenging} Conventional Wisdom in {LLM}-Based Political Text Annotation},
  author={McLaren, Lorcan and Cross, James and Krakowska, Zuzanna and Rauner, Robin and Schoonvelde, Martijn},
  howpublished={arXiv preprint arXiv:2603.26898},
  year={2026}
}

@misc{reiss2023testing,
  title={Testing the Reliability of {ChatGPT} for Text Annotation and Classification: A Cautionary Remark},
  author={Reiss, Michael V},
  howpublished={arXiv preprint arXiv:2304.11085},
  year={2023}
}

@article{tornberg2024best,
  title={Best Practices for Text Annotation with Large Language Models},
  author={T{\"o}rnberg, Petter},
  journal={Sociologica},
  volume={18},
  number={2},
  pages={67--85},
  year={2024},
  doi={10.6092/issn.1971-8853/19461}
}

@article{halterman2025codebook,
  title={Codebook {LLMs}: Evaluating {LLMs} as Measurement Tools for Political Science Concepts},
  author={Halterman, Andrew and Keith, Katherine A},
  journal={Political Analysis},
  year={2025},
  doi={10.1017/pan.2025.10017}
}

@misc{barrie2024promptstability,
  title={Prompt Stability Scoring for Text Annotation with Large Language Models},
  author={Barrie, Christopher and Palaiologou, Elli and T{\"o}rnberg, Petter},
  howpublished={arXiv preprint arXiv:2407.02039},
  year={2024}
}

@article{teblunthuis2024misclassification,
  title={Misclassification in Automated Content Analysis Causes Bias in Regression. {Can We Fix It? Yes We Can!}},
  author={TeBlunthuis, Nathan and Hase, Valerie and Chan, Chung-Hong},
  journal={Communication Methods and Measures},
  volume={18},
  number={3},
  pages={278--299},
  year={2024},
  doi={10.1080/19312458.2023.2293713}
}

@techreport{fang2025decoding,
  title={Decoding {China's} Industrial Policies},
  author={Fang, Hanming and Li, Ming and Lu, Guangli},
  institution={National Bureau of Economic Research},
  type={NBER Working Paper},
  number={33814},
  year={2025},
  doi={10.3386/w33814}
}

@unpublished{barrie_replication,
  title={Replication for Language Models},
  author={Barrie, Christopher and Palmer, Alexis and Spirling, Arthur},
  note={Working paper},
  year={2026}
}

@article{sanchezgraillet2022ctcorpus,
  title={An annotated corpus of clinical trial publications supporting schema-based relational information extraction},
  author={Sanchez-Graillet, Olivia and Witte, Christian and Grimm, Frank and Cimiano, Philipp},
  journal={Journal of Biomedical Semantics},
  volume={13},
  pages={14},
  year={2022},
  doi={10.1186/s13326-022-00271-7}
}

@article{dell2025deep,
  author={Dell, Melissa}, title={Deep Learning for Economists},
  journal={Journal of Economic Literature}, year={2025}, volume={63}, number={1},
  pages={5--58}, doi={10.1257/jel.20241733}}

@article{angelopoulos2023ppi,
  author={Angelopoulos, Anastasios N. and Bates, Stephen and Fannjiang, Clara and Jordan, Michael I. and Zrnic, Tijana},
  title={Prediction-powered inference}, journal={Science}, year={2023},
  volume={382}, number={6671}, pages={669--674}, doi={10.1126/science.adi6000}}

@misc{baumann2025llmhacking,
  author={Baumann, Joachim and R{\"o}ttger, Paul and Urman, Aleksandra and Wendsj{\"o}, Albert and Plaza-del-Arco, Flor Miriam and Gruber, Johannes B. and Hovy, Dirk},
  title={Large Language Model Hacking: Quantifying the Hidden Risks of Using {LLMs} for Text Annotation},
  year={2025}, howpublished={arXiv preprint arXiv:2509.08825}, doi={10.48550/arXiv.2509.08825}}

@misc{he2025nondeterminism,
  author={He, Horace and {Thinking Machines Lab}},
  title={Defeating Nondeterminism in {LLM} Inference},
  howpublished={Thinking Machines Lab: Connectionism (blog), 10 September 2025. \url{https://thinkingmachines.ai/blog/defeating-nondeterminism-in-llm-inference/}},
  year={2025}, doi={10.64434/tml.20250910}}

@inproceedings{manakul2023selfcheckgpt,
  author={Manakul, Potsawee and Liusie, Adian and Gales, Mark},
  title={{SelfCheckGPT}: Zero-Resource Black-Box Hallucination Detection for Generative Large Language Models},
  booktitle={Proceedings of the 2023 Conference on Empirical Methods in Natural Language Processing},
  year={2023}, pages={9004--9017}, doi={10.18653/v1/2023.emnlp-main.557}}

@inproceedings{sainz2023nlp,
  author={Sainz, Oscar and Campos, Jon Ander and Garc{\'i}a-Ferrero, Iker and Etxaniz, Julen and Lopez de Lacalle, Oier and Agirre, Eneko},
  title={{NLP} Evaluation in trouble: On the Need to Measure {LLM} Data Contamination for each Benchmark},
  booktitle={Findings of the Association for Computational Linguistics: EMNLP 2023}, year={2023},
  pages={10776--10787}, doi={10.18653/v1/2023.findings-emnlp.722}}

@article{juhasz2024new,
  author={Juh{\'a}sz, R{\'e}ka and Lane, Nathan and Rodrik, Dani},
  title={The New Economics of Industrial Policy}, journal={Annual Review of Economics},
  year={2024}, volume={16}, number={1}, pages={213--242}, doi={10.1146/annurev-economics-081023-024638}}

@techreport{juhasz2025measuring,
  author={Juh{\'a}sz, R{\'e}ka and Lane, Nathan and P{\'e}rez, Ver{\'o}nica},
  title={Measuring Industrial Policy: A Text-Based Approach},
  institution={National Bureau of Economic Research}, type={Working Paper}, number={33895},
  year={2025}, doi={10.3386/w33895}}

@article{steegen2016multiverse,
  title={Increasing transparency through a multiverse analysis},
  author={Steegen, Sara and Tuerlinckx, Francis and Gelman, Andrew and Vanpaemel, Wolf},
  journal={Perspectives on Psychological Science},
  volume={11},
  number={5},
  pages={702--712},
  year={2016}
}

@article{simonsohn2020specification,
  title={Specification curve analysis},
  author={Simonsohn, Uri and Simmons, Joseph P and Nelson, Leif D},
  journal={Nature Human Behaviour},
  volume={4},
  number={11},
  pages={1208--1214},
  year={2020}
}

\appendix
\clearpage
\setcounter{tocdepth}{2}
\renewcommand{\contentsname}{Appendix Contents}
\tableofcontents
\clearpage

\section{Probabilistic Extraction}
\label{app:probextraction}
Treating annotation outcomes as distributions provides
researchers with additional information about the extraction
process. First, doing so identifies unstable records and
categories for additional scrutiny. Second, this information
may help researchers choose where to deploy limited
validation resources. Related work has developed methods
for using uncertainty estimates to allocate human annotation
effort and for incorporating reference annotations into
downstream statistical inference~\citep{gligoric2025unconfident,
egami2023using,angelopoulos2023ppi}. Third, distributional
information about extraction stability allows researchers
to encode information about unit-level variation in
the extracted dataset.

Our probabilistic extraction has two parts. First, we constrain the output to the label vocabulary of the codebook. The fixed vocabulary constrains which labels the model can return~\citep{chepurova2024prompt, dagdelen2024structured, deng2024information}. Second, we treat each document as producing a distribution of possible label sets. We estimate that distribution by passing repeated samples from the model.

For each document, we limit the model to a predefined vocabulary and normalize its output to the matching schema. We request a predetermined number of coding passes ($R = 20$ in our implementation) with the same settings. Each successful coding pass $r$ produces a set of labels $T_{ir}$ for document $i$. Let $\mathcal{R}_i$ denote the set of successful coding passes and $R_i = |\mathcal{R}_i|$. When all passes succeed, $R_i=R$. The label frequency of a label $t$ is the share of successful passes that extract the label: $p_{it} = \frac{1}{R_i} \sum_{r\in\mathcal{R}_i} \mathbf{1}[t \in T_{ir}]$, where $\mathbf{1}$ is the indicator function.

We treat label frequency as a measure of how reproducible a label is, given fixed extraction parameters. Filtering based on $\tau$ represents an intuition that labels that recur across coding passes are more likely to be correct; we test that assumption at label level, across models, and at the level of the estimates researchers compute from the resulting dataset. Recent work on uncertainty quantification has distinguished
the ability to identify likely errors from the ability to
assign calibrated probabilities of correctness~\citep{kapoor2024large}. We evaluate both
properties in the benchmark analysis.
We impose a stability threshold $\tau \in (0, 1]$. We retain labels with $p_{it} \geq \tau$ and preserve the frequencies for sensitivity analysis. We keep any model-reported confidence levels for the labels that are included.

We measure the stability of the coding of a document with two quantities, using the successful coding passes. The first is the mean Jaccard similarity between the label sets of every pair of coding passes for the document. The second is the share of coding passes whose label set equals the most common label set for the document.

\section{Experiment Design and Execution}
\label{app:experiments}

This appendix provides the technical and implementation details for the \hyperref[sec:benchmarks]{Benchmark Design} section. We describe how we chose the corpora, the settings shared by every run, the models and the reasoning runs, and how we built and scored the downstream estimates. We then give the task, scoring, and results for each of the four corpora. Code, prompts, frozen samples, and every model output are in the replication files at \url{https://github.com/margaretfoster/large_language_measurement}.

\subsection{Benchmarks and Labeling Design}
\label{app:benchmark-selection}

 To test whether our initial findings hold beyond CT-Corpus and POLIANNA, we added two corpora that separate attributes confounded in our initial corpora: document length and structure, how technical the text is, how much interpretation the coding takes, and how well the human coders agree. In selecting the new corpora, we set three requirements: an open license that permits sending the text to hosted LLMs, released reference labels for a set of labels per document, and document metadata that gives a group comparison fixed in advance. For corpus selection, we treated restrictions on redistribution as a reason not to send the texts to a hosted LLM. 
  
 We screened twelve candidate corpora and found that CUAD (commercial contracts, explicit and factual, CC BY 4.0) and MFRC (Reddit comments, interpretive, CC BY 4.0, with the labels from every coder) best satisfied our requirements. We rejected several potential datasets: a second clinical corpus (EBM-NLP) because we could not establish that the license permitted our intended use and the corpus is similar to CT-Corpus; relation-annotated biomedical and materials-science corpora (BioRED, SOFC-Exp, MSPT) because their labels are nearly saturated, their content is too sparse, or they have no clear license; ContractNLI because ContractNLI is an entailment task with one annotation per document; and the Moral Foundations Twitter Corpus and the Media Frames Corpus because the text cannot be redistributed. We kept a hate-speech corpus with individual annotations in reserve, in case MFRC failed.

We fixed the two new samples, task mappings, prompts, run settings, and analysis plan. We committed these choices to the project repository before any model output on the test documents existed. Each prompt was written on eight dev documents and checked once with gpt-4o-mini (two coding passes each). We did not revise either prompt after that check.  This plan ruled out prompt engineering beyond the published codebook.

\subsection{Runs}
\label{app:benchmark-runs}

All four benchmarks use the same five models, described in Appendix~\ref{app:model-details}: gpt-4o-mini (the gpt-4o-mini-2024-07-18 snapshot), Kimi K2.5 on the University of Virginia's hosted service, and Qwen3-235B, Llama 3.3 70B, and Llama 4 Maverick served by us with vLLM 0.33.0 from pinned weights. Each document gets $R = 20$ coding passes at $T = 0.4$ with reasoning off, plus one greedy pass at $T = 0$, with an output limit of 2{,}000 tokens. We constrain the possible tags (output) to the coding schema from the corpus. Requests that failed on a server or connection error were re-sent. For the contract corpus, we raised the context length of the self-served models to 40{,}960 tokens.

Any reply that was cut off at the token limit or could not be parsed was passn once more; if the second reply also failed, we report that pass as missing. Missing coding passes are uncommon overall but concentrated in some documents. For the CT-Corpus, Kimi K2.5 lost 205 of 4{,}060 coding passes (5.0\%) and Qwen3-235B lost only 22 (0.5\%) coding passes. All of the failed coding passes were replies that repeated class names until the token limit. For the POLIANNA corpus, Llama 4 Maverick lost 20 of 8{,}080 (0.25\%). All other repeated-coding model--corpus combinations in the main benchmark returned every pass. For the single-pass ``greedy'' design, 16 replies on CT-Corpus ran past the token limit (13 from Kimi K2.5 and one each from gpt-4o-mini, Qwen3-235B, and Llama 4 Maverick); those abstracts have no greedy version for that model.

We compute the label frequency and the run-to-run stability for each document from the coding passes that returned a usable reply. We do not count a failed coding pass as a coding pass without labels. A few documents therefore have far fewer than 20 usable coding passes. Two CT-Corpus abstracts coded by Kimi K2.5 have only two usable coding passes each. When both the extracted label set and the reference label set for a document are empty, we count the F1 score and the Jaccard similarity as 1. When only one of the two sets is empty, both measures equal 0. The same rule applies to the Jaccard similarity between two coding passes.

\subsection{Model Details}
\label{app:model-details}

We used gpt-4o-mini through the OpenAI API, which resolves the \texttt{gpt-4o-mini} alias to the gpt-4o-mini-2024-07-18 snapshot. OpenAI deprecated that snapshot on 2026-10-14, and API access is scheduled to end on 2027-01-14. Kimi K2.5 (Moonshot AI) is an open-weight model served by the University of Virginia Research Computing GenAI service. We turned off the reasoning mode of Kimi K2.5 in the main runs (Appendix~\ref{app:reasoning-runs} describes the reasoning runs).

We served three more open-weight models from two developers ourselves. Qwen3-235B-A22B-Instruct-2507 (Alibaba) is a mixture-of-experts model with 235 billion parameters, 22 billion of them active per token. Llama 3.3 70B Instruct (Meta) is a dense 70-billion-parameter model. Llama 4 Maverick 17B-128E Instruct (Meta) is a mixture-of-experts model with about 400 billion parameters, 17 billion of them active. We ran Qwen3-235B and Llama 4 Maverick from the FP8 releases published by their developers and Llama 3.3 at full (BF16) precision. We served each model with vLLM 0.33.0 in a batch job on the University of Virginia high-performance computing cluster, on four NVIDIA A100 GPUs (Qwen3-235B, Llama 3.3) or four NVIDIA B200 GPUs (Llama 4 Maverick). The weights for each model are pinned to a fixed Hugging Face revision recorded in each run manifest. Output from every model was constrained to the response schema for the corpus. Llama 3.3 and Llama 4 are distributed under the Llama 3.3 and Llama 4 Community License Agreements (Built with Llama).

\subsection{Reasoning Runs}
\label{app:reasoning-runs}

For the reasoning comparison, we turned on the reasoning mode of Kimi K2.5 on the same University of Virginia service, at the settings Moonshot AI recommends for that mode ($T = 1.0$, top-$p$ = 0.95). We served Qwen3-235B-A22B-Thinking-2507 from the FP8 release, pinned to a fixed revision, with vLLM 0.33.0 on four A100 GPUs, at the settings Alibaba recommends ($T = 0.6$, top-$p$ = 0.95, top-$k$ = 20). Each document received 20 coding passes with the same prompts and response schemas as the main runs. We did not run a greedy pass. We raised the output limit to 16{,}000 tokens to leave room for the reasoning, and we kept the reasoning text of every pass in a separate file. The scoring, the stability threshold ($\tau = 0.8$), and the bootstrap are the same as in the main comparison; \texttt{benchmarks/reasoning\_arm.py} computes every figure in this comparison. We did not run Qwen3-235B-Thinking on the contracts: a single node of four A100 GPUs could not finish 20 coding passes of the long contracts with reasoning within our compute budget. Failed coding passes were handled as in the main runs. Kimi K2.5 lost 6 of 4{,}060 coding passes on the clinical trials, again to replies that repeated class names until the output limit. Qwen3-235B-Thinking returned every pass on the policy texts. Kimi K2.5 returned every pass on the contracts after we re-sent the requests that failed on connection errors. Neither Llama model has a reasoning version from Meta, and the reasoning successor to gpt-4o-mini does not allow the temperature to be set, so the comparison of reasoning on and off covers two of the five models.

\begin{table}[htbp]
\centering
\caption{Reasoning off and on, for the two models with a reasoning version. F1 of the stability-filtered set ($\tau = 0.8$) versus the human-coded reference labels, with the paired difference and its 95\% bootstrap interval; mean pairwise Jaccard stability of the 20 coding passes; the share of labels the model returns wrongly in every pass without reasoning that it still returns in every pass with reasoning on; and the median length of the reasoning per pass.}
\label{tab:reasoning}
\resizebox{\textwidth}{!}{

\begin{tabular}{llrrrrrrr}
\toprule
 & & \multicolumn{3}{c}{F1 vs.\ reference} & \multicolumn{2}{c}{Stability} & Consistent & Median \\
\cmidrule(lr){3-5} \cmidrule(lr){6-7}
Corpus & Model & Off & On & On $-$ off [95\% CI] & Off & On & errors kept & reasoning (chars) \\
\midrule
CT-Corpus & Kimi K2.5 & 0.88 & 0.92 & +0.03 [0.02, 0.04] & 0.90 & 0.92 & 47\% & 14{,}467 \\
CT-Corpus & Qwen3-235B & 0.77 & 0.90 & +0.12 [0.10, 0.15] & 0.88 & 0.90 & 11\% & 20{,}056 \\
POLIANNA & Kimi K2.5 & 0.61 & 0.72 & +0.11 [0.09, 0.12] & 0.77 & 0.75 & 34\% & 21{,}882 \\
POLIANNA & Qwen3-235B & 0.61 & 0.64 & +0.03 [0.01, 0.06] & 0.88 & 0.71 & 20\% & 29{,}196 \\
CUAD & Kimi K2.5 & 0.74 & 0.80 & +0.05 [0.04, 0.07] & 0.77 & 0.81 & 35\% & 22{,}206 \\
MFRC & Kimi K2.5 & 0.55 & 0.51 & $-$0.05 [$-$0.08, $-$0.01] & 0.86 & 0.78 & 48\% & 7{,}164 \\
MFRC & Qwen3-235B & 0.50 & 0.45 & $-$0.05 [$-$0.08, $-$0.02] & 0.94 & 0.76 & 39\% & 6{,}199 \\
\bottomrule
\end{tabular}
}
\end{table}

\begin{table}[htbp]
\centering
\caption{Reddit comments (MFRC), reasoning off and on. Shares come from the stability-filtered sets of labels; the human-coder column is the majority vote of the three human coders, except for agreement with a single coder, where the column scores coder against coder. The last row gives, for each model, the US-politics minus everyday-morality difference in appeals to equality, minus the same difference from the majority vote of the human coders. That row includes a 95\% bootstrapped interval around the gap between the two differences, from the same bootstrap samples of comments.}
\label{tab:reasoning-mfrc}
\resizebox{\textwidth}{!}{

\begin{tabular}{lrrrrr}
\toprule
 & Coders & \multicolumn{2}{c}{Kimi K2.5} & \multicolumn{2}{c}{Qwen3-235B} \\
\cmidrule(lr){3-4} \cmidrule(lr){5-6}
 &  & Off & On & Off & On \\
\midrule
Jaccard with a single coder & 0.41 & 0.46 & 0.42 & 0.42 & 0.38 \\
Run-to-run stability & -- & 0.86 & 0.78 & 0.94 & 0.76 \\
Share non-moral & 0.53 & 0.40 & 0.28 & 0.35 & 0.22 \\
Equality share, US politics & 0.06 & 0.20 & 0.16 & 0.25 & 0.15 \\
Equality share, everyday morality & 0.07 & 0.08 & 0.06 & 0.11 & 0.08 \\
Equality difference & $-$0.01 & 0.13 & 0.10 & 0.15 & 0.08 \\
\quad minus the coders' difference [95\% CI] & -- & +0.14 [0.07, 0.20] & +0.11 [0.06, 0.16] & +0.16 [0.08, 0.23] & +0.09 [0.03, 0.14] \\
\bottomrule
\end{tabular}
}
\end{table}

\subsection{Dataset Versions and Downstream Estimates}
\label{app:benchmark-design}

For each benchmark, we use the human-coded reference labels that appear in between 5\% and 95\% of the documents in the benchmark corpus. Labels outside that range are on virtually no documents ($ < 5\%$) or almost all of them ($> 95\%$), and are thus less useful for evaluating consistency. For each of these labels, we compute the share of documents carrying the label and the difference in that share between the two groups in the corpus. Each estimate has a 95\% bootstrap interval from 1{,}000 resamples of the documents (entire laws for the POLIANNA corpus), with the same resamples for every dataset.

We compute the label prevalences and differences between groups from the human-coded reference labels, from the labels of each individual human coder where available, and from the following versions of the dataset for each model:
\begin{itemize}
\item the single greedy pass at $T = 0$;
\item each of the 20 coding passes, used on its own as the whole extraction;
\item a stability-filtered extraction dataset, which keeps the labels extracted in at least a share $\tau$ of the coding passes, for $\tau \in \{0.5, 0.6, \dots, 1.0\}$;
\item a frequency-weighted version, which counts each label in proportion to its label frequency $p_{it}$, the share of coding passes for that document that contain the label. When every document has all 20 coding passes, the frequency-weighted estimate equals the average of the 20 single-pass estimates;
\item a version that uses the frequency-weighted point estimate and constructs a bootstrap interval that accounts for variation across coding passes. In each bootstrap replicate, this version takes the labels for each document from one randomly chosen pass for that document. The bootstrapped interval around this estimate therefore reflects variation across coding passes as well as across documents.
\end{itemize}
Two additional versions pool the models: the labels that at least four, or all five, models keep at $\tau = 0.8$.

The $r$-th single-pass version uses the $r$-th usable reply for each document. A document with fewer than $r$ usable replies does not appear in that version. Likewise, a document with no usable greedy reply does not appear in the greedy version for that model. We do not treat a missing reply as an empty label set. The pooled versions use only the documents that every model coded. Each version uses the same bootstrap resamples of documents. In each resample, we compute the estimate for a version from the resampled documents that the version contains.

We compare each dataset with the human-coded reference labels for its corpus in two ways.
\begin{itemize}
\item ``Interval contains reference'' (coverage) is the share of labels whose 95\% bootstrapped interval around the estimated share or difference contains the point estimate from the human-coded reference labels. The estimates from the reference labels and from the model versions are computed on the same documents. The gap between the reference estimate and the estimate from a model version is therefore extraction error. Except in the version that propagates variation across coding passes, the bootstrap interval reflects only variation across resamples of the documents. A low share of intervals containing the reference estimate indicates that differences from the reference labels are large relative to the reported sampling uncertainty. This comparison is not a test of statistical coverage of a population parameter.
\item ``Same conclusion'' compares the classification of an estimate (bootstrap interval above zero, below zero, or including zero) with the corresponding classification of the difference estimated from the human-coded reference labels.
\end{itemize}
Table~\ref{tab:benchmark-downstream} pools the 26 single-pass and stability-filtered versions for each model.

\subsection{CT-Corpus: Clinical Trial Abstracts}
\label{app:benchmark}

The CT-Corpus \citep{sanchezgraillet2022ctcorpus} is a corpus of abstracts from PubMed of clinical trials on glaucoma and type 2 diabetes, annotated against the Clinical Trial Ontology (C-TrO). The texts share many of the traits that make human extraction difficult to scale: texts are written by and for specialists and annotating abstracts means mapping content onto a fixed, hierarchical vocabulary. In this dataset, two pairs of trained annotators labeled every abstract independently, with one pair annotating diabetes abstracts and the other the glaucoma abstracts, and their annotations were then curated into one gold-standard annotation.

\underline{Task.} The unit of extraction is the set of C-TrO classes an abstract mentions in four fields: drugs, covering interventions and comparators (79 classes); endpoints, covering outcomes and adverse events (61); conditions (11); and trial-design features (10). The class hierarchy in the ontology gives us a coarser level, like our stage categories. Each class maps to its parent just below the field (peak, trough, and diurnal intraocular pressure all map to intraocular pressure; primary open-angle glaucoma maps to open-angle glaucoma), and classes with no intermediate parent stay as they are. We drop the field-level labels from the annotators (an unspecified drug or endpoint), since these labels do not identify particular classes in the field. The prompt lists the class names for each field and spells out the naming conventions in the corpus (for example, that ``Dorz/TimFC'' means a fixed combination of dorzolamide and timolol). We kept gold-standard annotations out of the prompts. Our response schema limits each field to its own list of classes. We wrote the prompt using eight abstracts from the training split of the corpus and discarded those eight abstracts from our evaluation. The evaluation set has 203 abstracts.

\underline{Missing coding passes.} In the 227 coding passes we report as missing (Appendix~\ref{app:benchmark-runs}), the model repeats class names (for instance, the same three glaucoma drugs) until the reply hits the token limit. The missing coding passes from Kimi K2.5 cluster in a few glaucoma abstracts. As a result, ten abstracts have fewer than ten coding passes. Because the Kimi K2.5 job was restarted once, two coding passes that had been truncated twice were repassn; both succeeded.

\begin{table}[hbt!]
\centering
\caption{CT-Corpus benchmark results for 203 abstracts, with $R = 20$ coding passes at $T = 0.4$. Unless a row states otherwise, the score for each model is based on the filtered set with $\tau = 0.8$. Precision, recall, and F1 are pooled over abstracts and classes. The Humans column scores the labels from each annotator compared to the curated gold standard from the C-TrO annotators in the same way and pools the two annotators. The annotations from these annotators went into the C-TrO gold standard, so the comparison with the C-TrO gold standard is not an independent test of human performance. Intervals are 95\% bootstrap intervals over abstracts ($B = 2{,}000$), with the same resamples for every column. The row ``F1, parent class'' maps each class to its parent in the ontology before scoring. The row ``F1, single pass'' gives the mean F1 over the 20 individual coding passes from a model, without a threshold. The row ``F1, greedy pass'' scores one pass at $T = 0$.}
\label{tab:benchmark}
\resizebox{\textwidth}{!}{

\begin{tabular}{lrrrrrr}
\toprule
 & Humans & gpt-4o-mini & Kimi K2.5 & Qwen3-235B & Llama 3.3 70B & Llama 4 Maverick \\
\midrule
Missing draws (of 4{,}060) & -- & 0 & 205 & 22 & 0 & 0 \\
Precision vs.\ gold & 0.97 & 0.91 & 0.90 & 0.69 & 0.91 & 0.87 \\
Recall vs.\ gold & 0.89 & 0.79 & 0.87 & 0.89 & 0.84 & 0.89 \\
F1 vs.\ gold & 0.93 & 0.85 & 0.88 & 0.77 & 0.87 & 0.88 \\
\quad 95\% interval & [0.92, 0.94] & [0.83, 0.86] & [0.87, 0.89] & [0.75, 0.80] & [0.86, 0.89] & [0.87, 0.89] \\
F1, parent class & 0.94 & 0.88 & 0.90 & 0.81 & 0.90 & 0.90 \\
F1, single draw (mean of 20) & -- & 0.84 & 0.88 & 0.73 & 0.87 & 0.87 \\
F1, greedy pass ($T = 0$) & -- & 0.85 & 0.88 & 0.72 & 0.88 & 0.87 \\
F1 at $\tau = 0.5$ / $1.0$ & -- & 0.85 / 0.83 & 0.88 / 0.88 & 0.74 / 0.81 & 0.88 / 0.87 & 0.87 / 0.89 \\
Run-to-run stability (mean pairwise Jaccard) & -- & 0.89 & 0.90 & 0.88 & 0.96 & 0.94 \\
Documents identical across all draws & -- & 8\% & 6\% & 10\% & 33\% & 19\% \\
\bottomrule
\end{tabular}
}
\end{table}

\underline{Accuracy.} The human annotators are very accurate when scored relative to the curated C-TrO gold standard: their F1 is $0.93$. No model is as accurate (Table~\ref{tab:benchmark}). Kimi K2.5 and the two Llama models have similar F1 scores, approximately $0.05$ below the annotators, followed by gpt-4o-mini. Qwen3-235B is the least accurate model, because Qwen3-235B often assigns trial-design features that the abstract does not state, such as ``prospective'' and ``parallel-group''. For gpt-4o-mini, Kimi K2.5, and Llama 3.3, most errors are missed labels. Most of the consistent errors from Qwen3-235B are design features that the abstract implies but does not state. The abstracts labeled ``prospective'' and ``parallel-group'' in the reference annotations explicitly name those features. Qwen3-235B assigns ``prospective'' in all 20 coding passes to 116 abstracts that the C-TrO gold standard leaves unlabeled, of which 5 use the word and 107 describe a randomized trial. Qwen3-235B assigns ``parallel-group'' in all 20 coding passes to 78 such abstracts, none of which uses the word, and ``multicenter'' to 18 more. The greedy pass at $T = 0$ assigns ``prospective'' to 138 such abstracts and ``parallel-group'' to 99 (\texttt{benchmarks/stable\_errors.py}).

\begin{table}[hbt!]
\centering
\caption{CT-Corpus accuracy by field. Each cell gives the F1 of the stability-filtered set ($\tau = 0.8$) compared to the gold standard from the C-TrO annotators, pooled over abstracts and the classes in that field. The Humans column scores each annotator relative to the C-TrO gold standard.}
\label{tab:benchmark-fields}
\resizebox{\textwidth}{!}{

\begin{tabular}{lrrrrrr}
\toprule
 & Humans & gpt-4o-mini & Kimi K2.5 & Qwen3-235B & Llama 3.3 70B & Llama 4 Maverick \\
\midrule
Drugs (79 classes) & 0.92 & 0.88 & 0.91 & 0.83 & 0.91 & 0.89 \\
Endpoints (61 classes) & 0.90 & 0.79 & 0.86 & 0.67 & 0.80 & 0.84 \\
Conditions (11 classes) & 0.95 & 0.82 & 0.94 & 0.94 & 0.94 & 0.92 \\
Design features (10 classes) & 0.97 & 0.89 & 0.85 & 0.79 & 0.88 & 0.89 \\
\bottomrule
\end{tabular}
}
\end{table}

The gap in F1 between the LLM coders and the annotators varies by field (Table~\ref{tab:benchmark-fields}). The LLM coders came close to the annotators on conditions. The gap in F1 is generally greatest for endpoints and trial-design features. Endpoints use the most technical vocabulary. For trial-design features, the LLM coders have to decide whether an abstract states a design feature or only implies the feature.

\underline{Stability and accuracy.} Within a model, label frequency is a good signal of correctness. For four of the five models, 91--94\% of the classes extracted in every pass are in the C-TrO gold standard, compared to 23--36\% of the classes extracted in fewer than half the coding passes (Table~\ref{tab:benchmark-pit}). Thresholding on label frequency does not surface errors that the model makes in every pass. For this reason, only 76\% of the classes that Qwen3-235B extracts in every pass are correct (see \hyperref[sec:consistent-errors]{What Consistent Errors Reveal}). Across models, stability is a weak guide to accuracy. The two least self-consistent models, gpt-4o-mini and Qwen3-235B, are the two least accurate, but Kimi K2.5 is less self-consistent than either Llama model and just as accurate (Figure~\ref{fig:accuracy-stability}).

The $\tau$ stability threshold makes little difference to accuracy for four of the five models (Table~\ref{tab:benchmark}). The exception is Qwen3-235B. The F1 for Qwen3-235B rises from $0.74$ at $\tau = 0.5$ to $0.81$ at $\tau = 1.0$, because the wrong classes from Qwen3-235B appear in every pass less often than the correct classes do. A higher threshold can improve F1 when the labels it removes contain sufficiently many false positives to offset the true labels lost.

\underline{Downstream estimates.} The outcomes of interest for the clinical trials are two estimates for each of the 47 classes with a prevalence between 5\% and 95\% in the C-TrO gold standard. The first estimate is the share of the 203 abstracts labeled with the class. The second is the difference in labeling share between glaucoma trials (102 abstracts) and type 2 diabetes trials (101 abstracts). Because the gold standard is known, we can see what extraction error does to these estimates (Table~\ref{tab:benchmark-downstream}). When we treat the labels from each annotator as a separate dataset, they come close to the C-TrO gold standard: the bootstrapped intervals around the shares and differences estimated from that single-annotator dataset contain the estimate from the C-TrO gold standard for about 90\% of shares and differences. Coverage for the LLM coders is lower, from 84\% for Llama 4 Maverick down to 64--68\% for gpt-4o-mini and Qwen3-235B. The bootstrapped intervals around the estimates from the LLM-coded datasets reflect only which abstracts were sampled and leave out extraction error. The $\tau$ stability threshold barely changes coverage, because the errors that persist across coding passes are the errors a threshold cannot remove.

\underline{Propagating extraction uncertainty.} Carrying variation across coding passes into the bootstrapped intervals around the estimates raises coverage by only 0--6 points. This version that propagates uncertainty brings Kimi K2.5 close to the annotators, because the estimates from Kimi K2.5 are about as close to the C-TrO gold standard as the estimates from a single annotator. For the other four models, most of the error is bias. An error the model makes in every pass shows up in every bootstrap replicate, so the wider bootstrapped interval around the estimate does not reflect that error. Correcting a bias that uniformly impacts the data requires labeled data from the target corpus.

Errors on individual labels can change a substantive comparison. The clinical trials show an example: in the C-TrO gold standard, the share of abstracts labeled ``prospective'' is 0.29 higher among glaucoma trials than among diabetes trials. Qwen3-235B and Kimi K2.5 label far more abstracts ``prospective'' than the C-TrO gold standard does and the estimates no longer distinguish the groups clearly. The bootstrap interval around the difference from Qwen3-235B includes zero in all dataset versions, and the interval excludes zero for Kimi K2.5 in only one of its 26 versions. Other models miss differences in blinded designs between topical groups that the C-TrO gold standard shows, or find a difference in parallel-group designs where the C-TrO gold standard shows none. Each model is wrong for at least one of these comparisons. Even the most accurate models make these label-specific errors: Kimi K2.5, tied for the most accurate model overall, is one of the two models that get prospective designs wrong.

\underline{Scope.} This benchmark tests the extraction step of the pipeline (schema-constrained, repeated-pass extraction with a threshold) in a domain where expert labels exist. The CT abstracts follow a standard structure, and the human annotators agree closely. Appendix~\ref{app:benchmark-scope} discusses training-data contamination for all four corpora.

\subsection{CUAD: Commercial Contracts}
\label{app:cuad}

The CUAD~\citep{hendrycks2021cuad} corpus provides 510 commercial contracts filed with the US Securities and Exchange Commission. Law students annotated the contracts for 41 categories of information, and experienced attorneys assigned the final contract label after reviewing the annotations. Thirty-three of the categories are clause types, such as Non-Compete, Change of Control, or License Grant. The release records whether the contract contains the clause types. The other eight categories provide details about the contract, such as party names, dates, and governing laws. Only the final labels are released, so we cannot measure agreement between individual annotators or set a ceiling for individual human coders.

\underline{Task.} Our LLM coding task is to reconstruct the set of the 33 clause types that a contract contains. We discarded the categories with contract-level information, such as party names and dates. The release groups related clause types (for example, competition restrictions, assignment and change of control, licenses, and liability), and we use these groups for a coarser level of scoring. To reduce the risk of exceeding the context window of the models, we used only contracts of at most 24{,}000 words (about 32{,}000 tokens).

Our LLM coding prompt provided each model with the full description of each clause category from the codebook. We set aside eight dev contracts of eight different types, and drew 250 more by stratified random sampling over the 25 contract types. For the comparison between groups, we compared contracts labeled as intellectual-property and licensing agreements (84 contracts) and commercial supply and service agreements (100). The other 66 contracts, such as joint-venture and consulting agreements, count toward accuracy and prevalence but not toward the difference between the two groups. 

\begin{table}[hbt!]
\centering
\caption{CUAD benchmark results for 250 contracts, with $R = 20$ coding passes at $T = 0.4$. Unless a row states otherwise, each model is scored on its stability-filtered set at $\tau = 0.8$. Precision, recall, and F1 are pooled over contracts and categories. The reference labels are the attorney-reviewed labels released with the corpus. CUAD releases no individual annotations, so the human column contains no scores. Intervals are 95\% bootstrap intervals over contracts ($B = 2{,}000$), with the same resamples for every column. The row ``F1, overlap group'' maps each category to its group of related categories in the release before scoring. The row ``F1, single pass'' reports the mean F1 over the 20 individual coding passes from a model. ``F1, greedy pass'' evaluates a single run at $T = 0$.}
\label{tab:benchmark-cuad}
\resizebox{\textwidth}{!}{

\begin{tabular}{lrrrrrr}
\toprule
 & Humans & gpt-4o-mini & Kimi K2.5 & Qwen3-235B & Llama 3.3 70B & Llama 4 Maverick \\
\midrule
Missing draws (of 5{,}000) & -- & 0 & 0 & 0 & 0 & 0 \\
Precision vs.\ reference & -- & 0.60 & 0.76 & 0.67 & 0.47 & 0.58 \\
Recall vs.\ reference & -- & 0.53 & 0.73 & 0.67 & 0.70 & 0.60 \\
F1 vs.\ reference & -- & 0.56 & 0.74 & 0.67 & 0.56 & 0.59 \\
\quad 95\% interval & -- & [0.54, 0.58] & [0.72, 0.76] & [0.65, 0.69] & [0.54, 0.58] & [0.56, 0.62] \\
F1, overlap group & -- & 0.62 & 0.79 & 0.71 & 0.61 & 0.64 \\
F1, single draw (mean of 20) & -- & 0.56 & 0.70 & 0.65 & 0.53 & 0.58 \\
F1, greedy pass ($T = 0$) & -- & 0.57 & 0.70 & 0.64 & 0.54 & 0.58 \\
F1 at $\tau = 0.5$ / $1.0$ & -- & 0.57 / 0.51 & 0.72 / 0.72 & 0.66 / 0.64 & 0.54 / 0.57 & 0.58 / 0.59 \\
Run-to-run stability (mean pairwise Jaccard) & -- & 0.72 & 0.77 & 0.81 & 0.83 & 0.82 \\
Documents identical across all draws & -- & 9\% & 5\% & 11\% & 6\% & 16\% \\
\bottomrule
\end{tabular}
}
\end{table}

\underline{Accuracy and stability.} Kimi K2.5 is the most accurate model by a clear margin, with the best precision and the best recall (Table~\ref{tab:benchmark-cuad}). Llama 3.3 over-extracts: Llama 3.3 recovers 70\% of the clauses in the attorney-reviewed reference labels, but fewer than half of the clauses it extracts are correct. Across models, stability again runs opposite to accuracy, and Kimi K2.5 is the least self-consistent open-weight model. Within each model, label frequency is informative (Table~\ref{tab:benchmark-pit}). Changing the filtering threshold has little effect: a higher filtering threshold helps Llama 3.3 slightly, because the wrong clauses from Llama 3.3 are less stable than the correct clauses. A higher threshold hurts gpt-4o-mini.

\underline{Downstream estimates.} The outcomes of interest for the CUAD coding are two estimates for each of the 29 clause categories with a prevalence between 5\% and 95\% in the attorney-reviewed reference labels. The first estimate is the share of the 250 contracts that contain the clause. The second is the difference in that share between intellectual-property and licensing agreements (84 contracts) and supply and service agreements (100 contracts). The attorney-reviewed labels show a difference distinguishable from zero for 15 of the 29 categories. Twelve of these clauses are more common in intellectual-property agreements, and three are more common in supply and service agreements. The LLM coders recover the two largest differences in the attorney-reviewed labels and recover the other 13 less consistently. Each version of each model finds that license grants are more common in intellectual-property agreements, but almost no version finds the differences in non-compete and change-of-control clauses that the attorney-reviewed labels show. Where the attorney-reviewed labels show no difference, the LLM coders report one in 5\% (Kimi K2.5) to 21\% (Llama 4 Maverick) of cases. The LLM-based estimates of how common each category is are biased, and the bootstrapped intervals from the LLM-coded datasets contain the share in the attorney-reviewed labels for only 13--38\% of categories (Table~\ref{tab:benchmark-downstream}). Carrying variation across coding passes into the bootstrapped intervals around the estimates widens those bootstrapped intervals more for the contracts than for the other corpora, because the coding passes from each model vary more on the long contracts. The wider bootstrapped intervals raise coverage of the differences to 69--86\%. However, coverage of the shares stays at 14--41\%.

\underline{Scope.} The CUAD dataset has two main scope limitations. First, several categories call for legal judgment (for example, whether a clause amounts to a covenant not to sue). Second, the attorney-reviewed reference labels are a single adjudicated set.

\subsection{POLIANNA: EU Climate and Energy Laws}
\label{sec:benchmark-pol}

The POLIANNA dataset~\citep{sewerin2023polianna} presents annotations for 412 articles from 18 European Union laws on climate change mitigation and renewable energy (9 directives and 9 regulations, 2004--2019), coding for policy-design elements. It mixes policy text with technical content, and trained coders agree on POLIANNA only moderately. The dataset codes policy instruments, actors, objectives, and timing of a policy, along with the energy sources, technologies, and applications the policy covers. Two coders annotated every article independently (three coders for five articles), and their annotations were curated into a gold standard. The label sets from the two coders have a mean Jaccard similarity of only $0.55$.

\underline{Task.} POLIANNA annotates spans of text. As with CT-Corpus, our unit of extraction is the set of tags, out of 42, whose spans appear in an article. The tags cover policy design characteristics (26 tags, such as Authority\_monitoring or Time\_Compliance), technology and application specificity (6), and instrument types (10, such as TaxIncentives or TradablePermit). The coarsest level is the tagset in the scheme (for example, Actor or Time). 

Our LLM prompt gives the tag definitions from the coding scheme for the corpus and the text the human coders worked from, and asks for the tags in each layer. The response schema limits each layer to its own tags. The corpus has no released split, so we drew eight articles from eight different laws to write the prompt and did not look at the other 404 until scoring. This is the one prompt we revised on its dev articles. Our first prompt led gpt-4o-mini to tag each article as a whole and miss tags the human coders apply to single mentions (such as every reference to another directive). We added an instruction to work mention by mention, plus six conventions. Each convention restates a definition in the coding scheme (for example, that every named directive or regulation an article refers to counts as a reference to another policy), so the revision adds no information taken from the gold-standard annotations. Llama 4 Maverick is missing 20 coding passes; however, every article still has at least 16 coding passes from that model.

\begin{table}[hbt!]
\centering
\caption{POLIANNA benchmark results for 404 articles, with $R = 20$ coding passes at $T = 0.4$. Unless stated otherwise, each model is scored on the stability-filtered set with $\tau = 0.8$. Precision, recall, and F1 are pooled over articles and tags. The Humans column scores the labels from each coder compared to the curated POLIANNA gold standard in the same way and pools the human coders. As in the CT data, annotations from the human coders went into the POLIANNA gold standard, so the reference labels are not independent of the human annotations. Intervals are 95\% bootstrap intervals over laws (18 clusters of articles, $B = 2{,}000$), with the same resamples for every column. The row ``F1, tagset'' maps each tag to its tagset before scoring. The row ``F1, single pass'' gives the mean F1 over the 20 individual coding passes from a model, without a threshold. The row ``F1, greedy pass'' evaluates a single coding run at $T = 0$.}
\label{tab:benchmark-pol}
\resizebox{\textwidth}{!}{

\begin{tabular}{lrrrrrr}
\toprule
 & Humans & gpt-4o-mini & Kimi K2.5 & Qwen3-235B & Llama 3.3 70B & Llama 4 Maverick \\
\midrule
Missing draws (of 8{,}080) & -- & 0 & 0 & 0 & 0 & 20 \\
Precision vs.\ gold & 0.84 & 0.70 & 0.72 & 0.65 & 0.65 & 0.69 \\
Recall vs.\ gold & 0.74 & 0.28 & 0.53 & 0.58 & 0.58 & 0.52 \\
F1 vs.\ gold & 0.79 & 0.40 & 0.61 & 0.61 & 0.61 & 0.59 \\
\quad 95\% interval & [0.75, 0.82] & [0.37, 0.42] & [0.58, 0.64] & [0.58, 0.64] & [0.59, 0.64] & [0.57, 0.62] \\
F1, tagset & 0.89 & 0.65 & 0.81 & 0.81 & 0.81 & 0.80 \\
F1, single draw (mean of 20) & -- & 0.47 & 0.63 & 0.62 & 0.62 & 0.60 \\
F1, greedy pass ($T = 0$) & -- & 0.48 & 0.63 & 0.62 & 0.62 & 0.60 \\
F1 at $\tau = 0.5$ / $1.0$ & -- & 0.47 / 0.29 & 0.63 / 0.56 & 0.62 / 0.59 & 0.63 / 0.59 & 0.61 / 0.56 \\
Run-to-run stability (mean pairwise Jaccard) & -- & 0.72 & 0.77 & 0.88 & 0.88 & 0.88 \\
Documents identical across all draws & -- & 9\% & 2\% & 11\% & 7\% & 12\% \\
\bottomrule
\end{tabular}
}
\end{table}

\underline{Accuracy.} The gap in F1 between the LLM coders and the human coders is wider for the POLIANNA data than for the clinical trials (Table~\ref{tab:benchmark-pol}). Llama 3.3, Kimi K2.5, and Qwen3-235B were tied with an F1 of $0.61$, versus $0.79$ for the human coders. gpt-4o-mini was well behind the rest at $0.40$. Most of the errors the LLM coders made relate to missed tags: the open-weight models recover 52--58\% of the tags in the POLIANNA gold standard, and gpt-4o-mini recovers 28\%.

\begin{table}[hbt!]
\centering
\caption{POLIANNA accuracy by layer. Each cell gives the F1 of the stability-filtered set ($\tau = 0.8$) versus the POLIANNA gold standard, pooled over articles and the tags in that layer. The Humans column compares each coder to the POLIANNA gold standard.}
\label{tab:benchmark-pol-fields}
\resizebox{\textwidth}{!}{

\begin{tabular}{lrrrrrr}
\toprule
 & Humans & gpt-4o-mini & Kimi K2.5 & Qwen3-235B & Llama 3.3 70B & Llama 4 Maverick \\
\midrule
Policy design characteristics (26 tags) & 0.80 & 0.42 & 0.66 & 0.63 & 0.63 & 0.61 \\
Technology and application specificity (6 tags) & 0.78 & 0.27 & 0.54 & 0.61 & 0.57 & 0.54 \\
Instrument types (10 tags) & 0.75 & 0.43 & 0.52 & 0.53 & 0.58 & 0.58 \\
\bottomrule
\end{tabular}
}
\end{table}

In each layer, the open-weight models are less accurate than the human coders when scored relative to the curated reference annotations (Table~\ref{tab:benchmark-pol-fields}). Notably, layers differ in the kind of error. In the technical layer, the LLM coders are precise when they tag something but miss more of the tags in the POLIANNA gold standard than in the other layers. 

\underline{Stability and accuracy.} Stability in label content also signals correctness within a model, though less strongly than on the clinical trials (Table~\ref{tab:benchmark-pit}). Across models, quantifying label stability identifies the weakest model, gpt-4o-mini, but does not help adjudicate between the better-performing models. Notably, Kimi K2.5 is as accurate as Llama 3.3 and Qwen3-235B but much less self-consistent. Unlike the clinical trial dataset, setting a higher stability threshold lowers accuracy for every model (Table~\ref{tab:benchmark-pol}). For gpt-4o-mini, F1 falls from $0.47$ at $\tau = 0.5$ to $0.29$ at $\tau = 1.0$. This happens when a model errs mainly by leaving tags out: the tags the model extracts in only some coding passes are more often right than wrong, and the stability threshold throws those tags away.

\underline{Downstream estimates.} The outcomes of interest for the policy texts are two estimates for each of the 36 tags with a prevalence between 5\% and 95\% in the POLIANNA gold standard. The first estimate is the share of the 404 articles labeled with the tag. The second is the difference in that share between articles of directives (253 articles from 9 directives) and articles of regulations (151 articles from 9 regulations). The POLIANNA gold standard shows a difference distinguishable from zero for 10 of the 36 tags. Nine of these tags are more common in directives, and one is more common in regulations. The LLM coders mostly omit tags, so the LLM-based estimates of how common each tag is are biased downward. The bootstrapped intervals around the tag shares estimated from the LLM-coded datasets contain the share in the POLIANNA gold standard for only 17--35\% of tags, versus 78\% for a dataset built from the labels of a single human coder (Table~\ref{tab:benchmark-downstream}). LLM coders perform better on the differences between directives and regulations, though still not as well as a single human coder. Two of the differences in the POLIANNA gold standard bear directly on the policy mix: tax incentives and low-carbon applications both appear in more articles of directives than of regulations. Both human-coder datasets show these differences. The LLM-coded datasets rarely show either difference.

As for the clinical trial dataset, carrying variation across coding passes into the bootstrapped intervals around the estimates helps the estimated differences between groups more than the estimated tag shares. Coverage of the differences rises to 67--83\%. However, coverage of the shares stays at 14--36\%. The downward bias in the tag shares remains because tags a model leaves out in one pass are usually left out in every other pass.

\underline{Scope.} The individual POLIANNA coders often disagree. That makes the POLIANNA gold standard a curated consensus of coders who disagree. POLIANNA covers one jurisdiction and one policy field.

\subsection{MFRC: Moral Sentiment in Reddit Comments}
\label{app:mfrc}

The Moral Foundations Reddit Corpus~\citep{trager2022moral} (MFRC) comprises 17{,}886 comments curated from subforums on the Reddit online discussion forum platform. The comments are tagged for whether or not they contain moral sentiments or framing, which historically represents a difficult natural language processing (NLP) task. Comments in the MFRC corpus are grouped into three areas: US politics, French politics, and everyday moral life. Trained coders labeled each comment with labels from the coding guide for the corpus. The labels cover six moral foundations (Care, Equality, Proportionality, Loyalty, Authority, and Purity; a comment can have several foundations); one category, Thin Morality, for a moral judgment that does not clearly invoke one of the six; and a null category, Non-Moral. Additionally, the dataset released the individual labels from each coder.

\underline{Task.} The task is to reconstruct the moral content labels that apply to a comment, with the set of labels attached to each comment as the unit. There is no adjudicated gold standard. Following the aggregation rule used by the corpus authors, the reference set is the majority vote of the three human coders (labels that at least two of the three coders applied). The group comparison is between comments about US politics and comments about everyday morality.

For the LLM coding prompt, the LLM coders received word-for-word definitions of the six foundations from the coding guide, the definition of thin morality from the guide, and the label hierarchy from the guide (foundations first, then thin morality, and Non-Moral only if neither applies). We randomly sampled 200 comments from each of the three areas with exactly three coders, plus eight more as the dev set. 

\begin{table}[hbt!]
\centering
\caption{MFRC benchmark results for 600 comments, with $R = 20$ coding passes at $T = 0.4$. Unless a row states otherwise, each model is scored on the stability-filtered set at $\tau = 0.8$. Precision, recall, and F1 are pooled over comments and labels. The reference labels are the labels that at least two of the three coders applied (the majority vote label). Scoring a coder relative to the majority vote would inflate the score for that coder, because each coder casts one of the three votes. The human figure therefore scores each coder relative to each of the other coders. To match, the row ``F1 vs.\ a single coder'' scores each model relative to each coder in turn. Intervals are 95\% bootstrap intervals over comments ($B = 2{,}000$). The row ``F1, thick/thin/non-moral'' merges the six foundations into one label before scoring. The row ``F1, single pass'' reports the mean F1 over the 20 individual coding passes from a model. The row ``F1, greedy pass'' scores one pass at $T = 0$.}
\label{tab:benchmark-mfrc}
\resizebox{\textwidth}{!}{

\begin{tabular}{lrrrrrr}
\toprule
 & Humans & gpt-4o-mini & Kimi K2.5 & Qwen3-235B & Llama 3.3 70B & Llama 4 Maverick \\
\midrule
Missing draws (of 12{,}000) & -- & 0 & 0 & 0 & 0 & 0 \\
Precision vs.\ majority reference & -- & 0.34 & 0.53 & 0.46 & 0.28 & 0.26 \\
Recall vs.\ majority reference & -- & 0.55 & 0.58 & 0.55 & 0.43 & 0.38 \\
F1 vs.\ majority reference & -- & 0.42 & 0.55 & 0.50 & 0.34 & 0.31 \\
\quad 95\% interval & -- & [0.39, 0.45] & [0.51, 0.59] & [0.46, 0.54] & [0.30, 0.37] & [0.28, 0.35] \\
F1 vs.\ a single coder & 0.41 & 0.41 & 0.46 & 0.43 & 0.33 & 0.31 \\
\quad 95\% interval & [0.39, 0.44] & [0.39, 0.43] & [0.44, 0.49] & [0.40, 0.46] & [0.31, 0.36] & [0.28, 0.34] \\
F1, thick/thin/non-moral & -- & 0.49 & 0.63 & 0.57 & 0.43 & 0.40 \\
F1, single draw (mean of 20) & -- & 0.42 & 0.54 & 0.49 & 0.33 & 0.31 \\
F1, greedy pass ($T = 0$) & -- & 0.41 & 0.55 & 0.49 & 0.33 & 0.31 \\
F1 at $\tau = 0.5$ / $1.0$ & -- & 0.42 / 0.43 & 0.55 / 0.54 & 0.49 / 0.50 & 0.34 / 0.33 & 0.31 / 0.32 \\
Run-to-run stability (mean pairwise Jaccard) & -- & 0.87 & 0.86 & 0.94 & 0.97 & 0.96 \\
Documents identical across all draws & -- & 45\% & 52\% & 74\% & 84\% & 80\% \\
\bottomrule
\end{tabular}
}
\end{table}

\underline{Accuracy and stability.} The MFRC release includes the labels from each coder, the three ``votes'' that make up the majority-vote reference labels. We can therefore score each model relative to one coder at a time, in the same way the human coders are scored against each other (Table~\ref{tab:benchmark-mfrc}). By that measure, Kimi K2.5 does better than a single human coder, gpt-4o-mini and Qwen3-235B match the human coders, and the two Llama models fall short. Although the Llama models are the least accurate, they are the most self-consistent: they return the identical label set in all 20 coding passes for 80--84\% of comments. The LLM coders also agree with each other more closely than the human coders do. A single pass from one model has a mean Jaccard similarity of 0.54 with a single pass on the same comment from a different model. Across the ten pairs of models, the mean ranges from 0.41 to 0.70. The mean Jaccard similarity between two human coders is 0.41. The label sets that survive the stability threshold give nearly the same comparison, with mean Jaccard similarity ranging from 0.41 to 0.69 across the pairs of models. The script \texttt{benchmarks/stable\_errors.py} reproduces these figures. For the models, label frequency is informative of accuracy, but precision is consistently low (Table~\ref{tab:benchmark-pit}). The filtering threshold has little effect on F1. Most models return the same few labels in nearly every pass on these short comments.

\underline{Downstream estimates.} The outcomes of interest for the Reddit comment corpus are two estimates for each of the four labels with a prevalence between 5\% and 95\% in the majority vote of the three human coders: Care, Equality, Thin Morality, and Non-Moral. The first estimate is the share of the 600 comments labeled with the label. The second is the difference in that share between comments about US politics and comments about everyday morality (200 comments each). The 200 comments about French politics count toward the shares but not toward the difference. The majority vote shows a difference distinguishable from zero for one of the four labels: Care is 0.12 less common in US-politics comments. The LLM-based estimates are far from the majority-vote estimates. All five models differ from the majority vote in the same direction. The majority vote calls 53\% of comments non-moral, and the stability-filtered sets from the LLM coders call 14--40\% non-moral. For the group differences, all five LLM coders find more appeals to equality and fewer non-moral comments in US-politics comments than in everyday-morality comments. The human coders find no difference in appeals to equality and slightly more non-moral comments in US politics, whether we combine the labels from the human coders by majority, by average, or by union. In the majority vote, the difference in non-moral comments is 0.08, and the bootstrapped interval around that difference includes zero. For Equality, Care, and Non-Moral, the difference estimated from the majority vote falls outside the bootstrapped interval around the difference estimated from every model version, including the two consensus versions and the version that propagates uncertainty through to the downstream dataset.

\section{Additional Cross-Corpus Benchmark Results}
\label{app:benchmark-synthesis}
This appendix reports the detailed comparisons underlying the main benchmark findings, including model-level accuracy, label-frequency diagnostics, variance decomposition, threshold sensitivity, downstream estimates, and diagnostic portability.

\subsection{Accuracy Across Tasks}
\begin{table}[hbt!]
\centering
\resizebox{\textwidth}{!}{

\begin{tabular}{lrrrrrr}
\toprule
 & Humans & gpt-4o-mini & Kimi K2.5 & Qwen3-235B & Llama 3.3 70B & Llama 4 Maverick \\
\midrule
\multicolumn{7}{l}{\textit{CT-Corpus} (203 documents)} \\
\quad Precision vs.\ reference & 0.97 & 0.91 & 0.90 & 0.69 & 0.91 & 0.87 \\
\quad Recall vs.\ reference & 0.89 & 0.79 & 0.87 & 0.89 & 0.84 & 0.89 \\
\quad F1 vs.\ reference & 0.93 & 0.85 & 0.88 & 0.77 & 0.87 & 0.88 \\
\quad Run-to-run stability & -- & 0.89 & 0.90 & 0.88 & 0.96 & 0.94 \\
\multicolumn{7}{l}{\textit{POLIANNA} (404 documents)} \\
\quad Precision vs.\ reference & 0.84 & 0.70 & 0.72 & 0.65 & 0.65 & 0.69 \\
\quad Recall vs.\ reference & 0.74 & 0.28 & 0.53 & 0.58 & 0.58 & 0.52 \\
\quad F1 vs.\ reference & 0.79 & 0.40 & 0.61 & 0.61 & 0.61 & 0.59 \\
\quad Run-to-run stability & -- & 0.72 & 0.77 & 0.88 & 0.88 & 0.88 \\
\multicolumn{7}{l}{\textit{CUAD} (250 documents)} \\
\quad Precision vs.\ reference & -- & 0.60 & 0.76 & 0.67 & 0.47 & 0.58 \\
\quad Recall vs.\ reference & -- & 0.53 & 0.73 & 0.67 & 0.70 & 0.60 \\
\quad F1 vs.\ reference & -- & 0.56 & 0.74 & 0.67 & 0.56 & 0.59 \\
\quad Run-to-run stability & -- & 0.72 & 0.77 & 0.81 & 0.83 & 0.82 \\
\multicolumn{7}{l}{\textit{MFRC} (600 documents)} \\
\quad Precision vs.\ majority reference & -- & 0.34 & 0.53 & 0.46 & 0.28 & 0.26 \\
\quad Recall vs.\ majority reference & -- & 0.55 & 0.58 & 0.55 & 0.43 & 0.38 \\
\quad F1 vs.\ majority reference & -- & 0.42 & 0.55 & 0.50 & 0.34 & 0.31 \\
\quad F1 vs.\ a single coder & 0.41 & 0.41 & 0.46 & 0.43 & 0.33 & 0.31 \\
\quad Run-to-run stability & -- & 0.87 & 0.86 & 0.94 & 0.97 & 0.96 \\
\bottomrule
\end{tabular}
}
\caption{Accuracy and run-to-run stability on the four benchmarks ($R = 20$, $T = 0.4$, stability-filtered sets of labels at $\tau = 0.8$). Precision, recall, and F1 are computed relative to the human-coded reference labels for each corpus and pooled over documents and labels. For CT-Corpus and POLIANNA, the Humans column scores the labels from each coder relative to the curated gold standard for that corpus in the same way. The annotations from these human coders went into the gold standards, so comparisons with the gold standards are not independent tests of human performance. CUAD releases no individual annotations. MFRC has no gold standard. The reference labels for MFRC are the majority vote of the three human coders, so we also score each model relative to one coder at a time, in the same way that the human coders are scored against each other. Run-to-run stability is the mean pairwise Jaccard similarity across the coding passes from a model. Appendix~\ref{app:experiments} reports bootstrapped intervals around each of these statistics.}
\label{tab:benchmark-summary}
\end{table}

Table~\ref{tab:benchmark-summary} reports precision, recall, and F1 compared to the human-coded reference labels for each corpus. For CT-Corpus and POLIANNA, when both are scored relative to the gold standard, no model matches or exceeds the F1 of the human coders. CUAD does not release individual annotations; the reference labels for MFRC are the majority vote of the three human coders.

For the clinical trials, a task that requires a specialist technical vocabulary but asks coders to identify well-defined entities, the F1 for the human coders is $0.93$ and the best models reach $0.88$. The open-ended policy texts of POLIANNA were harder for both the LLM coders and the human coders. For this corpus, the gap between the LLM coders and the human coders is widest: Kimi K2.5, Qwen3-235B, and Llama 3.3 tie at an F1 of $0.61$, versus $0.79$ for the human coders. Recall drives the gap in F1. The human coders found 74\% of the tags in the POLIANNA gold standard. The open-weight models found 52--58\%, and gpt-4o-mini found 28\%.

The contracts are scored relative to the attorney-reviewed labels. Because CUAD does not release labels from individual coders, the table has no comparison with individual human coders. Kimi K2.5 has the highest precision, recall, and F1.

The most judgment-intensive task, tagging moral sentiment in Reddit comments, is scored relative to the majority of three coders. Because each coder is one of the three votes, we also score each model relative to one coder at a time, the same way the human coders are scored against each other. This is the one comparison in which a model exceeds the human benchmark: the F1 for Kimi K2.5 is $0.46$, versus $0.41$ for the human coders scored against each other. We read this result as a sign of how much the individual coders vary.

\subsection{Is Extraction Stability a Useful Diagnostic?}

We next test whether labels that LLMs extract consistently are more likely to be correct. We compare the precision of labels that recur at different frequencies and examine whether agreement across models provides additional information.

We find that within a model, label frequency is informative on every corpus. Labels that a model extracts in every successful coding pass appear in the reference annotations much more often than labels the model extracts in fewer than half of the successful passes (Table~\ref{tab:benchmark-pit}). Agreement between models is an even better signal. How often the other four models extract a label separates right labels from wrong ones better than the label frequency from that model itself in 18 of the 20 model--corpus pairs. The two exceptions are Kimi K2.5 on the contracts and the comments, where Kimi K2.5 is well ahead of the other models (Appendix~\ref{app:portability}).

\begin{table}[hbt!]
\centering
\resizebox{0.8\textwidth}{!}{

\begin{tabular}{lrrrrr}
\toprule
Share of draws & gpt-4o-mini & Kimi K2.5 & Qwen3-235B & Llama 3.3 70B & Llama 4 Maverick \\
\midrule
\multicolumn{6}{l}{\textit{CT-Corpus}} \\
\quad every draw & 0.94 & 0.94 & 0.76 & 0.94 & 0.91 \\
\quad 80--99\% & 0.56 & 0.50 & 0.12 & 0.50 & 0.21 \\
\quad 50--79\% & 0.41 & 0.43 & 0.10 & 0.49 & 0.33 \\
\quad under 50\% & 0.23 & 0.24 & 0.04 & 0.36 & 0.23 \\
\multicolumn{6}{l}{\textit{POLIANNA}} \\
\quad every draw & 0.73 & 0.79 & 0.67 & 0.68 & 0.73 \\
\quad 80--99\% & 0.64 & 0.52 & 0.47 & 0.51 & 0.49 \\
\quad 50--79\% & 0.60 & 0.43 & 0.47 & 0.44 & 0.48 \\
\quad under 50\% & 0.51 & 0.31 & 0.35 & 0.36 & 0.43 \\
\multicolumn{6}{l}{\textit{CUAD}} \\
\quad every draw & 0.71 & 0.83 & 0.75 & 0.53 & 0.68 \\
\quad 80--99\% & 0.41 & 0.48 & 0.43 & 0.23 & 0.30 \\
\quad 50--79\% & 0.31 & 0.25 & 0.29 & 0.17 & 0.26 \\
\quad under 50\% & 0.19 & 0.12 & 0.16 & 0.13 & 0.19 \\
\multicolumn{6}{l}{\textit{MFRC}} \\
\quad every draw & 0.39 & 0.59 & 0.48 & 0.28 & 0.28 \\
\quad 80--99\% & 0.16 & 0.31 & 0.26 & 0.20 & 0.10 \\
\quad 50--79\% & 0.21 & 0.24 & 0.21 & 0.14 & 0.17 \\
\quad under 50\% & 0.22 & 0.16 & 0.15 & 0.06 & 0.07 \\
\bottomrule
\end{tabular}
}
\caption{Precision of extracted labels by label frequency. Each row groups the labels that a model extracts from a document by the share of successful coding passes that contain the label ($R=20$ requested passes). Each cell reports the share of those labels that are in the human-coded reference set.}
\label{tab:benchmark-pit}
\end{table}

We analyze the sources of performance variation to isolate whether LLM coding models, individual documents, or entire corpora are most responsible for variation.  To do this, we split each document-level result into a corpus effect, a model effect, a model-by-corpus interaction, and a remainder, $Y_{imc} = \alpha + \mu_m + \gamma_c + \delta_{mc} + \epsilon_{imc}$, where $i$ is the document, $m$ the model, and $c$ the corpus. Because every document is run on every model, the remainder splits further into how hard a document is for every model and what is specific to one model on one document. 
We find that variation between corpora and specific documents accounts for most of the variation in accuracy (Table~\ref{tab:benchmark-variance}). Model identity accounts for more of the variation in stability than variation in accuracy. The largest share of the variance in accuracy is the document itself, because some documents are hard for every model. Model choice accounts for 11\% of the variance in stability and 2\% of the variance in accuracy. In the case of accuracy, the model-by-corpus interaction is as large as the main effect of the model. Identifying the most accurate LLM therefore depends on the corpus. 

Within the results of any specific LLM, stability is still informative. Among the documents in one corpus coded by a given model, the documents with the least stable labels are also the documents for which the LLMs are less accurate. The correlation between document-level stability and document-level F1 is $0.28$ after removing each model-by-corpus mean, and the correlation is positive in 19 of the 20 model--corpus pairs (Figure~\ref{fig:benchmark-variance}b). The exception is Llama 3.3 for the CUAD contracts corpus, where Llama 3.3 over-extracts. 

The effect also holds at the document level: a model that is less stable than usual on a document also tends to be less accurate than usual on that document. After removing the mean for each document across models, the stability-quality correlation is $0.20$. In conclusion, for our test corpora and LLM coders, stability can be used as a heuristic to rank documents within a model-corpus pairing. 

However, in our benchmarks stability is not a reliable heuristic for comparing accuracy across models or corpora (Figure~\ref{fig:accuracy-stability}). For every corpus, Kimi K2.5 is at least as accurate as either Llama model and less self-consistent. For the contracts and the comments coding tasks, the two Llama models are the most self-consistent models and among the least accurate.

\begin{table}[htbp]
\centering
\caption{Variance decomposition of document-level stability and accuracy, $Y_{imc} = \alpha + \mu_m + \gamma_c + \delta_{mc} + \epsilon_{imc}$, over 7{,}285 document--model results. Stability is the mean pairwise Jaccard similarity across the 20 coding passes for a document. Accuracy is the F1 of the stability-filtered set ($\tau = 0.8$) for each document, compared to the human-coded reference labels. Each model is run on every document, so the terms are orthogonal. The within-cell term is split into a document effect (nested in corpus) and the model-by-document remainder. The table reports 95\% bootstrapped intervals around each variance share, from resampling documents within each corpus ($B = 1{,}000$).}
\label{tab:benchmark-variance}

\begin{tabular}{lrr}
\toprule
Share of variance (\%) & Stability & Accuracy (F1) \\
\midrule
Corpus ($\gamma_c$) & 15 [13, 17] & 17 [15, 20] \\
Model ($\mu_m$) & 11 [10, 12] & 2 [1, 2] \\
Model $\times$ corpus ($\delta_{mc}$) & 2 [2, 3] & 2 [2, 3] \\
Within cell ($\epsilon_{imc}$) & 72 & 79 \\
\quad Document (within corpus) & 21 [20, 23] & 51 [48, 54] \\
\quad Model $\times$ document & 51 [49, 53] & 28 [26, 30] \\
\bottomrule
\end{tabular}

\end{table}

We also find that the nature of the extraction task is consequential: across-corpus differences account for 17\% of the variance in accuracy while model differences account for only 2\% of variance in the accuracy (Table~\ref{tab:benchmark-variance}). The LLM coders also do well on some technically demanding texts. CT-Corpus and CUAD both contain specialized technical language. CT-Corpus largely requires recognizing entities and features in relatively standardized documents. By contrast, CUAD requires identifying contractual provisions across longer, heterogeneous documents and deciding whether those provisions satisfy the definitions in an externally specified taxonomy. The CUAD task leaves more room for discretion, both in finding the relevant information and in mapping that information onto the extraction schema.

MFRC presents a different challenge. Although the documents are
short and do not require specialized technical knowledge, the
coding task requires judgments about abstract concepts. Here, the two Llama models return the identical label set in all 20 coding passes for 80--84\% of comments, yet the F1 for the best model relative to the majority of coders is only $0.55$. These results suggest that different forms of extraction difficulty manifest differently in model outputs. Difficulty locating and classifying
information may manifest as instability. Differences in
the operationalization of concepts may instead produce stable but
systematically different classifications.

This parallels a longstanding finding in the literature
on clustering stability: the reproducibility of the
outputs of an algorithm can reflect properties of the algorithm itself, whatever the quality of the solution~\citep{bendavid2006sober,vonluxburg2010clustering}.

\subsection{Sensitivity to Retention Rules}

We find that filtering results with a higher $\tau$ threshold rarely improves accuracy (Tables~\ref{tab:benchmark}, \ref{tab:benchmark-pol}, \ref{tab:benchmark-cuad}, and~\ref{tab:benchmark-mfrc}). For most model--corpus pairs, moving $\tau$ from 0.5 to 1.0 changes accuracy by 0.03 or less. A higher threshold helps a model with intermittent errors across coding passes, such as Qwen3-235B on the clinical trials. A higher threshold hurts a model whose main error is omitting true labels, because the labels such a model extracts in only some coding passes are more often right than wrong. For the policy texts, the F1 for gpt-4o-mini falls from $0.47$ at $\tau = 0.5$ to $0.29$ at $\tau = 1.0$.

Recent work has documented how filtering observations
based on model-reported confidence can introduce
distortions into LLM-generated social science
datasets~\citep{wang2026assessing}. We find a related
problem when filtering individual labels based on their
label frequencies. The utility of filtering depends
in part on the types of errors that a model makes.
Filtering can reduce errors of commission, but it
necessarily increases or leaves unchanged errors of
omission.

\subsection{Downstream Estimates}
\begin{table}[hbt!]
\centering
\caption{This table presents downstream estimates compared to the human-coded reference labels for every label with a prevalence in those reference labels between 5\% and 95\%, the share of documents carrying the label and the difference in that share between the two groups of Table~\ref{tab:benchmark-overview}, with 95\% bootstrap intervals.  ``Interval contains reference'' denotes the share of estimates whose 95\% bootstrapped interval around the estimated share or difference contains the point estimate from the human-coded reference labels. ``Same conclusion'' denotes the share of estimates assigned to the same category (interval above zero, interval below zero, or interval including zero) as the corresponding reference estimate. Coder indicates that the labels from one human coder are treated as a comparison dataset. ``Models'' reports the range over models, pooling the single-pass and stability-filtered versions for each model. ``Propagated'' indicates the range over models when we carry coding variation across coding passes into the bootstrapped interval around each estimate. Appendix~\ref{app:benchmark-design} gives the details.}
\label{tab:benchmark-downstream}
\resizebox{\textwidth}{!}{

\begin{tabular}{llrrrrrr}
\toprule
 & & & \multicolumn{3}{c}{Interval contains reference (\%)} & \multicolumn{2}{c}{Same conclusion (\%)} \\
\cmidrule(lr){4-6}\cmidrule(lr){7-8}
 & Estimand & Labels & Coder & Models & Propagated & Coder & Models \\
\midrule
CT-Corpus & Shares & 47 & 91 & 64--84 & 64--87 & 99 & 98--100 \\
 & Differences & 47 & 88 & 66--84 & 68--83 & 99 & 94--97 \\
POLIANNA & Shares & 36 & 78 & 17--35 & 14--36 & 100 & 85--95 \\
 & Differences & 36 & 88 & 59--78 & 67--83 & 86 & 65--76 \\
CUAD & Shares & 29 & -- & 13--38 & 14--41 & -- & 88--99 \\
 & Differences & 29 & -- & 58--80 & 69--86 & -- & 55--80 \\
MFRC & Shares & 4 & 50 & 0--12 & 0--25 & 100 & 94--100 \\
 & Differences & 4 & 100 & 0--2 & 0 & 88 & 34--68 \\
\bottomrule
\end{tabular}
}
\end{table}

Extraction errors carry through to the downstream estimates. The magnitude of the effect depends on the corpus (Table~\ref{tab:benchmark-downstream}). For the clinical trials, coverage for the LLM coders is somewhat below coverage for a single annotator. For the policy texts and the contracts, the LLM-based estimates of how common each label is are biased enough that the bootstrapped intervals around the shares estimated from the LLM-coded datasets contain the share in the human-coded reference labels for only 13--38\% of shares. Differences between groups hold up better, because a bias of similar magnitude and direction in both groups may partly cancel. Carrying variation across coding passes into the bootstrapped intervals around the estimates changes the results only moderately, because a bias shared by every pass stays in the point estimate. Model choice is also consequential. Each model is wrong for at least one comparison in the clinical trials corpus. However, the incorrect comparison varies by LLM (Appendix~\ref{app:benchmark}).

These findings are consistent with existing work
demonstrating that errors in automated annotations can
carry through to substantive estimates even when the
annotations are relatively accurate~\citep{egami2023using,
teblunthuis2024misclassification,baumann2025llmhacking}.
Carrying variation across extraction runs into
downstream estimates widens the bootstrapped intervals around those estimates, and systematic errors that persist
across runs stay in the point estimates.

\underline{When the LLM coders agree but differ from the human coders.} The labels provided by LLM coders for the Reddit comments data reveal a failure mode that stability-based diagnostics do not detect. For these estimates, all five models differ from the estimates based on human annotations in the same direction (Appendix~\ref{app:mfrc}). Each LLM tagger finds more appeals to equality and fewer non-moral comments in US-politics comments than in everyday-morality comments. However, the human coders find no difference in appeals to equality and slightly more non-moral comments in US politics. The pattern from the human coders holds regardless of how we combine the labels from the human coders. Pooling the single-pass and stability-filtered versions for each model, the intervals around the estimated differences contain the human-coded reference estimates in only 0--2\% of comparisons (Table~\ref{tab:benchmark-downstream}). For Equality, Care, and Non-Moral, the intervals exclude the majority-vote estimates in every dataset version, including the consensus versions.

Existing work has documented the difficulty of recovering human judgments in subjective annotation tasks and the implications of these differences for downstream social
science estimates~\citep{schroeder2025human,
nakamura2026observational}. Our results illustrate a
further difficulty for researchers working without
reference annotations: agreement across models need not
provide a signal that the resulting substantive estimates diverge from those produced by human coders.

\subsection{Portability of the Diagnostics}
\label{app:portability}
Thus far, the corpus-level diagnostics presented in both the paper and the appendix take advantage of the reference labels attached to each
dataset. However, our underlying motivation is to characterize the performance of LLM coding agents on unlabeled data. Prior research has examined whether information about model performance on labeled datasets can be used to estimate model performance on unlabeled datasets \citep{garg2022leveraging,baek2022agreement,fu2023estimating}.
Research on model calibration has also examined whether measures of uncertainty learned across multiple tasks generalize to new tasks
\citep{ovadia2019can,shen2024thermometer}.

In this section, we ask whether potential quality diagnostics learned on labeled corpora give information about the quality of LLM coding
on other corpora. We present the performance of each model $\times$ dataset pairing on diagnostics that can be computed without reference
labels, such as label frequency across coding passes and agreement across models \citep{xiong2024can,baek2022agreement}.

A researcher working with a new dataset could use such diagnostics to rank the extracted labels from most to least likely to be correct (testing discrimination), to estimate the proportion of extracted labels that are correct (testing calibration), or to decide which documents a human coder should review first~\citep{gligoric2025unconfident} (testing error identification). These applications depend on how well the relationship between the diagnostics and correctness generalizes across corpora. We also examine whether variation in substantive estimates across dataset versions is informative about how far the estimates are from those based on reference annotations.

We test whether these relationships carry over across the four benchmarks. We fit the prediction models on three corpora and evaluate them on the fourth, holding out each corpus in turn. A researcher can also compute the spread of an estimate across dataset versions without reference labels. We therefore check
whether that spread tracks how far each estimate is from the estimate based on the human-coded reference labels.

\underline{Data.} We stack the four corpora into one table at the level of document $\times$ label $\times$ model, over every label in each vocabulary, including labels a model did not extract (313{,}505 rows on the documents outside the prompt-writing sets). The features do not use the human-coded reference labels. The features are label frequency $p_{it}$ for the label-model pairing; the mean label frequency of the same label in the same document across the other four models; the number of other models that keep the label at $\tau = 0.8$; whether the greedy pass from the model extracts the label (with an indicator for a missing greedy pass); the run-to-run stability of the document for the model; the standard deviation across coding passes of the number of labels extracted; the log of the document length in words; and the log of the vocabulary size. Our outcome measure is whether the label is present in the human-coded reference set for the document, regardless of whether the model extracted the label.

\underline{Models.} We fit two logistic regressions with standardized features. The first regression covers the labels that a model extracted in at least one coding pass. This regression estimates the probability that each of those labels is in the reference set. The second regression covers the labels that the model did not extract in any coding pass. This regression estimates the probability that each of those labels is in the reference set even though the model never extracted the label. The label frequency from the model is zero for every label in the second regression. The second regression therefore does not include the label frequency as a feature. We fit each regression on three corpora and evaluate the regression on the fourth. We fit the standardization only on the training corpora. The baseline is a constant prediction at the rate in the training corpora.

\underline{Results.} Table~\ref{tab:benchmark-portability} reports the held-out results. Two results are not in the table. Within each corpus, without any fitting, the label frequency across the other models ranks the labels a model extracted better than the label frequency from that model itself in 18 of the 20 model--corpus pairs. And labels a model missed are rare overall (0.4--13\% of the labels a model did not extract) but much more common among labels that at least one other model kept (6--43\%).

To prioritize documents for human review, we sum the predicted risk of error over every label in the vocabulary for each document. The predicted probability for a label comes from the first regression when the model extracted the label in at least one coding pass. The predicted probability comes from the second regression when the model never extracted the label. For a label in the stability-filtered set ($\tau = 0.8$), the risk is the predicted probability that the label is absent from the reference set. For any other label, the risk is the predicted probability that the label is present in the reference set. We rank the documents for each model by their total predicted risk. A false positive is a label in the stability-filtered set that is absent from the reference set. A false negative is a label in the reference set that is absent from the stability-filtered set. For each model, we compute the share of the false positives that fall in the 10\% of documents with the highest total risk. We compute the same share for the false negatives. We average each share over the five models and report the mean of the two shares. For the estimates, we compare three measures of spread that do not use the human-coded reference labels with the distance between each estimate and the estimate from the reference labels: the standard deviation of the estimate from a model across the 20 single coding passes from that model, the standard deviation of the stability-filtered-set estimates across models, and the change between $\tau = 0.5$ and $\tau = 1.0$.

\begin{table}[hbt!]
\centering
\caption{Do diagnostics carry over to a new corpus? Each row reports the results of held-out evaluation of logistic regressions fitted on features that do not use the human-coded reference labels. We fit on three corpora and evaluate on the fourth. The outcome is whether the label is in the human-coded reference labels. The ``Extracted label is correct'' columns cover the labels a model extracted in at least one pass. The ``Missed label'' columns cover the labels that a model did not extract in any coding pass. ``AUC'' measures how well the predictions rank the held-out labels (0.5 is chance). ``Brier'' gives the mean squared error of the predicted probabilities, and ``Base'' is the Brier score for a constant prediction at the training-corpus rate. ``Predicted'' and ``Actual'' respectively provide the mean predicted and actual share of correct labels (\%). The ``Errors found'' columns give the share of the errors in the stability-filtered set for a model that fall in the 10\% of documents ranked highest by predicted risk, or lowest by stability. We compute this share separately for false positives and for false negatives, average each share over the five models, and report the mean of the two shares. A random review of 10\% of the documents would identify 10\% of the errors on average.}
\label{tab:benchmark-portability}
\resizebox{\textwidth}{!}{

\begin{tabular}{lrrrrrrrrrr}
\toprule
 & \multicolumn{5}{c}{Extracted label is correct} & \multicolumn{3}{c}{Missed label} & \multicolumn{2}{c}{Errors found, top 10\%} \\
\cmidrule(lr){2-6}\cmidrule(lr){7-9}\cmidrule(lr){10-11}
Held-out corpus & AUC & Brier & Base & Predicted & Actual & AUC & Brier & Base & By risk & By stability \\
\midrule
CT-Corpus & 0.96 & 0.102 & 0.257 & 78 & 67 & 0.88 & 0.024 & 0.013 & 15 & 13 \\
POLIANNA & 0.76 & 0.217 & 0.250 & 47 & 58 & 0.80 & 0.094 & 0.104 & 16 & 9 \\
CUAD & 0.89 & 0.241 & 0.273 & 69 & 40 & 0.77 & 0.329 & 0.057 & 11 & 9 \\
MFRC & 0.72 & 0.224 & 0.272 & 44 & 31 & 0.75 & 0.192 & 0.053 & 13 & 12 \\
\bottomrule
\end{tabular}
}
\end{table}

The prediction models rank labels in the held-out corpora better than chance. However, their estimates of the proportion of labels that are correct can differ substantially from the proportions in the reference annotations (Table~\ref{tab:benchmark-portability}). In the contracts corpus, for example, the prediction model estimates that 69\% of the labels extracted at least once are correct, whereas only 40\% are in the reference set. Ranking documents by the predicted risk of error modestly improves on a random selection of documents for review. Reviewing the 10\% of documents with the highest predicted risk finds 11--16\% of the errors, versus 10\% for a random sample. At the level of the estimates, the spread across the dataset versions for a model, or across models, tracks how far an estimate is from the estimate based on the human-coded reference labels for the clinical trials, and only weakly on the other corpora.

The ability to rank predictions by their likelihood of
being correct is distinct from the ability to assign
calibrated probabilities of correctness. This distinction
is important in work on uncertainty quantification and
classifier evaluation without target-domain reference
labels~\citep{platanios2014estimating,kapoor2024large}.
In our benchmarks, diagnostics learned on other corpora are better at ranking extracted labels by their likely correctness than at estimating the fraction of labels that are correct.
Moreover, the ability to identify likely errors at the
label level does not necessarily translate into an
ability to identify biased substantive estimates.
\subsection{What We Learn Across Extraction Tasks}

\begin{table}[htbp]
\centering
\caption{Extraction challenges and the accuracy of the best model on each benchmark. Accuracy is the micro F1 compared to the human-coded reference labels for the corpus (stability-filtered sets, $\tau = 0.8$). The Coders column scores each coder relative to the curated gold standard for CT-Corpus and POLIANNA. CUAD releases no individual annotations. For MFRC, the reference labels are the majority vote of the three human coders, so the human coders cannot be compared to the majority vote. The figure in parentheses scores the model relative to one coder at a time, in the same way that the human coders are scored against each other. Kimi K2.5 is among the highest-scoring models on CT-Corpus and has the highest F1 on CUAD and MFRC. For POLIANNA, Llama 3.3, Kimi K2.5, and Qwen3-235B are within $0.01$ of each other.}
\label{tab:benchmark-challenges}
\begin{tabular}{lp{6.2cm}cc}
\toprule
Corpus & Main extraction challenge & Best model F1 & Coders F1 \\
\midrule
CT-Corpus & Specialized vocabulary & 0.88 & 0.93 \\
CUAD & Specialized terminology and long documents & 0.74 & -- \\
POLIANNA & Technical content and interpretive judgment & 0.61 & 0.79 \\
MFRC & Interpretive judgment & 0.55 (0.46) & (0.41) \\
\bottomrule
\end{tabular}
\end{table}

Table~\ref{tab:benchmark-challenges} summarizes the main extraction challenge in each corpus and the accuracy of the best model.

\subsection{Scope of the Benchmarks}
\label{app:benchmark-scope}
Our benchmarks test the pipeline's extraction step. All four corpora have been public for years (CUAD since 2021, CT-Corpus and MFRC since 2022, and POLIANNA since 2023), so the LLMs may have seen the texts or the annotations in training~\citep[on benchmark contamination, see][]{sainz2023nlp}. If so, the benchmarks overstate how accurate the LLM coders would be on unseen text. The reference sets also differ in how their labels were established. CUAD releases only adjudicated labels, so we cannot assess the performance of individual human coders. The reference labels for MFRC are the majority vote of three human coders who often disagree.

\clearpage

\section{Critical Materials Application: Data, Ontology, and Extraction}
\label{app:critical-data}

This appendix documents the construction of the critical materials dataset, the coding and extraction procedures, the human validation, and the limits of its coverage.

\subsection{Sampling Frame and Coverage}

Datasets derived from administrative records are an important source for research on state capacity, industrial policy, and scientific investment. However, the underlying data represent a challenging context for comparative measurement and analysis. Administrative records are typically unstructured (text-heavy), institutionally fragmented, and collected and organized for bureaucratic purposes. As a result, aggregation and standardization are a pervasive barrier to use~\citep{grossmann2025introducing}. Existing work gathers, cleans, and harmonizes administrative data at scale on federal procurement and spending, lobbying and special interests in rulemaking, lawmaking, and treaty formation~\citep{bonica2016database, carpenter2020data, delano2025bulk, kim2018lobbyview, grossmann2025introducing, omari2025comprehensive, porter2025campaignview, purpura2006automated}.
Critical-materials records pose three challenges. Some are specific to critical materials, and some are shared with other domains that span scientific research and policy.

The first challenge is observability and selection. Offices and programs have different expectations about the visibility of their programs, ranging from classified and restricted to internally unrestricted but with limited public-facing summaries to publicly announced and disseminated. Similarly, different agencies and offices operate under differing legal requirements, norms, and practices to distribute a comprehensive accounting of their projects, creating an information environment in which it is challenging to assemble a comprehensive sampling frame.

Given accessible data, the second challenge is institutional fragmentation and incomplete sampling. Programs are administered by different agencies and by offices within agencies, each of which may have different recording styles.   The fragmentation and sampling challenge extends to terminology and description as well as administrative ownership. Office descriptions may be under a thematic umbrella, such as critical materials, while others may group and describe programs according to technical challenges or constituent industrial and chemical processes.
These differing release formats make a consistent sampling frame hard to build. We address this by using explicit ``critical materials'' tags as our selection criteria. However, the trade-off is that we exclude programs in which the relationship to critical materials programs is implicit. Examples of such omitted programs could be a scientific office with a portfolio dedicated to improving chemical extraction processes, of which several funded grants improve extraction processes for specific critical materials. Conversely, including all programs whose constituents possibly relate to critical materials introduces a challenging unsupervised selection problem that we address in follow-up work.

Information synthesis constitutes the third major challenge: program descriptions vary widely in granularity, referencing materials at different levels of specificity (e.g., elemental families versus industrial forms) and at different stages of processing (e.g., extraction, separation, refinement, conversion). Midstream industrial processes are technically complex and poorly captured by standard taxonomies, such as trade system classifications. Bottlenecks frequently occur in processing, purification, and conversion stages that require domain-specific interpretation to classify with consistency and precision. Conducting analysis from the data that is both visible and available requires developing a measurement infrastructure that harmonizes inputs across heterogeneous and partially observable industrial, technical, and political systems. Descriptive heterogeneity and inconsistent granularity make it harder for analysts to compare investment and output across programs, potentially obscuring persistent bottlenecks in processing capacity.

Together, these challenges create a difficult context for information extraction. The difficulty of the task has wide-ranging implications, because investments are meant to relieve supply-chain bottlenecks that serve as tools of statecraft. There is also a mapping gap between engineering-defined process stages and the categories familiar to the analysts, policymakers, and annotators who use the resulting data. Assessing the distribution of investment across the value chain therefore requires non-specialists to distinguish among technical activities that they may categorize differently. Our validation shows the difficulty directly: non-specialist coders working from a written ontology have particular difficulty separating upstream from midstream stages (see \hyperref[sec:application-validation]{Application: Critical Materials Investments}), and midstream stages are the processing stages most often associated with supply bottlenecks. Critical materials investment is thus a useful test case for the geopolitics of the scientific frontier, where policy-relevant outcomes depend on technical distinctions that are hard for non-specialists, whether human coders or general-purpose language models, to pass reliably.
\subsection{Data Collection}

\begin{figure}[hbt!]
    \centering
    \includegraphics[width=0.66\textwidth]{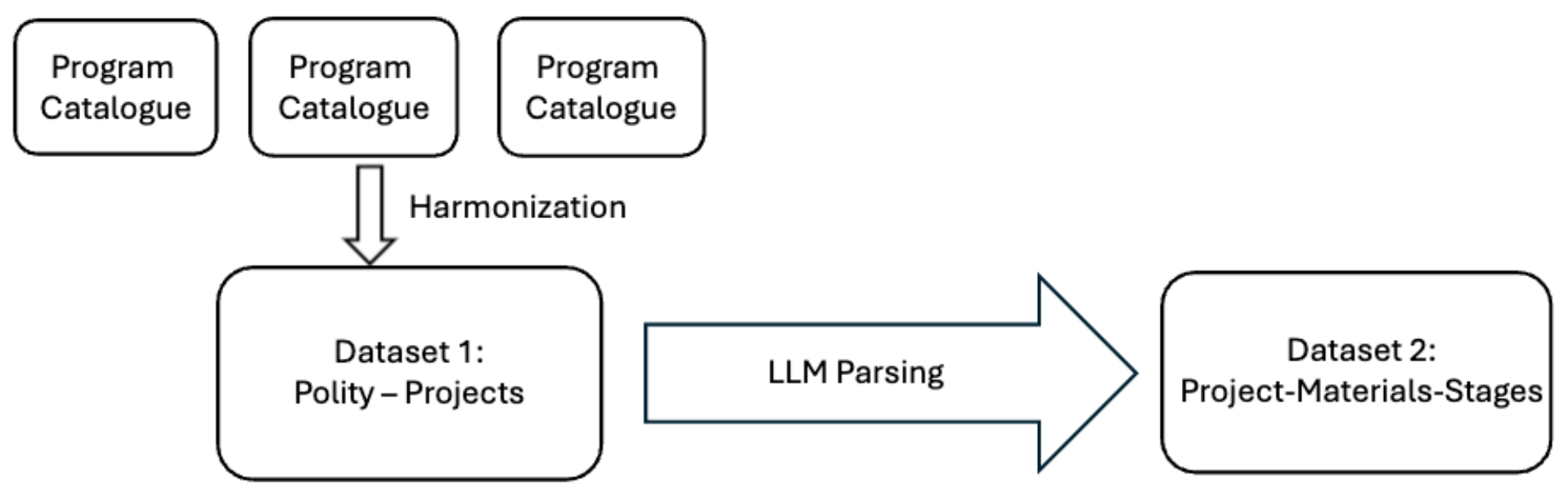}
    \caption{Schema of data harmonization and parsing flow}
    \label{fig:data-flow} 
\end{figure}

We compiled project records from government websites, legislative records, and trade publications. For civilian programs, we restricted inclusion to programs with comprehensive project-level documentation and excluded programs documented solely through selective press releases. As described below, we made an exception for the Department of Defense records. All records were harmonized into a unified schema containing a unique project identifier, an unstructured textual project description, the funding program, implementing agency, and sponsoring polity.
Source data are heterogeneous in format and organization. The European Union's Critical Raw Materials Act (CRMA) provides centralized, structured records with program and materials metadata. Each of the 60 CRMA strategic projects appears twice in the Commission's published material, once in the selection list and once in the strategic-projects factsheet, with differently worded descriptions. We combine the two descriptions into a single record per project. Programs from the United States are more fragmented across offices and agencies; our initial sample covers four Department of Energy programs (ARPA-E, EERE, NETL, RE-COVER). We treat these four programs as a well-documented baseline. We included Department of Defense critical-materials awards made under the Defense Production Act Title III, the Industrial Base Analysis and Sustainment (IBAS) program, and the Office of Strategic Capital. These records come from two public sources: the Department's announcements of individual critical-materials awards (51 records, excluding announcements of programs, determinations, or workforce funding), and the Department's Investment Intelligence Center tracker, which lists IBAS and DPA awards with recipient, amount, and a short capability statement (12 records in the tracker's strategic-and-critical-materials sector that have no announcement, excluding two analysis contracts).  We additionally include investments from Japan's METI and South Korea's MOTIE. The data pipeline is illustrated in Figure~\ref{fig:data-flow} and the records are summarized by Table~\ref{tab:country-agency-program}.

\begin{table}[hbt!]
\centering
\caption{Critical Materials Projects by Country, Agency, and Program}
\label{tab:country-agency-program}

\begin{tabularx}{\textwidth}{lp{3.6cm}Xrr}
\toprule
\textbf{Polity} & \textbf{Agency} & \textbf{Program(s)} & \textbf{Project N} & \textbf{Triplet N}\\
\midrule
European Union & European Commission & CRMA Strategic Projects & 60 & 107\\
Japan & METI & JOGMEC & 9 & 11\\
South Korea &  & MOTIE & 12 & 25\\
United States & Department of Energy & ARPA-E, EERE, NETL, RE-COVER & 105 & 325\\
United States & Department of Defense & DPA Title III, IBAS, Office of Strategic Capital & 63 & 109\\
\bottomrule
Total & & & 249 & 577\\
\end{tabularx}

\end{table}

\paragraph{Initial sampling frame and subsequent expansion.}

The data included in our initial dataset were passn from publicly documented civilian critical-materials programs with comprehensive grant-level records. We identified target programs by searching for critical materials supply chain initiatives, then identifying initiatives whose investments are published in their entirety on official government websites. This produced a set of programs that is disproportionately civilian-facing. We did not differentiate between infrastructure programs and scientific development programs, as both exist on the continuum of production capacity.

We exclude classified programs and those that release only partial records, such as through intermittent press releases or announcements from grantees.
The Department of Defense records described in the critical-materials application are an exception. They combine the Department's Investment Intelligence Center award tracker with its announcements of individual awards, and we include these records to cover defense production investments that civilian programs miss.
\subsection{Ontology Scaffolding}
\label{app:critical-ontology}

We set a fixed vocabulary for the LLM extraction using two linked ontologies, a value-chain stage schema and a materials taxonomy.
The ontologies provide a common vocabulary for distinguishing processes and materials in LLM and human annotation.

The core harmonization challenge is twofold: mapping materials across varying levels of granularity and linking investments to value-chain stages. Program data can vary substantially in granularity: some agencies describe high-level material families (e.g., ``lithium''). Other agencies reference specific industrial products (e.g., ``lithium hexafluorophosphate (LiPF$_6$)''). Likewise, stages in the value chain can be targeted at a high-level, such as ``a recycling project... to contribute to the supply of [battery-grade lithium and manganese]''\footnote{https://www.iea.org/policies/26758-strategic-projects-of-the-crma, project 33} or with specific process information, such as ``lithium (Li) ... recovered from produced water using a liquid-liquid solvent extraction process, employing selectively functionalized ionic liquids as solvents.''\footnote{Project in US DOE NETL portfolio} The ontologies provide a hierarchical structure that enables consistent cross-linkage across these levels.

\subsubsection{Value Chain Schema}

\begin{figure}[H]
\centering
\includegraphics[width=0.8\textwidth]{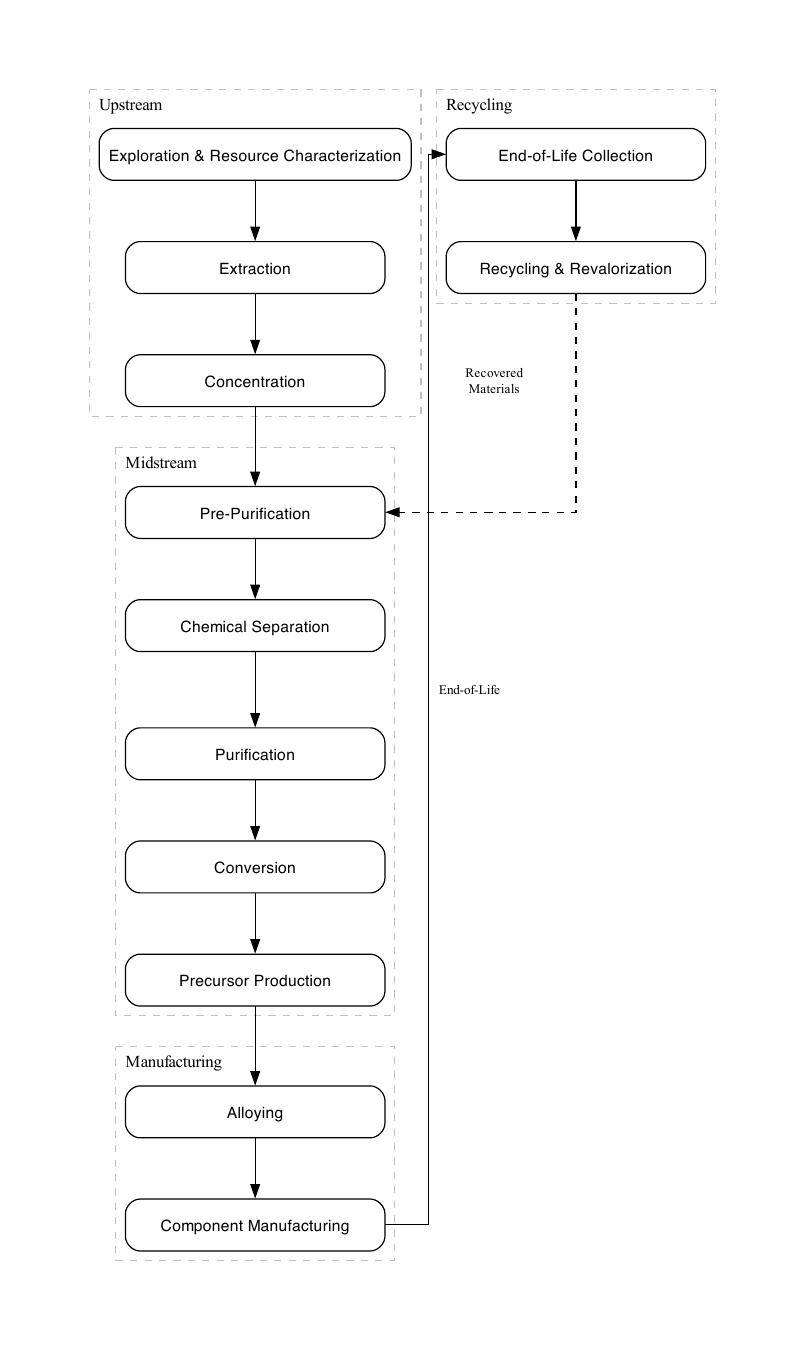}
\caption{The 12 fine-grained stages in the four value-chain categories. The diagram omits the four general labels, the three cross-cutting labels, and the unknown label (Table~\ref{tab:stage-labels}).}
\label{fig_stages_Schema}
\end{figure}

We segment the value chain into fine-grained stages that distinguish the processing steps at which materials are extracted or transformed. The stage schema (\texttt{stages\_v2.json}, released with the code) defines 20 labels (Table~\ref{tab:stage-labels}). Twelve labels are fine-grained stages, such as extraction, concentration, chemical separation, purification, and conversion. The fine-grained stages belong to four value-chain categories: upstream, midstream, manufacturing, and recycling (Figure~\ref{fig_stages_Schema}). Each of the four categories also has a general label for descriptions that name the category but not a specific stage. Three cross-cutting labels cover research and development, process intensification, and demonstration or scale-up. A final label marks a stage as unknown or unspecified. Although this level of granularity makes the extraction task more difficult, economic bottlenecks for critical materials often concentrate in specific parts of the value chain~\citep[e.g.,][]{ramirez2026lithium}.

\begin{table}[hbt!]
\centering
\caption{Stage labels in the value-chain schema. In each of the four value-chain categories, the general label comes first and is followed by the fine-grained stages.}
\label{tab:stage-labels}
\begin{tabular}{lp{10.5cm}}
\toprule
Category & Labels \\
\midrule
Upstream & Upstream (general); Exploration and resource characterization; Extraction; Concentration \\
Midstream & Processing (general); Pre-purification; Chemical separation; Purification; Conversion; Precursor production \\
Manufacturing & Manufacturing (general); Alloying; Component manufacturing \\
Recycling & Recycling (general); End-of-life collection; Recycling and revalorization \\
Cross-cutting & Substitution and efficiency R\&D; Process intensification; Demonstration and scale-up \\
Unknown & Unknown or unspecified \\
\bottomrule
\end{tabular}
\end{table}

The stage labels allow coders to classify activities at the most precise level supported by the project descriptions. Researchers can then compare the extracted activities with the processing stages where supply chains are known to be concentrated.

To facilitate downstream mapping to trade data, we incorporate likely Harmonized System (HS) Code mappings, with qualitative mapping-uniqueness assessments, for each value-chain stage; sensitivity of HS-based trade-concentration analysis to this mapping is addressed in a companion paper.

\subsubsection{Materials Taxonomy}

\begin{figure}[hbt!]
    \centering

    \begin{minipage}{0.45\textwidth}
        \centering
        \includegraphics[width=\linewidth]{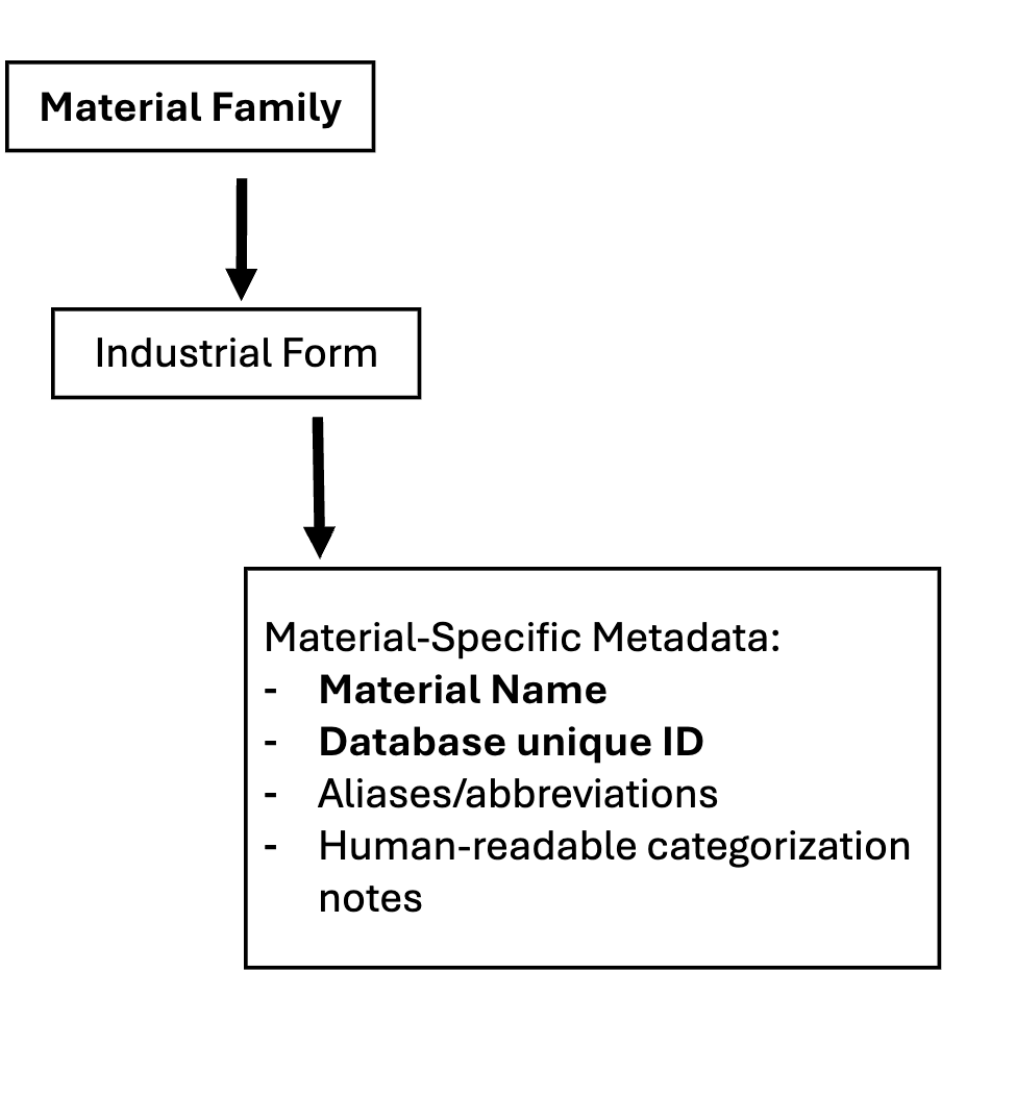}
        \caption*{(a) General classification schema}
    \end{minipage}
    \hfill
    \begin{minipage}{0.45\textwidth}
        \centering
        \includegraphics[width=\linewidth]{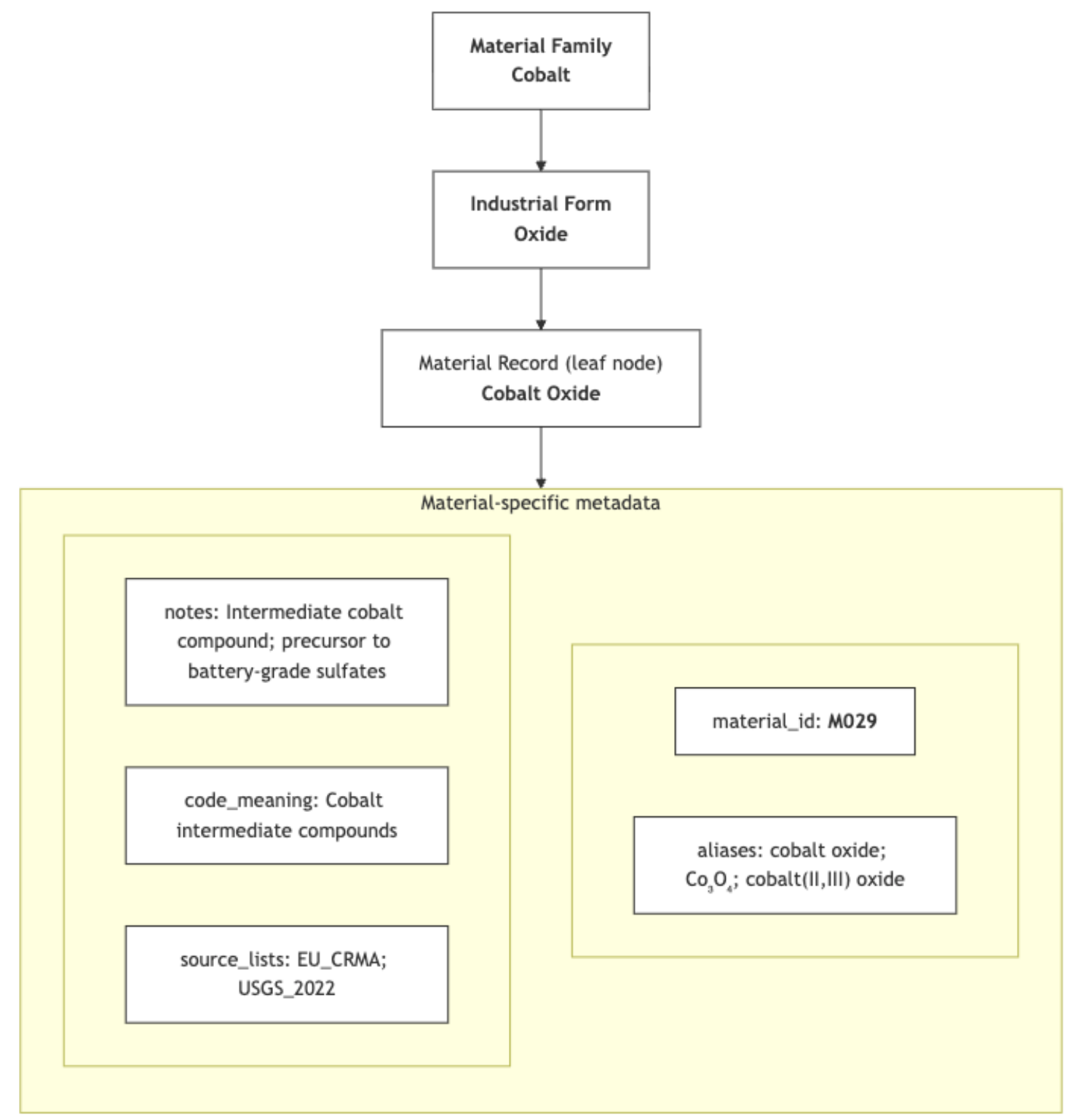}
        \caption*{(b) Example of a categorization for one example material (cobalt oxide)}
    \end{minipage}

    \caption{Example material classification hierarchy: general schema and a worked example (cobalt oxide).}
    \label{fig:mats_tax}
\end{figure}

To standardize our materials coverage and connect across the diverse coverage of inputs, we develop a materials taxonomy based on material ``families'', industrial use, and specific material forms. To seed our initial list of materials, we integrated official polity-level critical materials lists, scientific summaries (e.g., USGS), and material forms observed in trade data. Each material entry includes a unique identifier, hierarchical classification and alias mappings. Optional metadata fields capture industrial forms and contextual notes to support human interpretation and automated parsing. Our mapping process is summarized in Figure~\ref{fig:mats_tax}.

We treat official critical materials lists and the United States Geological Survey critical materials analysis as canonical materials sources, with a particular emphasis on using these to establish coverage of 40 material categories at the ``family'' level of classification. We then set our coverage for specific material forms, the terminal node in our hierarchy, via an iterative search in scientific, policy, and trade data for specific chemical and material forms for each of the materials at the family level. This generated 155 specific materials, after merging entries that described the same material under different names.
To assist human review and LLM parsing, we added metadata into the ontology that encodes additional domain details, such as specific industrial pathways associated with the material in the final node, alternative names and spellings via an ``alias'' field, and substantive notes on the material.

Together, the material and stage ontologies enable structured extraction of project--material--stage triplets from program descriptions. Our ontology consists of a hierarchical list of material families, industrial forms, specific material forms, form aliases, and associated value chain stage(s).

\subsection{Implementing the Extraction Pipeline}

\begin{figure}[hbt!]
    \centering
\includegraphics[width=\linewidth]{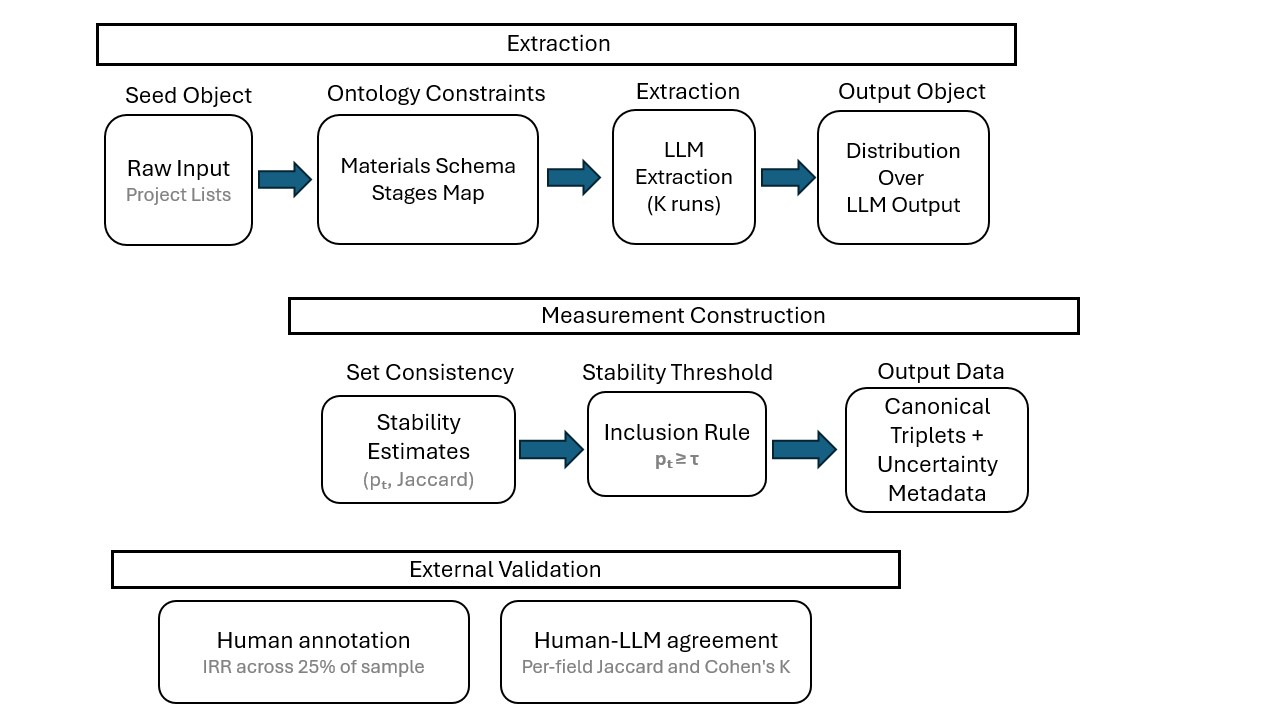}
    \caption{Design schema of stability-based measurement from LLM extraction.}
    \label{fig:cs_process}
\end{figure}

Our coding pipeline turns heterogeneous, unstructured program descriptions into structured project--material--stage triplets in four steps (Figure~\ref{fig:cs_process}). The steps constrain the output to the ontology and measure how much the output varies across runs.

\paragraph{1. Ontology Constraints}

Before prompting our parser, we constrain the search space by generating a bounded set of candidate materials for each project description. If structured metadata fields are present in the source dataset (e.g., a designated strategic material field), those identifiers are automatically seeded into the candidate set. This reduces omission risk and constrains the semantic search space.
We identified candidate materials through alias (keyword) matching across all terminal material nodes, a hierarchical lookup mapping that links specific material forms upward to their respective material families, and, when available, structured metadata seeding. For each program, the model was given a filtered subset of plausible identifiers, passn from the full ontology of 155 material forms across 40 material families.

Limiting the set of semantic choices available to the model allows us to reduce computational load, reduce spurious material generation, and improve run-to-run consistency. Our candidate shortlisting is deterministic and fully reproducible, limiting stochasticity to the extraction stage.

\paragraph{2. Triplet Extraction}

Given a project and corresponding candidate material set, we prompt the open-weight Kimi K2.5 large language model (LLM), served by the University of Virginia Research Computing GenAI service, to extract structured triplets of the form (Appendix~\ref{app:model-comparison} compares results with an earlier run using gpt-4o-mini):

\[
(m_i, s_j, a, e, c),
\]
where $m_i$ is a material identifier passn strictly from the candidate shortlist, $s_j$ is a value-chain stage identifier passn from the predefined set, $a$ is a short activity descriptor, $e$ is evidence text quoted from the description, and $c$ is a model-reported confidence indicator.

The model is instructed not to generate novel material or stage identifiers and to select ``unknown'' where the text does not support a triplet assignment, given the ontological scaffolding. By bounding the extraction, we convert the task from open-ended semantic interpretation to bounded structured extraction. These constraints promote more stable results as well as interoperability with downstream trade-stage mappings and prevent ontology drift.

\paragraph{3. Schema Validation and Hierarchical Normalization}

After running the model, we normalize the data into our hierarchical schema to ensure that the output remains comparable, even as the underlying granularity changes across descriptions. We implement a suite of deterministic validation checks to further align the data. These entail standardizing identifiers such as polity, office, and alternate ways of describing materials. We deduplicate any repeated project-material-stage triplets.

We reconcile the material and stage assignments relative to our hierarchical rules. When a description references both a material family and a specific industrial form (e.g., ``rare earth elements'' and ``neodymium oxide''), the hierarchical logic of the schema determines whether to keep both levels or resolve the attribution to the more specific node. This ensures that assignments respect the granularity structure of the ontology and avoids double-counting.

Industrial descriptions frequently omit explicit stage language or reference intermediate processes ambiguously. To prevent forced misclassifications, the extraction prompt permits stage = ``Unknown or Unspecified'' and material = ``Unknown.'' Finally, the parser encodes uncertainty into the dataset by returning the candidate triplet along with a confidence estimate about the assignment.

\paragraph{4. Multi-Run Stability Evaluation}
We run the extraction $R = 20$ times per project at $T = 0.4$ and keep the triplets that appear in at least a share $\tau = 0.8$ of the runs. Appendix~\ref{app:stability} defines the stability measures.

\subsection{Human Coding and Agreement}
\label{app:critical-human}

We evaluated our LLM-assisted pipeline relative to human coding. We first examine where the human coders disagree. We then compare the labels from human coders with those from the LLM pipeline. The design reflects our motivating premise, namely that non-specialist human coding of a fine-grained technical taxonomy is a challenging and noisy process.

For human annotation, we drew a random stratified sample of 61 investment records (about $25\%$ of the records collected at the time). Each EU CRMA project appeared twice in that collection, so four of the sampled records are second descriptions of a project already in the sample. We keep one coding per project. The validation set therefore has $N = 57$ distinct projects (23\% of the dataset). Each project was independently coded by three annotators (one coder skipped one project).
The human coders were instructed to assign material identifiers and value-chain stage labels using the same controlled ontology used to prompt the LLM extractor. The human coders were additionally provided with a document summarizing the substance of each step in the processing value chain and differentiating among similar steps. We include this document in the Supplemental Materials.
Coders additionally recorded an ordinal confidence rating (Low / Medium / High) for each assignment using a compressed scale designed to minimize disagreements attributable to scale interpretation.

The shared vocabulary limits disagreement arising from the use of different terminology. Coders may still overlook information, interpret project descriptions differently, or apply the categories differently. This design allows human–human disagreement to serve as a direct baseline for evaluating automated extraction. We report human inter-rater reliability (IRR) and human–pipeline agreement separately.

\underline{Human inter-rater reliability.} Agreement among human coders was moderate for material identification and substantially lower for fine-grained stage assignment. For material labels, pairwise agreement ranged from $0.43$ to $0.54$ with mean Jaccard similarity between $0.56$ and $0.68$ and macro-$\kappa$ values between $0.42$ and $0.57$. Aggregating materials to the family level substantially improved reliability: exact agreement ranged from $0.52$ to $0.63$, mean Jaccard similarity from $0.66$ to $0.75$, and macro-$\kappa$ from $0.59$ to $0.70$.

The inter-coder agreement for fine-grained stages was much lower. Pairwise exact agreement ran from $0.12$ to $0.23$, mean Jaccard similarity from $0.18$ to $0.27$, and macro-$\kappa$ from $0.08$ to $0.14$. When we group stages into value-chain categories (upstream, midstream, manufacturing, recycling), a majority of coders agreed on $43$ of the $57$ projects, versus $25$ projects at the level of individual stages.

This pattern reflects the cognitive demands of maintaining consistent distinctions across a large technical ontology. Stage assignments often require interpreting descriptions of processing activities that map onto closely related but technically distinct stages (e.g., chemical separation, purification, and conversion). As a result, coders must interpret heterogeneous project descriptions while maintaining a consistent mapping to the ontology. The most frequent disagreements concern the distinction between upstream and midstream activity. Computed for each value-chain category separately on the 56 projects that all three coders labeled, agreement among the three coders is moderate for upstream ($\alpha = 0.46$) and recycling ($0.43$) but low for midstream ($0.15$) and manufacturing ($0.09$), a category that the human coders assigned in only 5\% of their project codings. The three most common patterns of disagreement, covering 14 of the 39 projects on which the category sets from the human coders differ, all turn on whether an activity is upstream or midstream. Merging upstream and midstream into one category improves agreement on the merged category ($\alpha=0.55$), but agreement remains limited. Across all groupings of adjacent categories, the highest average agreement is $0.44$, reached by merging every stage before recycling into one category.

\underline{Human–LLM agreement.} We evaluated the automated extraction compared to majority human assignment, restricted to validation projects for which a majority (at least two of three coders) agreed on an identical label set. Among the $46$ of $57$ validation projects with a materials-family majority, the Kimi K2.5 extraction ($\tau = 0.8$) achieved exact agreement of $0.46$ and a mean Jaccard similarity of $0.55$ with the majority human assignment -- below the human inter-coder agreement observed for the same task (mean Jaccard $0.66$--$0.75$).

For exact stages, on the $25$ of $57$ projects where a majority of coders agreed, exact agreement between the pipeline and the human label set was $0.48$, and mean Jaccard similarity $0.49$.

Agreement is limited even at the broader category level. For the $43$ of $57$ projects where a majority of coders agreed on the value-chain categories (upstream, midstream, manufacturing, or recycling), the exact agreement was $0.49$ and mean Jaccard similarity $0.53$.

\subsubsection{Krippendorff's $\alpha$ with the Model in Place of a Coder}
\label{app:critical-human-llm}
Run-to-run stability of the parser and the agreement among human coders measure different things. Run-to-run stability measures the repeatability of a single model across coding passes at a fixed temperature. Inter-rater agreement measures the agreement among different coders. A model can produce the same labels repeatedly without agreeing with the human coders. To compare the agreement among human and LLM coders, we compute Krippendorff's $\alpha$ among the three coders, and then recompute it with each coder swapped out in turn for the stability-filtered label set from Kimi K2.5 ($\tau = 0.8$).

We compute Krippendorff's $\alpha$ separately for each label, treating the presence or absence of the label as a nominal variable. We then average $\alpha$ over the labels whose presence varies across coders. We drop Unknown labels before computing $\alpha$. At the category level, we also drop the three cross-cutting labels. When a coder or the model assigns no remaining label to a project, we record every label as absent for that coder and project. The three-coder $\alpha$ uses the 56 projects that all three human coders labeled. The comparisons with Kimi K2.5 use the projects for which the stability-filtered extraction keeps at least one labeled triplet. This restriction leaves 43 projects, or 44 projects when Kimi K2.5 replaces the coder who skipped one project. We recompute the three-coder baseline on the same 43 projects. These 43 projects are a different set from the 43 projects on which a majority of the human coders agreed on the value-chain categories. The Kimi K2.5 extraction is the stability-filtered dataset of 577 triplets from 210 projects (Appendix~\ref{app:stability}).

At the value-chain-category level, swapping Kimi K2.5 in for any one coder leaves $\alpha$ the same or raises it ($\alpha = 0.32$--$0.50$ with the LLM, versus $0.29$ among the three coders on the 43 matched projects). The category assignments from the LLM do not reduce agreement on these projects. At the exact-stage level, swapping in the LLM raises $\alpha$ only slightly above the very low human-only value ($0.14$--$0.19$, versus $0.11$). Fine-grained stage assignment is hard for non-expert human coders and the model alike, so agreement at this level is low in absolute terms. For material families, swapping in the LLM lowers $\alpha$ ($0.48$--$0.53$, compared to $0.63$ among the human coders): the material-family labels from the LLM agree with the human coders less than the human coders agree with each other. Appendix~\ref{app:model-comparison} gives bootstrap intervals for these comparisons on a common set of projects, along with the same comparison for every model.

\subsection{Coverage and Remaining Validation Challenges}
\label{app:critical-coverage}

The common coding scheme makes it possible to compare records across polities, but the coverage and accuracy of the resulting dataset remain limited.

Our dataset prioritizes programs for which comprehensive grant- or contract-level records are publicly available, with the exception of the Department of Defense records described below. Reporting architectures differ \textit{across} polities: centralized initiatives provide consolidated documentation. Distributed systems disperse program information across agencies. The dataset therefore covers \textit{publicly documented civilian and defense investments}, a subset of all capacity-building expenditures. Because we built the seed data for precision and validation, we collected only programs already tagged as critical-materials programs. The dataset leaves out projects whose connection to critical materials is implicit, as well as classified programs and programs with unstructured documentation. Future work will relax these requirements by developing additional search and inclusion criteria.

The Department of Defense records include only awards listed in the Investment Intelligence Center tracker or announced individually by the Department. These records cover only part of the Department's critical-materials procurement. Extending the parser to holistic procurement data, such as USAspending.gov, introduces distinct ingestion and labeling challenges, including filtering, grant/contract heterogeneity, and scale. We therefore treat procurement data as a future extension.

Within this scope, the material--stage assignments are derived from project descriptions. These descriptions vary in technical specificity. When stage information is implicit or underspecified, the parser assigns ``unknown''. This conservative design reduces over-assignment but may understate stage coverage. Finally, whether the funded capacity was built is a separate question. The materials taxonomy and stage schema balance granularity against interoperability. Alternative stage boundaries could yield different aggregation structures, particularly in midstream processes where chemical activities overlap, and any ontology embeds substantive assumptions about process boundaries.

Our validation compares the automated extraction with non-specialist human coders because we have no expert-adjudicated ground truth for these records. The benchmark results suggest that repeated extraction can provide information about likely errors. However, whether the stability--error relationship holds in the critical-materials corpus requires expert adjudication. A fuller validation design would also test stability and accuracy across prompts~\citep{barrie2024promptstability}, choose models on held-out labeled data---as current guidance on model selection for annotation recommends~\citep{alizadeh2024modelselection, hilbig2026modelselection, mclaren2026modelselection}---and compare agreement across these variations with the human agreement reported in \hyperref[sec:application-validation]{Application: Critical Materials Investments}. Prior work on LLM annotation finds that reliability across design variations is lower than reliability across repeated runs of one fixed configuration~\citep{reiter2026instrument}, and raises related concerns about annotation stability, replicability, and misclassification bias~\citep{reiss2023testing, tornberg2024best, camuffo2026variance, teblunthuis2024misclassification, barrie_replication}. Political-science work on the same design-sensitivity problem~\citep{halterman2025codebook} supports the point, though that work frames the problem differently than we do here.

The specification curve (Figure~\ref{fig:spec-curve}) shows how estimates based on extracted triplets vary with the choice of extraction model and retention rules. Carrying the variation across coding passes into the bootstrapped intervals around the estimates only slightly increases the share of those bootstrapped intervals that have the point estimate from the human-coded reference labels in the benchmarks. Variation across coding passes does not account for errors that the passes share (see \hyperref[sec:substantive-estimates]{Consequences for Substantive Estimates}). For regression inference on these data, design-based correction methods for LLM-derived labels (e.g., \citet{egami2023using}; see also prediction-powered inference,~\citealp{angelopoulos2023ppi}) use a labeled subsample to correct the estimates for extraction error.

\section{LLM Extraction: Formal Specification and Stability Analysis}
\label{app:stability}

\subsection{Extraction Setup and Two-Layer Representation}

For each investment project $i$, we request $R=20$ coding passes with stochastic decoding at a fixed temperature ($T=0.4$) and with the same prompt. As in Appendix~\ref{app:probextraction}, $\mathcal{R}_i$ denotes the set of successful runs and $R_i=|\mathcal{R}_i|$. Each successful run $r\in\mathcal{R}_i$ produces:
\begin{equation}
\mathcal{T}_{i,r} = \left\{ (m_{irj}, s_{irj}, a_{irj}, c_{irj}) \right\}_{j=1}^{J_{ir}},
\end{equation}
where $m_{irj}$ is a material identifier, $s_{irj}$ is a value-chain stage identifier, $a_{irj}$ is an activity label, and $c_{irj} \in [0,1]$ is model-reported triplet confidence. All emission-level metadata, including evidence spans and review flags,
are preserved.

We preserve the model output and construct two representations of the extracted labels. The raw emission layer contains one row
per LLM-emitted triplet per run: $(project\_id, run\_id, material\_id, stage\_id,
c_{irj})$. Within each run, duplicate emissions of the same $(material\_id, stage\_id)$
pair---which arise when the parser identifies multiple evidence spans for a single
triplet---are collapsed into a stable within-run identity layer, with
confidence aggregated via the median. The stable identity layer forms the basis
for all between-run stability analysis.

\subsection{Between-Run Stability}

For project $i$, let $S_{i,r} = \{(m,s): (m,s,a,c) \in \mathcal{T}_{i,r}\}$ denote the set of material--stage pairs extracted in successful run $r$. We quantify between-run
stability via two complementary metrics.

\paragraph{Pairwise Jaccard Stability.}
\begin{equation}
J(S_{i,r}, S_{i,r'}) = \frac{|S_{i,r} \cap S_{i,r'}|}{|S_{i,r} \cup S_{i,r'}|}.
\end{equation}
We report the mean and median across all $\binom{R_i}{2}$ pairs of successful runs, where $R_i$ is the number of successful runs for project $i$.

\paragraph{Modal Set Mass.}
Let $S_i^\star \in \arg\max_{S} \#\{r \in \mathcal{R}_i : S_{i,r} = S\}$ be a modal extracted set.
The exact match rate is:
\begin{equation}
\text{ExactMatch}_i = \frac{\#\{r \in \mathcal{R}_i : S_{i,r} = S_i^\star\}}{R_i}.
\end{equation}

\subsection{Item-Level Label Frequency}

Label frequency is defined as in Appendix~\ref{app:probextraction}, with the material--stage pair as the label. Let $\mathcal{U}_i = \bigcup_{r\in\mathcal{R}_i} S_{i,r}$ be the set of pairs that appear in any successful run for project $i$. For each $t \in \mathcal{U}_i$, the label frequency $p_{it}$ is the share of the $R_i$ successful runs whose set $S_{i,r}$ contains $t$. A successful run that does not emit $t$ contributes zero. Missing runs are excluded rather than treated as empty sets. The dataset that we use for the case study keeps the pairs with $p_{it} \geq \tau$:
\begin{equation}
\mathcal{T}_i^{(\tau)} = \{t \in \mathcal{U}_i : p_{it} \geq \tau\}, \quad \tau = 0.8.
\end{equation}

\subsection{Conditional Confidence Aggregation}

When triplet $t$ is produced in run $r$, the parser emits a confidence score
$u_{irt} \in [0,1]$. Confidence is undefined for runs in which $t$ is not emitted.
We summarize confidence \textit{conditional on inclusion}:
\begin{equation}
\tilde{u}_{it}^{\text{median}} = \mathrm{median}\{u_{irt} : t \in S_{i,r}\},
\end{equation}
with analogous 25th and 75th percentiles. This separates \textit{inclusion
instability} (captured by $p_{it}$) from label confidence (captured by
$u_{irt}$)---quantities that are related but should not be conflated.

\subsection{Computational Cost and Reproducibility}

The repeated-coding design requires $N \times R$ initial requests per model, where $N$ is the number of projects: here, $249 \times 20 = 4{,}980$ requests, excluding retries and the greedy pass. Run as a batch job on the University of Virginia high-performance computing cluster with six requests at a time, stability mode took about four hours of wall-clock time. Each run uses the same prompt structure, temperature, and reasoning mode. For each $(project, run)$ we record the requested model, temperature, prompt version (a hash of the prompt template), ontology version, execution time, and full structured JSON output, and the run manifest records the model name the serving endpoint reports for every response. For Kimi K2.5, we did not send a seed. The requests used stochastic decoding at a fixed temperature. The endpoint reports a model name (Kimi K2.5) but no version or system fingerprint, so reproducing the canonical artifact depends on the recorded outputs.
The canonical raw artifact is a line-delimited JSON file with one record per $(project\_id, run\_id)$. Each downstream table is rebuilt deterministically from this file, without re-querying the model. The comparison run in Appendix~\ref{app:model-comparison} called the \texttt{gpt-4o-mini} model alias. OpenAI lists both the alias and the gpt-4o-mini-2024-07-18 snapshot among the models scheduled for retirement. OpenAI deprecated that snapshot on 2026-10-14, and API access is scheduled to end on 2027-01-14.

\section{Model Comparison}
\label{app:model-comparison}

Because the gpt-4o-mini-2024-07-18 snapshot loses API access on 2027-01-14, we re-ran the full stability design with Kimi K2.5 (Moonshot AI), an open-weight model served by the University of Virginia Research Computing GenAI service. We retained the prompt, response schema, deterministic post-processing rules, number of coding passes ($R = 20$), and temperature ($T = 0.4$). We turned off the reasoning mode of Kimi K2.5. The inputs and taxonomy versions differ in the ways described below. Each $(project, run)$ pair is a separate request. Ten of the 4{,}980 Kimi K2.5 requests (0.2\%) came back truncated at the 4{,}000-token limit, and we re-drew them with the same settings.

To check whether the differences between these two models are specific to Kimi K2.5, we repeated the design with three more open-weight models from two developers. Qwen3-235B-A22B-Instruct-2507 (Alibaba) is a mixture-of-experts model with 235 billion parameters, 22 billion of them active per token. Llama 3.3 70B Instruct (Meta) is a dense 70-billion-parameter model. Llama 4 Maverick 17B-128E Instruct (Meta) is a mixture-of-experts model with about 400 billion parameters, 17 billion of them active. We ran Qwen3-235B and Llama 4 Maverick from the FP8 releases published by their developers and Llama 3.3 at full (BF16) precision. We served each model ourselves with vLLM 0.33.0 in a batch job on the same cluster, on four NVIDIA A100 GPUs (Qwen3-235B, Llama 3.3) or four NVIDIA B200 GPUs (Llama 4 Maverick), with weights pinned to a fixed Hugging Face revision recorded in each run manifest. The prompt, response schema, post-processing, $R$, $T$, and token limit are unchanged, and output was constrained to the response schema, as for Kimi K2.5. Each request carried a sampling seed fixed by its $(project, run)$ pair, and if the output was truncated or could not be parsed, we re-drew it once with a different seed. Llama 3.3 and Llama 4 are distributed under the Llama 3.3 and Llama 4 Community License Agreements (Built with Llama).

Coding passes truncated at the token limit on both attempts are reported as missing: ten Qwen3-235B coding passes (0.2\%, in nine projects) and 30 Llama 3.3 coding passes (0.6\%). Llama 4 Maverick returned all 4{,}980. All 30 missing Llama 3.3 coding passes come from two Department of Defense awards, one for manganese (18 of 20 coding passes missing) and one for tin processing (12 of 20). Per-project statistics use whatever coding passes exist, so the manganese project enters the Llama 3.3 statistics with two coding passes. Each truncated raw response that we retained for inspection (one from Qwen3-235B, 68 from Llama 3.3) looks the same: valid JSON up to a field value, then tab characters until the token limit. The truncations illustrate one way schema-constrained decoding can fail. Schema-constrained decoding allows any amount of whitespace between JSON tokens. All 68 Llama 3.3 truncations break off right after the model assigns the placeholder for an unspecified material. The other open-weight models handle these two records badly too. They return either the same placeholder or the same set of unrelated materials (arsenic, beryllium, and indium for both awards, plus manganese for the manganese award and cobalt and uranium for the tin award), and the materials taxonomy has no entry for tin. The failures therefore concentrate on records for which the candidate materials were a poor match to the descriptions.

Seeding did not make the self-served coding passes replayable. We re-sent 60 completed Qwen3-235B coding passes, one from each of 60 randomly chosen projects, with their original seeds. Sent one at a time, two replays agreed with each other on the material--stage set in all 60 coding passes (and on the full structured output in 59). But neither replay reproduced the original run. The original run processed 32 requests at once. The replays matched the original material--stage set in 34 of 60 coding passes (57\%), about as often as two coding passes of the same project with different seeds agree (53\%). With batched serving, the output of a model depends on which other requests share the same batch, because the numerical operations used in inference are not invariant to batch size~\citep{he2025nondeterminism}. In our replay test, using the same seed reproduced the material--stage set when both sets of requests were processed one at a time, but did not reliably reproduce the earlier batched output. So, as with the hosted models, the released artifacts rest on the recorded outputs (Appendix~\ref{app:stability}).

Our results comparison is limited to the 186 projects all five models parsed; the lower panels of Tables~\ref{tab:model-stability} and~\ref{tab:model-stages} add the 63 Department of Defense award records that gpt-4o-mini did not parse. Two differences in the inputs remain. First, each EU CRMA project appears twice in the source records, once in the selection list and once in the strategic-projects factsheet. The four open-weight models parsed one record per project that combines both descriptions. The gpt-4o-mini values use the gpt-4o-mini output for the selection-list description only. Second, gpt-4o-mini was run against version 4.1 of the materials taxonomy, in which ten material identifiers were each shared by two materials; version 4.2, used for the open-weight models, gives each material its own identifier. Only two of the shared identifiers show up in the gpt-4o-mini output: one joins two tungsten materials (same family), and one joins germanium and uranium (59 of 16{,}409 raw emissions in the full gpt-4o-mini run).

\begin{table}[hbt!]
\centering
\caption{Run-to-run stability by model ($R = 20$, $T = 0.4$). Missing coding passes are requests truncated at the token limit on both attempts.}
\label{tab:model-stability}
\resizebox{\textwidth}{!}{

\begin{tabular}{lrrrrr}
\toprule
 & gpt-4o-mini & Kimi K2.5 & Qwen3-235B & Llama 3.3 70B & Llama 4 Maverick \\
\midrule
\multicolumn{6}{l}{\emph{186 projects parsed by all five models}} \\
\quad Missing draws (total) & 0 & 0 & 9 & 0 & 0 \\
\quad Union triplets & 1,421 & 1,925 & 2,164 & 1,346 & 1,330 \\
\quad Mean of project mean pairwise Jaccard & 0.795 & 0.705 & 0.704 & 0.860 & 0.834 \\
\quad Median of project mean pairwise Jaccard & 0.912 & 0.721 & 0.727 & 0.961 & 0.967 \\
\quad Median exact-match rate & 0.85 & 0.70 & 0.70 & 0.95 & 0.95 \\
\quad Projects identical across all runs & 36.0\% & 24.2\% & 22.6\% & 49.5\% & 46.8\% \\
\quad Median $p_{it}$, all union triplets & 0.40 & 0.25 & 0.30 & 0.80 & 0.60 \\
\quad Triplets retained ($\tau=0.8$) & 510 & 468 & 509 & 679 & 560 \\
\quad Projects retained / dropped ($\tau=0.8$) & 160 / 26 & 153 / 33 & 166 / 20 & 176 / 10 & 169 / 17 \\
\midrule
\multicolumn{6}{l}{\emph{All 249 projects (adds 63 DoD records)}} \\
\quad Missing draws (total) & -- & 0 & 10 & 30 & 0 \\
\quad Union triplets & -- & 2,279 & 2,459 & 1,590 & 1,515 \\
\quad Mean of project mean pairwise Jaccard & -- & 0.699 & 0.704 & 0.837 & 0.852 \\
\quad Median of project mean pairwise Jaccard & -- & 0.706 & 0.723 & 0.920 & 0.971 \\
\quad Median exact-match rate & -- & 0.65 & 0.70 & 0.90 & 0.95 \\
\quad Projects identical across all runs & -- & 18.9\% & 20.5\% & 44.2\% & 48.6\% \\
\quad Median $p_{it}$, all union triplets & -- & 0.30 & 0.30 & 0.75 & 0.65 \\
\quad Triplets retained ($\tau=0.8$) & -- & 577 & 600 & 767 & 688 \\
\quad Projects retained / dropped ($\tau=0.8$) & -- & 210 / 39 & 218 / 31 & 232 / 17 & 231 / 18 \\
\bottomrule
\end{tabular}
}
\end{table}

Models differ considerably in self-consistency (Table~\ref{tab:model-stability}). The two Llama models are the most self-consistent while Kimi K2.5 and Qwen3-235B are the least self-consistent. The five models differ in developer, architecture, size, and training, and a single temperature affects each model's output distribution differently. We therefore do not attribute these differences to any one factor.

\begin{table}[hbt!]
\centering
\caption{Krippendorff's $\alpha$ among three human coders and with each coder replaced in turn by a model (mean over the three replacements), on the 31 validation projects that all three coders and all five models label, with 95\% bootstrap intervals ($B = 1{,}000$ project resamples). All models are scored on the same resamples, so the bootstrapped intervals around the differences between models are paired.}
\label{tab:model-alpha}
\resizebox{\textwidth}{!}{

\begin{tabular}{lcccccc}
\toprule
 & Three humans & gpt-4o-mini & Kimi K2.5 & Qwen3-235B & Llama 3.3 70B & Llama 4 Maverick \\
\midrule
\multicolumn{7}{l}{\emph{$\alpha$ with the model swapped in for a coder}} \\
\quad Material family & 0.64 [0.55, 0.79] & 0.39 [0.28, 0.49] & 0.48 [0.37, 0.61] & 0.49 [0.38, 0.63] & 0.42 [0.34, 0.53] & 0.48 [0.40, 0.60] \\
\quad Stage category & 0.35 [0.21, 0.48] & 0.40 [0.27, 0.51] & 0.45 [0.28, 0.58] & 0.43 [0.28, 0.55] & 0.45 [0.30, 0.58] & 0.45 [0.29, 0.55] \\
\quad Exact stage & 0.13 [0.05, 0.18] & 0.13 [0.06, 0.18] & 0.20 [0.09, 0.26] & 0.16 [0.06, 0.21] & 0.15 [0.07, 0.20] & 0.16 [0.07, 0.21] \\
\midrule
\multicolumn{7}{l}{\emph{Difference from gpt-4o-mini (paired)}} \\
\quad Material family &  & -- & 0.09 [0.05, 0.16] & 0.10 [0.03, 0.21] & 0.03 [-0.01, 0.10] & 0.09 [0.05, 0.17] \\
\quad Stage category &  & -- & 0.05 [-0.07, 0.13] & 0.03 [-0.04, 0.10] & 0.05 [-0.02, 0.12] & 0.04 [-0.05, 0.12] \\
\quad Exact stage &  & -- & 0.07 [0.01, 0.11] & 0.03 [-0.02, 0.06] & 0.02 [-0.01, 0.05] & 0.04 [-0.02, 0.07] \\
\bottomrule
\end{tabular}
}
\end{table}

Table~\ref{tab:model-alpha} repeats the Krippendorff's $\alpha$ comparison from Appendix~\ref{app:critical-human-llm} for every model, on the 31 validation projects for which all coders and all models had labels after stability filtering. Because of this restriction, the human-only values differ from the 43-project values in Appendix~\ref{app:critical-human-llm}. For material families, swapping in Kimi K2.5, Qwen3-235B, or Llama 4 Maverick for a coder gives a higher $\alpha$ than swapping in gpt-4o-mini, and every model stays below the human-only value. For exact stages, only Kimi K2.5 does better than gpt-4o-mini, and for stage categories the difference between each model and gpt-4o-mini is indistinguishable from zero.

Models with more stable outputs did not necessarily agree more closely with the human coders. Llama 4 Maverick and Llama 3.3 are equally self-consistent, but Llama 4 Maverick agrees with the coders on material families about as well as the two least self-consistent models, and Llama 3.3 agrees less well. The comparison resembles the benchmark results, in which more self-consistent models did not necessarily produce labels that agreed more closely with the human-coded reference sets.

\begin{table}[hbt!]
\centering
\caption{Value-chain stage-category shares of stability-filtered triplets ($\tau = 0.8$) by model.}
\label{tab:model-stages}
\resizebox{\textwidth}{!}{

\begin{tabular}{lrrrrr}
\toprule
Stage category & gpt-4o-mini & Kimi K2.5 & Qwen3-235B & Llama 3.3 70B & Llama 4 Maverick \\
\midrule
\multicolumn{6}{l}{\emph{186 projects parsed by all five models}} \\
\quad Upstream & 49.8\% & 49.1\% & 52.1\% & 35.4\% & 43.9\% \\
\quad Midstream & 7.2\% & 17.7\% & 19.7\% & 19.0\% & 26.1\% \\
\quad Manufacturing & 11.0\% & 3.4\% & 9.4\% & 11.5\% & 8.9\% \\
\quad Recycling & 21.8\% & 17.5\% & 15.7\% & 23.3\% & 14.5\% \\
\quad Other (R\&D/scale-up) & 1.6\% & 8.6\% & 2.2\% & 4.3\% & 3.0\% \\
\quad Unknown & 8.6\% & 3.6\% & 1.0\% & 6.6\% & 3.6\% \\
\midrule
\multicolumn{6}{l}{\emph{All 249 projects (adds 63 DoD records)}} \\
\quad Upstream & -- & 44.2\% & 48.2\% & 34.4\% & 41.1\% \\
\quad Midstream & -- & 22.4\% & 22.7\% & 20.3\% & 27.9\% \\
\quad Manufacturing & -- & 4.5\% & 10.2\% & 12.1\% & 9.6\% \\
\quad Recycling & -- & 17.2\% & 15.8\% & 22.7\% & 14.2\% \\
\quad Other (R\&D/scale-up) & -- & 8.3\% & 2.2\% & 4.3\% & 3.0\% \\
\quad Unknown & -- & 3.5\% & 1.0\% & 6.1\% & 4.1\% \\
\bottomrule
\end{tabular}
}
\end{table}

The distribution of processing stages in the stability-filtered dataset also differs by model (Table~\ref{tab:model-stages}). Upstream is the largest category for every model, though the upstream share varies by model, and all four open-weight models put far more triplets in midstream stages than gpt-4o-mini does. Manufacturing share was similar for four of the five models. Kimi K2.5 classified fewer triplets in manufacturing and more in R\&D and scale-up stages than the other models.

\begin{table}[hbt!]
\centering
\caption{Agreement between models on the 186 shared projects. Each cell gives the mean per-project Jaccard similarity of the stability-filtered sets of labels ($\tau = 0.8$) from two models. Cells above the diagonal compare exact (material, stage) triplets. Cells below the diagonal compare (material, value-chain category) pairs, including the category-level fallback. The diagonal (bold) gives the run-to-run similarity of each model with itself, the mean over projects of the mean pairwise Jaccard similarity (Table~\ref{tab:model-stability}). Materials are matched by name, because identifiers differ between taxonomy versions.}
\label{tab:model-agreement}
\resizebox{\textwidth}{!}{

\begin{tabular}{lrrrrr}
\toprule
 & gpt-4o-mini & Kimi K2.5 & Qwen3-235B & Llama 3.3 70B & Llama 4 Maverick \\
\midrule
gpt-4o-mini & \textbf{0.80} & 0.36 & 0.43 & 0.49 & 0.42 \\
Kimi K2.5 & 0.45 & \textbf{0.70} & 0.49 & 0.44 & 0.50 \\
Qwen3-235B & 0.55 & 0.62 & \textbf{0.70} & 0.49 & 0.45 \\
Llama 3.3 70B & 0.55 & 0.53 & 0.60 & \textbf{0.86} & 0.47 \\
Llama 4 Maverick & 0.48 & 0.65 & 0.61 & 0.57 & \textbf{0.83} \\
\bottomrule
\end{tabular}
}
\end{table}

As with our benchmark data, cross-model agreement is lower than within-model agreement (Table~\ref{tab:model-agreement}). The stability-filtered triplets from two different models for the same project have a mean Jaccard similarity of 0.36 to 0.50, compared with 0.70 to 0.86 across the coding passes within a single model, even though the stability-filtered label sets have already dropped the unstable triplets. Agreement between models is higher at the category level but still below each model's self-agreement. The extraction sets from different models thus differ substantially even after we remove labels that a model extracts inconsistently. The stability threshold addresses only sampling within a model, so it leaves differences between models in place. This fits evidence from annotation tasks that the choice of model and prompt can change substantive conclusions~\citep{baumann2025llmhacking}.

We find that some of the within-model instability represents models having difficulty choosing between stages in the same category. We therefore introduced a category-level fallback to try to stabilize this choice. When no exact stage matches or exceeds $\tau$ for a material in a project, but the material lands somewhere within one value-chain category in at least a share $\tau$ of the coding passes, we keep the material at the category level instead of dropping the material (the Unknown category is never a fallback target). Across the four open-weight models on all 249 projects, the fallback adds 23 to 161 material--category pairs and keeps 5 to 19 projects that the exact-stage filter drops entirely, without moving any category share by more than three percentage points. The fallback recovers projects and material--category pairs while making relatively modest changes to the category shares. The fallback does not address validity. The human coders mostly disagree between categories, and the fallback only merges stages within a category (see \hyperref[sec:application-validation]{Application: Critical Materials Investments}).

The four open-weight models use identical project descriptions, taxonomies, and extraction settings. Their agreement indicates how sensitive the labels are to model choice, without establishing which labels are correct. Across all 249 projects, at least three of the four models keep 510 material--category pairs, and all four keep 308. The stage mix of these consensus sets is close to that of the individual models. Midstream makes up 21.8\% of pairs kept by at least three models and 19.5\% of those kept by all four, versus 20.4\% to 30.1\% for the individual models at the same unit of analysis; upstream makes up 49.8\% and 51.9\%. Thus, the larger midstream share from the open-weight models survives imposing an agreement criterion. The validation sample does not establish whether those midstream assignments are correct: the most frequent disagreements among the human coders concern the boundary between upstream and midstream.

\clearpage
\section{Additional Critical Materials Sensitivity Results}
\label{app:critical-sensitivity}
This appendix reports the detailed extraction distributions, investment patterns by material and value-chain stage, and the specification comparisons supporting the application in the main text.

\subsection{Stability, Retention, and Dataset Composition}

\begin{table}[hbt!]
\centering

\begin{tabular}{lrrrrrrr}
\toprule
$\tau$ & Triplets & Projects & Upstream & Midstream & Manufacturing & Recycling & Unknown/Other \\
\midrule
0.5 & 890 & 248 & 37.1\% & 26.0\% & 5.1\% & 14.3\% & 17.6\% \\
0.6 & 786 & 241 & 38.9\% & 23.2\% & 5.3\% & 14.4\% & 18.2\% \\
0.7 & 673 & 227 & 42.5\% & 22.1\% & 4.9\% & 15.8\% & 14.7\% \\
0.8 & 577 & 210 & 44.2\% & 22.4\% & 4.5\% & 17.2\% & 11.8\% \\
0.9 & 475 & 194 & 46.3\% & 21.5\% & 3.6\% & 17.7\% & 10.9\% \\
\bottomrule
\end{tabular}

\caption{Triplet counts and value-chain category shares for the Kimi K2.5 extraction at different label-frequency thresholds $\tau$.}
\label{tab:tau-sensitivity}
\end{table}

\begin{figure}[hbt!]
    \centering

    \begin{minipage}{0.47\textwidth}
        \centering
        \includegraphics[width=\linewidth]{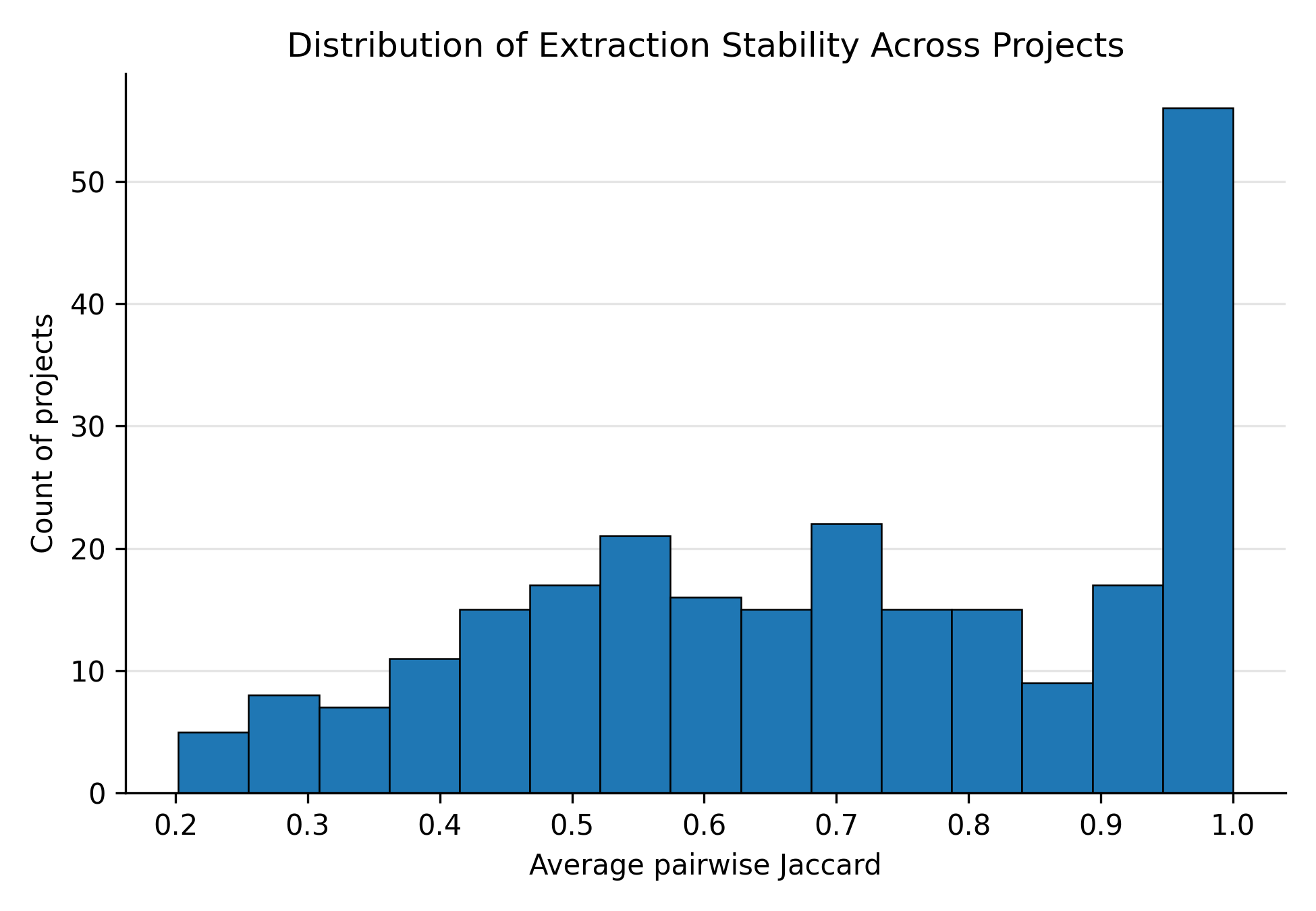}
        \caption*{(a) Distribution of the mean pairwise Jaccard similarity for each project across the R=20 runs. A cluster of projects is fully stable (near 1). The remaining projects spread across the full range.}
    \end{minipage}
    \hfill
    \begin{minipage}{0.47\textwidth}
        \centering
        \includegraphics[width=\linewidth]{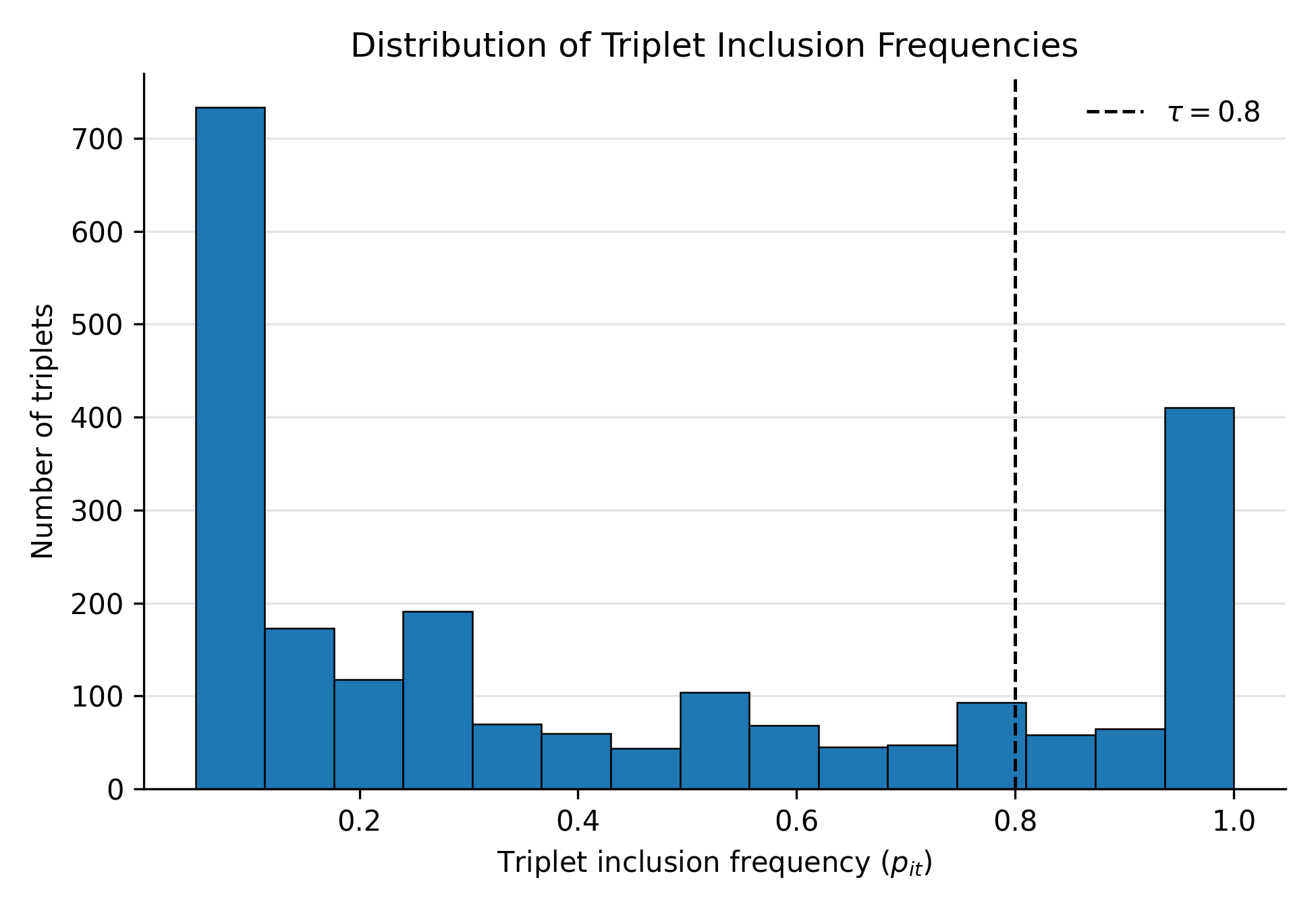}
        \caption*{(b) Distribution of triplet label frequencies $p_{it}$, with $\tau = 0.8$ marked by a vertical line. Label frequency is bimodal. A stable group of triplets appears in (nearly) every run. A larger group appears in only one or a few runs.}
    \end{minipage}
    \caption{Summary distribution of LLM sampling consistency}
    \label{fig:stability_comparison}
\end{figure}

The stability of the parser varies considerably across projects (Figure~\ref{fig:stability_comparison}a). For the median project, the mean pairwise Jaccard similarity across runs is 0.71. For 19\% of projects, every run gave the identical triplet set, and the other projects are spread across the whole range of similarity.

The 20 runs produced 2{,}279 distinct project--material--stage triplets, with a median label frequency of 0.30. Triplet-level label frequencies are bimodal (Figure~\ref{fig:stability_comparison}b).  Some triplets appear in nearly every run. A larger group of candidates appears in only one or a few runs. 

Table~\ref{tab:tau-sensitivity} shows how the number of triplets and projects kept, along with the downstream dataset composition, changes as the $\tau$ stability threshold changes. We use $\tau=0.8$ for the main dataset.

The triplets we keep are very stable (median $p_{it}=1.0$), even though stability at the project level is only moderate. The gap between label-level and project-level stability arises because the stability threshold drops a large set of low-frequency candidates. Some low-frequency triplets differ in the specificity of the stage label. For example, the same activity may be assigned a general processing label in one pass and a more specific processing stage in another. The final dataset has 577 project--material--stage triplets from 210 projects, announced by the European Union, Japan, South Korea, and the United States between 2011 and 2026.

Our extraction stability threshold drops 39 projects, none of whose triplets showed up consistently enough to meet $p_{it} \geq 0.8$. Since every project produced at least one triplet in every run, the loss reflects instability in this extraction configuration. Prompt refinement or targeted human review of low-stability projects could reduce the loss in future versions of the pipeline.

\subsection{Investment Patterns and Sensitivity to Extraction Choices}
\label{app:critical-patterns}

Our dataset records the project title, description, year, funding agency, program, and polity, along with the extracted materials and processing stages. We also retain the frequency with which the model extracts each triplet and summaries of model-reported confidence when the triplet is extracted. Researchers can use these fields to examine the consequences of changing retention rules and select records for additional review.
We demonstrate an application of our pipeline through a preliminary analysis of investment patterns for critical materials programs across the European Union, Japan, South Korea, and the United States.

Existing work, such as the International Energy Agency's Critical Minerals Outlook, also aggregates and analyzes global investment, supply, and demand. These reports are among the most comprehensive public analyses of critical-materials markets and pass on subject-matter expertise. Their window is short, since the first report was issued in 2023, and their summary output covers a limited set of materials: copper, lithium, nickel, cobalt, graphite, and rare earth elements. These materials also appear frequently in the coded project records. The IEA's 2025 report identifies manganese refining as an emerging bottleneck: China accounts for 95\% of global battery-grade manganese sulphate production, and projected supply falls short of demand in 2035~\citep[p.~182]{international2025global}.

\begin{figure}[H]
\centering
\includegraphics[width=\textwidth]{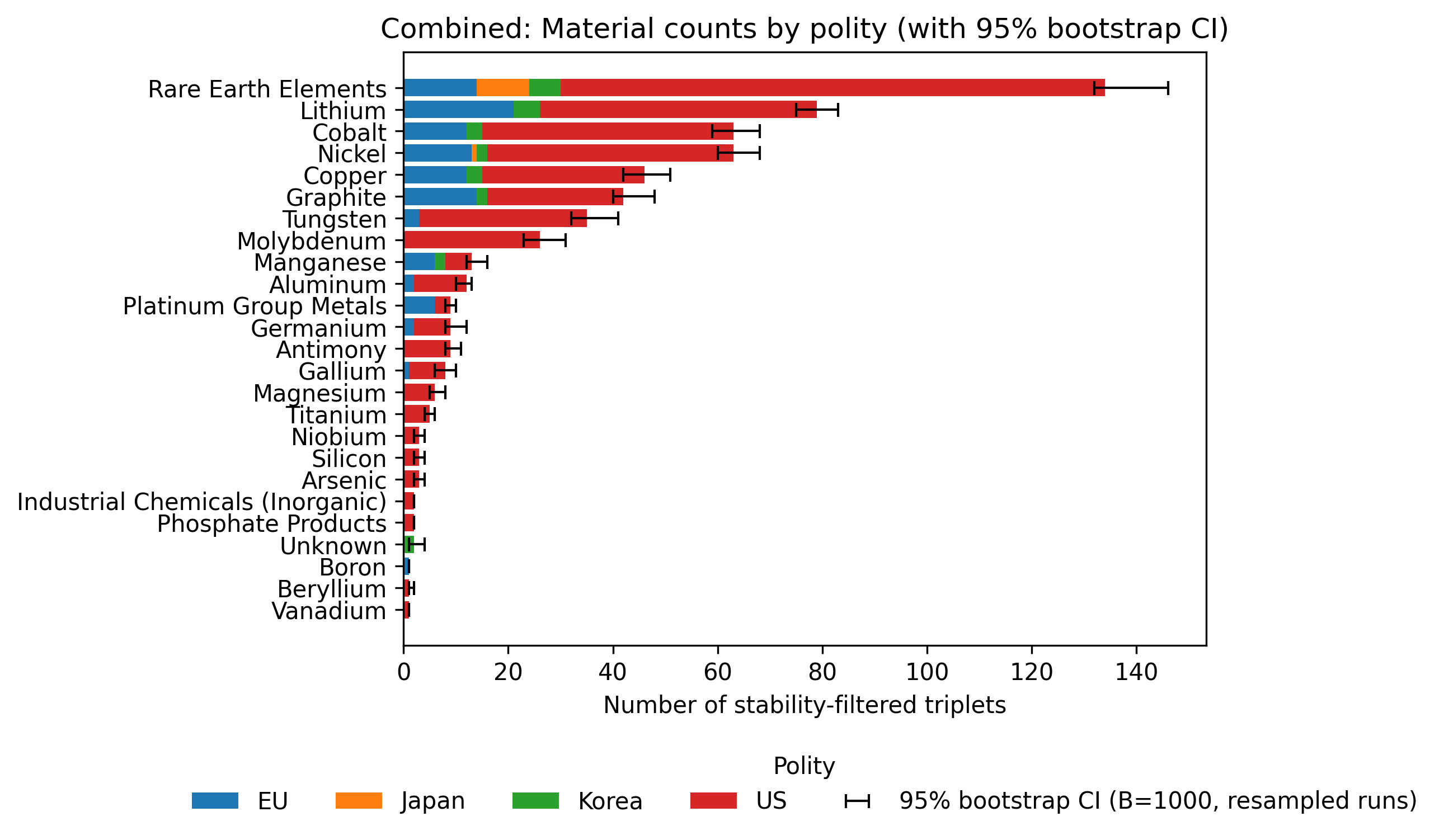}
\caption{Stability-filtered project--material--stage triplets by material family and polity, from the Kimi K2.5 dataset ($\tau = 0.8$; 577 triplets from 210 projects). Error bars show 95\% bootstrap intervals from resampling the 20 extraction runs with replacement and reapplying the stability threshold ($B = 1{,}000$).}
\label{fig_mats_investments}
\end{figure}

Figure~\ref{fig_mats_investments} shows the number of stability-filtered triplets for each material family, by polity. Lithium, cobalt, nickel, graphite, and rare earth elements account for many of the triplets. The US records also account for many of the triplets for molybdenum and tungsten.

The stability-filtered dataset also permits comparisons across value-chain stages. Stage assignments are the hardest to validate, and they bear directly on policy questions about processing bottlenecks.

\begin{figure}[H]
\centering
\includegraphics[width=\textwidth]{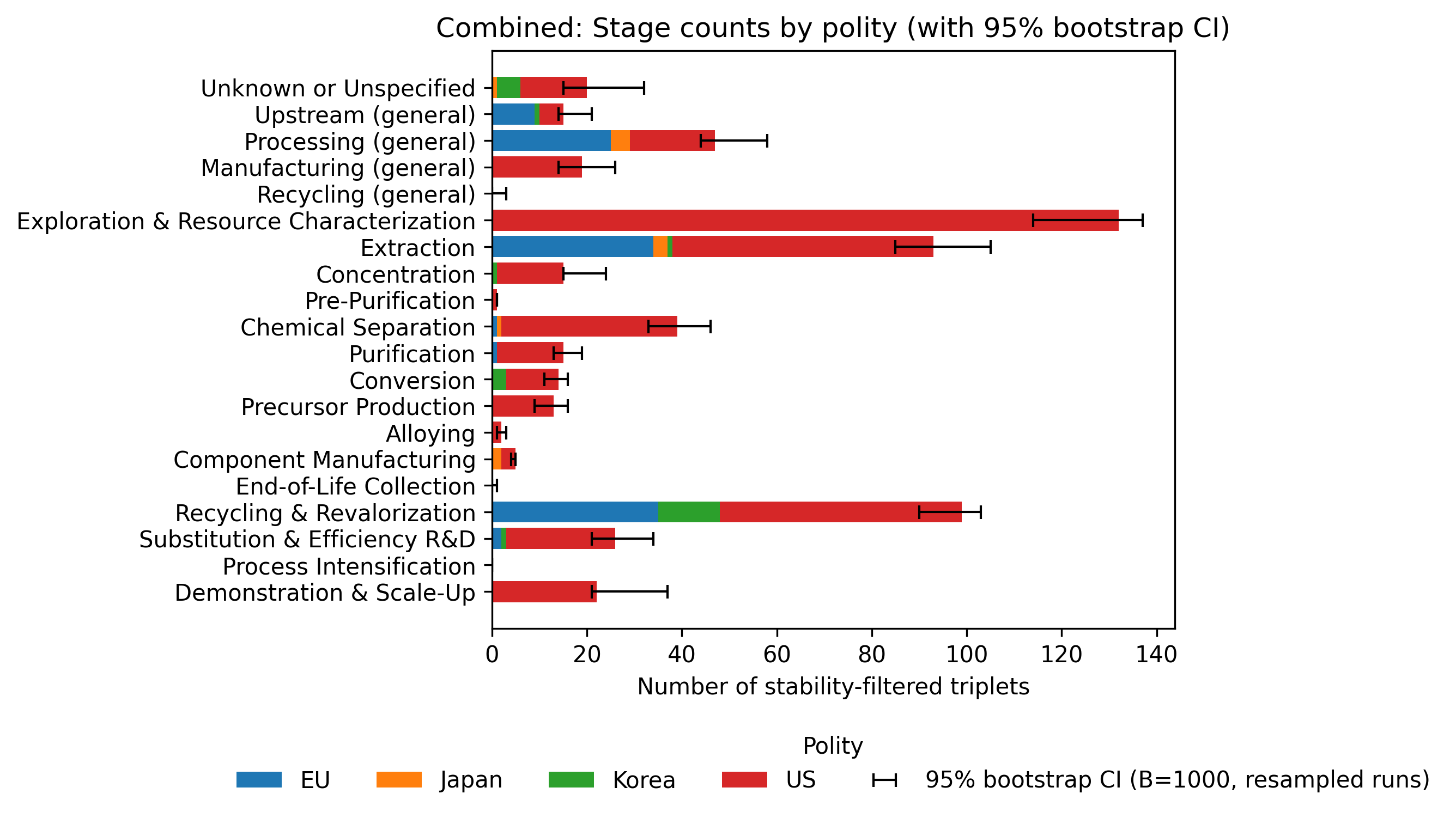}
\caption{Stability-filtered project--material--stage triplets by value-chain stage and polity, from the Kimi K2.5 dataset ($\tau = 0.8$; 577 triplets from 210 projects). Error bars show 95\% bootstrap intervals from resampling the 20 extraction runs with replacement and reapplying the stability threshold ($B = 1{,}000$).}
\label{fig_stages_investments}
\end{figure}

Figure~\ref{fig_stages_investments} shows the number of stability-filtered triplets for each value-chain stage, by polity. In the Kimi K2.5 dataset, upstream activity makes up 44.2\% of stability-filtered triplets, followed by midstream (22.4\%) and recycling (17.2\%). Upstream is the largest category for all five models. However, the share of triplets assigned to upstream stages depends on the LLM that does the coding. The choice of model may therefore affect conclusions about which parts of the value chain receive attention in the selected project records~\citep[e.g.,][]{international2025global, kannan2025digging}.

Imposing extraction stability thresholds changes the stage composition of the resulting dataset, as shown in Table~\ref{tab:tau-sensitivity}. When $\tau$ rises from $0.5$ to $\tau = 0.9$, the share of extracted triplets assigned to ``upstream'' value chain stages rises from 37.1\% to 46.3\%. One reason is that the projects removed by the threshold have a smaller upstream share and a larger midstream share than the projects retained. The dropped projects also have a much higher share of unknown-stage emissions. Stability filtering can therefore increase the estimated share of coded activities in upstream stages (as in Figure~\ref{fig_stages_investments}). If we return the most frequent triplet set for each dropped project to the extracted dataset, the upstream share at $\tau = 0.8$ falls from 44.2\% to 39.9\%. Upstream remains the most heavily represented stage category either way.

\subsection{Do Extraction Choices Change Substantive Conclusions?}

Recent work has documented the sensitivity of substantive
estimates to choices about LLM annotation models and
procedures~\citep{baumann2025llmhacking,reiter2026instrument}.
A related literature in the social sciences examines
the sensitivity of substantive findings to researchers'
choices about how to construct and analyze
datasets~\citep{steegen2016multiverse}. Here, we examine sensitivity at the point of data construction,
varying the model, the extraction run, and the rules
for filtering the triplets that appear most consistently across the runs. These considerations can shape comparisons researchers are likely to make with these data.  

To see whether extraction choices change substantive findings, we compute two quantities of interest across alternative versions of the dataset, in the spirit of multiverse and specification-curve analysis~\citep{steegen2016multiverse, simonsohn2020specification}. 

Our first quantity of interest is the share of project--material--stage triplets assigned to ``midstream.'' We look at this share in projects announced (1) before 2022 and (2) from 2022 onwards, a period that includes the introduction of the US Inflation Reduction Act and the EU Critical Raw Materials Act.
Our second quantity of interest is the difference in midstream share between US and EU projects. The comparison is motivated by the question of whether midstream activities make up a smaller share of the publicly documented activities in one polity than in the other.

We derive the different potential versions of data by varying extraction design choices. We compute alternate datasets based on the following designs: (1) a single pass of each open-weight model using the default settings (80 one-shot datasets); (2) stability-filtered labels at $\tau \in \{0.5, \dots, 1.0\}$; (3) labels kept at $\tau = 0.8$, with the most frequently extracted triplet set restored for each project that the threshold would otherwise drop; (4) two consensus datasets that keep each project--material--stage triplet that (4a) at least three, or (4b) all four, open-weight models keep at $\tau = 0.8$; and (5) the single greedy extraction from each model with the temperature set to zero ($T = 0$). 

The consensus datasets match exact triplets. The material--category consensus in Appendix~\ref{app:model-comparison} is a separate analysis that uses the category-level fallback.

We split the projects by announcement year into projects announced before 2022 and projects announced in 2022 or later. We omit projects with no announcement year from this comparison. The midstream share for a group of projects is the number of midstream triplets divided by the number of all triplets in that group. The denominator includes triplets assigned to the cross-cutting stages and to the unknown stage. The bootstrap resamples projects with replacement from all 249 projects. We do not stratify the resamples by polity or by period. The number of projects in each group therefore varies across resamples.

This produces 114 dataset versions based on the same underlying 249 projects. Figure~\ref{fig:spec-curve} shows the two estimates for each dataset version. Intervals are 95\% bootstrap intervals over projects ($B = 1{,}000$, with the same resamples for every version). These bootstrapped intervals show the uncertainty a researcher would report from one version. The spread of point estimates shows how the estimates vary across extraction choices. 

Each dataset version shows a higher midstream share for projects announced from 2022 onward (Figure~\ref{fig:spec-curve}, upper panel). Three of the four open-weight models agree closely on the size of the rise. Whether this increase in midstream share is distinguishable from zero depends on how the dataset was built. For 79\% of the one-shot datasets, the bootstrapped interval around the estimated increase excludes zero. The bootstrapped interval around the increase estimated from the greedy extraction---the dataset a researcher would get by extracting each record once at temperature zero---also excludes zero for every model.

The version that we report in our primary results is based on Kimi K2.5 with a stability threshold set at $\tau = 0.8$ and reasoning set to off. In this specification, the midstream share of triplets rises by 0.11 (95\% bootstrapped interval $[-0.03, 0.24]$). 

For the three models that yield similar estimates of the increase, much of the remaining variation concerns whether the bootstrap interval includes zero. A single coding pass keeps nearly every project. Stability filtering drops projects with no sufficiently frequent triplets (39 for Kimi K2.5 at $\tau = 0.8$). The consensus rules drop additional projects. Retaining fewer projects tends to widen the bootstrap intervals and can change whether the increase is distinguishable from zero. Whether filtering also reduces extraction error in this corpus remains unknown. Because the dropped projects differ in composition from the projects the stability threshold keeps, the stricter versions also estimate the rise in midstream share on a different set of projects.

The US--EU comparison shows that model choice is another consequential source of variation (Figure~\ref{fig:spec-curve}, lower panel). For the datasets created with Kimi K2.5, Qwen3-235B, Llama 3.3, and consensus votes, the LLM coders assign a smaller share of US project--material--stage triplets to midstream stages than of EU triplets. This occurs in each dataset version, although the bootstrapped interval around the estimated US--EU difference includes zero in all but six versions. For the Llama 4 Maverick versions, the US--EU difference is close to zero and mostly positive. Across the 186 projects that gpt-4o-mini shares with the other models, the US--EU gap in the gpt-4o-mini dataset is the most negative of any model. A researcher using the gpt-4o-mini version would estimate a larger gap in midstream share than a researcher using any of the four open-weight models. The comparison with gpt-4o-mini also reflects differences in the descriptions and taxonomy versions used by the models (Appendix~\ref{app:model-comparison}).

Determining which extraction procedures produce more accurate labels requires expert-adjudicated annotations of the critical materials records. Even without such annotations, we can show that the estimates are sensitive to extraction choices in two ways. Choice of model changes the point estimates. How a researcher handles unstable extractions shapes the precision of the estimates and changes which projects are used for estimation. Reporting a conclusion together with its range across versions, as in Figure~\ref{fig:spec-curve}, makes that sensitivity visible. The choice of extraction procedure is particularly consequential for comparisons of midstream activity, since bottlenecks in processing are central to current critical materials policy.

\end{document}